\documentclass[11pt]{article}
\usepackage[]{acl}

\usepackage{times}
\usepackage{latexsym}
\usepackage[T1]{fontenc}
\usepackage[utf8]{inputenc}
\usepackage{microtype}
\usepackage{inconsolata}
\usepackage{graphicx}
\usepackage{booktabs}
\usepackage{float}
\usepackage{multirow}
\usepackage{amsmath,amssymb,amsthm}
\usepackage{xcolor}
\usepackage{adjustbox}
\usepackage{colortbl}

\usepackage{tikz}
\usetikzlibrary{positioning,arrows.meta,fit,calc,backgrounds,decorations.pathreplacing,shapes.geometric}

\definecolor{bpOurs}{RGB}{0,114,178}      
\definecolor{bpPrior}{RGB}{213,94,0}      
\definecolor{bpData}{RGB}{0,158,115}      
\definecolor{bpAccent}{RGB}{230,159,0}    
\definecolor{bpGray}{RGB}{110,110,110}    
\definecolor{bpLight}{RGB}{238,238,238}   
\colorlet{bpOursFill}{bpOurs!18}
\colorlet{bpPriorFill}{bpPrior!15}
\colorlet{bpDataFill}{bpData!15}

\tikzset{
  bp/base/.style   ={draw=black!70, line width=0.5pt, rounded corners=2pt, align=center,
                     font=\sffamily\scriptsize, minimum height=0.6cm, inner sep=3pt},
  bp/module/.style ={bp/base, fill=white},
  bp/frozen/.style ={bp/base, fill=bpLight, draw=bpGray, text=black!80},
  bp/ours/.style   ={bp/base, fill=bpOursFill, draw=bpOurs, line width=0.7pt},
  bp/prior/.style  ={bp/base, fill=bpPriorFill, draw=bpPrior},
  bp/data/.style   ={bp/base, fill=bpDataFill, draw=bpData},
  bp/todo/.style   ={bp/base, dashed, draw=bpGray, text=bpGray},
  bp/flow/.style   ={-{Latex[length=1.6mm]}, line width=0.6pt, black!75},
  bp/note/.style   ={font=\sffamily\tiny, text=bpGray, align=center},
  bp/panel/.style  ={font=\sffamily\footnotesize\bfseries, anchor=west},
  bp/frame/.style  ={draw=black!70, fill=white, line width=0.4pt},
}

\providecommand{\TODO}[1]{\textbf{\color{red}[TODO: #1]}}

\providecommand{\TODO}[1]{\textbf{\color{red}[TODO: #1]}}
\newcommand{\mainnum}[1]{\ifcsname mn@#1\endcsname\csname mn@#1\endcsname\else\TODO{#1}\fi}
\expandafter\def\csname mn@MainHone\endcsname{$+1.3$ [1.1, 1.5]}
\expandafter\def\csname mn@MainHoneA\endcsname{$+1.2$ [0.8, 1.6]}
\expandafter\def\csname mn@MainHoneB\endcsname{$+1.6$ [1.0, 2.0]}
\expandafter\def\csname mn@MainHoneC\endcsname{$+1.3$ [0.9, 1.7]}
\expandafter\def\csname mn@MainHtwo\endcsname{$+0.1$ [$-$0.04, 0.2]}
\expandafter\def\csname mn@MainHtwoA\endcsname{$+0.1$ [$-$0.1, 0.4]}
\expandafter\def\csname mn@MainHtwoB\endcsname{$-0.2$ [$-$0.4, 0.0]}
\expandafter\def\csname mn@MainHtwoC\endcsname{$+0.1$ [$-$0.02, 0.3]}
\expandafter\def\csname mn@MainHthree\endcsname{$-0.1$ [$-$0.2, 0.1]}
\expandafter\def\csname mn@MainHthreeA\endcsname{$0.0$ [$-$0.2, 0.2]}
\expandafter\def\csname mn@MainHthreeB\endcsname{$-0.3$ [$-$0.6, 0.0]}
\expandafter\def\csname mn@MainHthreeC\endcsname{$0.0$ [$-$0.1, 0.2]}
\expandafter\def\csname mn@MainHthreeridge\endcsname{$-0.1$ [$-$0.2, 0.2]}
\expandafter\def\csname mn@MainHthreeridgeA\endcsname{$+0.1$ [$-$0.1, 0.4]}
\expandafter\def\csname mn@MainHthreeridgeB\endcsname{$-0.5$ [$-$1.0, $-$0.1]}
\expandafter\def\csname mn@MainHthreeridgeC\endcsname{$0.0$ [$-$0.2, 0.3]}
\expandafter\def\csname mn@MainConf\endcsname{$+1.1$ [0.8, 1.5]}
\expandafter\def\csname mn@MainConfA\endcsname{$+1.2$ [0.6, 1.9]}
\expandafter\def\csname mn@MainConfB\endcsname{$+1.2$ [0.5, 2.1]}
\expandafter\def\csname mn@MainConfC\endcsname{$+1.0$ [0.6, 1.5]}
\expandafter\def\csname mn@MainConfLine\endcsname{$+2.4$ [1.8, 3.0]}
\expandafter\def\csname mn@MainConfLineA\endcsname{$+2.8$ [1.8, 3.7]}
\expandafter\def\csname mn@MainConfLineB\endcsname{$+3.1$ [2.0, 4.3]}
\expandafter\def\csname mn@MainConfLineC\endcsname{$+1.7$ [0.8, 2.5]}
\expandafter\def\csname mn@MainHtwosample\endcsname{$+0.7$ [0.5, 0.9]}
\expandafter\def\csname mn@MainHtwosampleA\endcsname{$+0.6$ [0.3, 0.9]}
\expandafter\def\csname mn@MainHtwosampleB\endcsname{$+0.6$ [0.3, 1.0]}
\expandafter\def\csname mn@MainHtwosampleC\endcsname{$+0.8$ [0.5, 1.1]}
\expandafter\def\csname mn@MainAccCheapA\endcsname{71.4}
\expandafter\def\csname mn@MainAccLunaA\endcsname{84.0}
\expandafter\def\csname mn@MainNA\endcsname{1{,}500}
\expandafter\def\csname mn@MainCostOursOneA\endcsname{61\%}
\expandafter\def\csname mn@MainCostSCOneA\endcsname{88\%}
\expandafter\def\csname mn@MainCostSCTwoA\endcsname{80\%}
\expandafter\def\csname mn@MainCostOursA\endcsname{81\%}
\expandafter\def\csname mn@MainCostConfA\endcsname{76\%}
\expandafter\def\csname mn@MainCostTAA\endcsname{79\%}
\expandafter\def\csname mn@MainAccOursOneA\endcsname{80.1 & 83.3}
\expandafter\def\csname mn@MainAccSCOneA\endcsname{80.0 & 81.4}
\expandafter\def\csname mn@MainAccOursA\endcsname{78.8 & 82.1}
\expandafter\def\csname mn@MainAccConfA\endcsname{77.9 & 80.1}
\expandafter\def\csname mn@MainAccAKA\endcsname{78.8 & 81.7}
\expandafter\def\csname mn@MainAccTAA\endcsname{78.7 & 82.2}
\expandafter\def\csname mn@MainAccSCTwoA\endcsname{80.2 & 82.5}
\expandafter\def\csname mn@MainMechSharedA\endcsname{67\%}
\expandafter\def\csname mn@MainMechOtherA\endcsname{33\%}
\expandafter\def\csname mn@MainAccCheapB\endcsname{76.4}
\expandafter\def\csname mn@MainAccLunaB\endcsname{95.8}
\expandafter\def\csname mn@MainNB\endcsname{707}
\expandafter\def\csname mn@MainCostOursOneB\endcsname{66\%}
\expandafter\def\csname mn@MainCostSCOneB\endcsname{84\%}
\expandafter\def\csname mn@MainCostSCTwoB\endcsname{70\%}
\expandafter\def\csname mn@MainCostOursB\endcsname{80\%}
\expandafter\def\csname mn@MainCostConfB\endcsname{79\%}
\expandafter\def\csname mn@MainCostTAB\endcsname{69\%}
\expandafter\def\csname mn@MainAccOursOneB\endcsname{90.9 & 95.6}
\expandafter\def\csname mn@MainAccSCOneB\endcsname{89.2 & 93.9}
\expandafter\def\csname mn@MainAccOursB\endcsname{89.8 & 94.2}
\expandafter\def\csname mn@MainAccConfB\endcsname{87.8 & 92.2}
\expandafter\def\csname mn@MainAccAKB\endcsname{90.0 & 94.2}
\expandafter\def\csname mn@MainAccTAB\endcsname{90.4 & 94.8}
\expandafter\def\csname mn@MainAccSCTwoB\endcsname{91.8 & 95.2}
\expandafter\def\csname mn@MainMechSharedB\endcsname{50\%}
\expandafter\def\csname mn@MainMechOtherB\endcsname{10\%}
\expandafter\def\csname mn@MainAccCheapC\endcsname{84.4}
\expandafter\def\csname mn@MainAccLunaC\endcsname{94.9}
\expandafter\def\csname mn@MainNC\endcsname{1{,}500}
\expandafter\def\csname mn@MainCostOursOneC\endcsname{71\%}
\expandafter\def\csname mn@MainCostSCOneC\endcsname{92\%}
\expandafter\def\csname mn@MainCostSCTwoC\endcsname{91\%}
\expandafter\def\csname mn@MainCostOursC\endcsname{83\%}
\expandafter\def\csname mn@MainCostConfC\endcsname{79\%}
\expandafter\def\csname mn@MainCostTAC\endcsname{81\%}
\expandafter\def\csname mn@MainAccOursOneC\endcsname{91.2 & 93.2}
\expandafter\def\csname mn@MainAccSCOneC\endcsname{90.2 & 91.4}
\expandafter\def\csname mn@MainAccOursC\endcsname{89.3 & 92.1}
\expandafter\def\csname mn@MainAccConfC\endcsname{88.5 & 90.6}
\expandafter\def\csname mn@MainAccAKC\endcsname{89.3 & 91.6}
\expandafter\def\csname mn@MainAccTAC\endcsname{89.3 & 92.0}
\expandafter\def\csname mn@MainAccSCTwoC\endcsname{91.4 & 92.3}
\expandafter\def\csname mn@MainMechSharedC\endcsname{50\%}
\expandafter\def\csname mn@MainMechOtherC\endcsname{18\%}
\expandafter\def\csname mn@MainHoneSeedX\endcsname{$+1.2$ [0.9, 1.5]}
\expandafter\def\csname mn@MainHoneSeedY\endcsname{$+1.4$ [1.1, 1.7]}
\expandafter\def\csname mn@MainHoneSeedZ\endcsname{$+1.4$ [1.1, 1.6]}
\expandafter\def\csname mn@MainRefitHone\endcsname{$+0.98\pm0.06$}
\expandafter\def\csname mn@MainRefitHtwo\endcsname{$+0.09\pm0.06$}
\expandafter\def\csname mn@MainRefitHthree\endcsname{$-0.01\pm0.06$}
\expandafter\def\csname mn@MainHoneOutcome\endcsname{supported}
\expandafter\def\csname mn@MainHtwoOutcome\endcsname{supported; supported}
\expandafter\def\csname mn@MainParagraph\endcsname{Table~\ref{tab:main} gives the outcome. Pooled over the three tasks, CasArt+1 beat self-consistency with one sample by $+1.3$ [1.1, 1.5] points (H1 supported), and the margin held for each sampling seed ($+1.2$ [0.9, 1.5], $+1.4$ [1.1, 1.7] and $+1.4$ [1.1, 1.6]). The mean lift of CasArt differed from that of the answer-key router by $+0.1$ [$-$0.04, 0.2] points and from that of the target-aware router, which learned from labels and from Luna's answers on the same training queries, by $-0.1$ [$-$0.2, 0.1] points (H2 and H3 both supported). It beat the cheap model's confidence by $+1.1$ [0.8, 1.5] points, and by $+2.4$ [1.8, 3.0] against the confidence of its final answer line. The 50 pre-registered refits on bootstrap resamples of the training queries gave H1, H2 and H3 of $+0.98\pm0.06$, $+0.09\pm0.06$ and $-0.01\pm0.06$; refits on 30 subsamples of 80\% without duplicates gave $+1.29\pm0.02$, $+0.08\pm0.03$ and $-0.03\pm0.04$ (Appendix~\ref{app:round3}). The pre-specified secondary target-aware router, a ridge regression on Luna's gain, was ahead of CasArt on MATH (CasArt minus ridge $-0.5$ [$-$1.0, $-$0.1]) and level elsewhere (pooled $-0.1$ [$-$0.2, 0.2]). }
\expandafter\def\csname mn@MainNtotal\endcsname{3{,}707}
\expandafter\def\csname mn@MainTruncHone\endcsname{$+1.2$ [0.9, 1.4]}
\expandafter\def\csname mn@MainTruncHtwo\endcsname{$+0.1$ [$-$0.1, 0.2]}
\expandafter\def\csname mn@MainTruncHthree\endcsname{$-0.1$ [$-$0.2, 0.1]}
\expandafter\def\csname mn@OQHone\endcsname{$+2.1$ [1.2, 2.9]}
\expandafter\def\csname mn@OQHtwo\endcsname{$-0.2$ [$-$0.6, 0.3]}
\expandafter\def\csname mn@OQConf\endcsname{$+0.1$ [$-$0.3, 0.6]}
\expandafter\def\csname mn@OQHtwosample\endcsname{$+1.2$ [0.4, 1.8]}
\expandafter\def\csname mn@OQAccCheap\endcsname{33.9}
\expandafter\def\csname mn@OQAccLuna\endcsname{52.3}
\expandafter\def\csname mn@OQWrongAgree\endcsname{41\%}
\expandafter\def\csname mn@OQMechShared\endcsname{77\%}
\expandafter\def\csname mn@OQMechOther\endcsname{61\%}
\expandafter\def\csname mn@OQCostOursOne\endcsname{82\%}
\expandafter\def\csname mn@OQCostSCOne\endcsname{94\%}
\expandafter\def\csname mn@OpenQAParagraph\endcsname{\textbf{Open-ended answers.} We ran Natural Questions with free-form answers (Qwen3-32B cheap, gpt-oss-120b teacher, Luna target; agreement by normalized match, containment or token-F1 $\geq 0.6$, never by the answer key) without a screen. The teacher was weak for this task: an agreeing cheap answer was still wrong on 41\% of training questions. On 1{,}000 held-out questions (cheap 33.9\%, Luna 52.3\%), CasArt+1 minus SC+1 was $+2.1$ [1.2, 2.9] points and CasArt minus the answer-key router $-0.2$ [$-$0.6, 0.3].}

\theoremstyle{plain}
\newtheorem{proposition}{Proposition}

\newcommand{\cmark}{\ensuremath{\checkmark}}
\newcommand{\xmark}{\ensuremath{\times}}
\newcommand{\artifacts}{in the supplementary material}
\title{Disagreement Is Enough:\\Training Cascade Routers Without Labels or Frontier Calls}

\author{
  Istabrak Abbes$^{1,2,3}$,
  Masoud Hashemi$^{4}$,
  Vikas Yadav$^{4}$,
  Sarath Chandar$^{1,2,5,6}$ \\[1ex]
  $^{1}$Chandar Research Lab  , $^{2}$Mila - Quebec AI Institute , $^{3}$Université de Montréal \\ 
   $^{4}$ServiceNow,
  $^{5}$Polytechnique Montréal, $^{6}$Canada CIFAR AI Chair \\[1ex]
  \texttt{istabrak.abbes@mila.quebec}
}

\begin{document}
\maketitle
\addtocontents{toc}{\protect\setcounter{tocdepth}{-1}}
\begin{abstract}

Cascade routers reduce inference costs by selectively escalating queries from a cheap model to a frontier model. Training these routers often requires correctness labels or expensive frontier-model calls, limiting their applicability to new tasks. We show that, for tasks with short, checkable answers, disagreement with an offline teacher provides sufficient supervision. This is because disagreement captures much of the same error signal as correctness labels, and routers trained on either signal rely primarily on token log-probability and response length. Based on these findings, we introduce CasArt, a router trained without correctness labels or access to the target frontier model, and CasArt+1, an extension incorporating self-consistency. Across seven preregistered studies, CasArt achieves routing performance comparable to supervised routers. Our findings suggest that the choice of routing features matters more than the source of supervision.
\end{abstract}

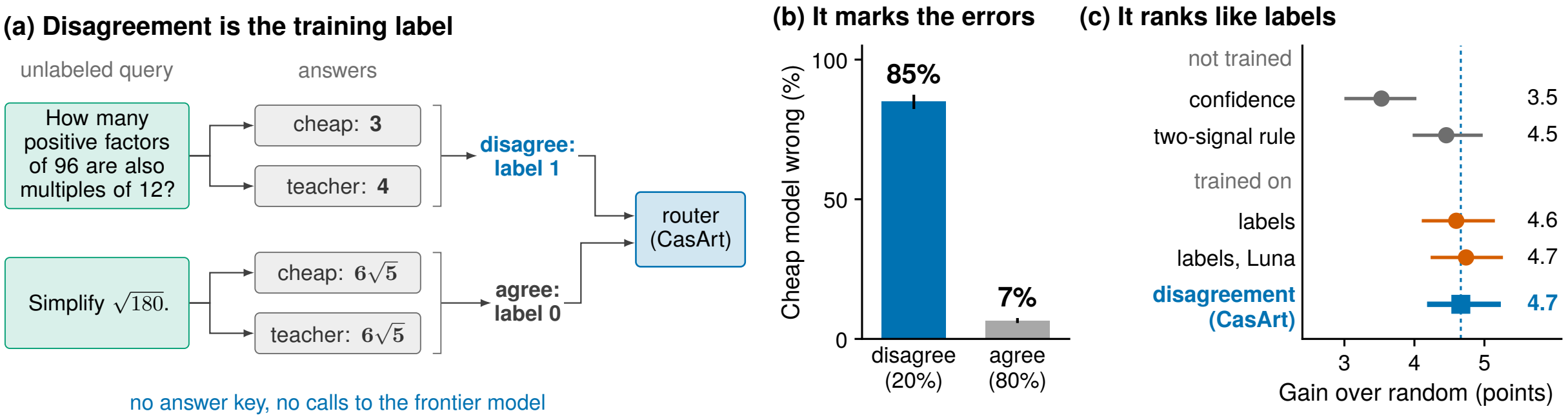
\begin{figure*}[t]
\centering
\begin{minipage}[b]{0.475\textwidth}
\raggedright
{\sffamily\fontsize{7.5}{9}\selectfont\bfseries (a) Disagreement is the training label}\\[1.6mm]
\resizebox{\linewidth}{!}{%
\begin{tikzpicture}[x=1cm,y=1.24cm,every node/.append style={execute at begin node={\hyphenpenalty=10000\relax}}]
\tikzset{bp/base/.append style={font=\sffamily\footnotesize}, ans/.style={bp/frozen, text width=23mm, minimum height=0.6cm, inner sep=2pt}, tag/.style={font=\sffamily\footnotesize, align=center, inner sep=1pt}}
\node[tag, text=bpGray] at (1.35,2.2) {unlabeled query};
\node[tag, text=bpGray] at (4.9,2.2) {answers};
\node[bp/data, text width=25mm, minimum height=1.34cm] (q1) at (1.35,1.2) {How many positive factors of 96 are also multiples of 12?};
\node[ans] (c1) at (4.9,1.56) {cheap: \textbf{3}};
\node[ans] (p1) at (4.9,0.84) {teacher: \textbf{4}};
\node[bp/data, text width=25mm, minimum height=1.34cm] (q2) at (1.35,-0.55) {Simplify $\sqrt{180}$.};
\node[ans] (c2) at (4.9,-0.19) {cheap: $\mathbf{6\sqrt{5}}$};
\node[ans] (p2) at (4.9,-0.91) {teacher: $\mathbf{6\sqrt{5}}$};
\foreach \i in {1,2} {\draw[bp/flow] (q\i.east) -- ++(0.3,0) |- (c\i.west); \draw[bp/flow] (q\i.east) -- ++(0.3,0) |- (p\i.west);}
\node[tag, text=bpOurs, font=\sffamily\footnotesize\bfseries] (d1) at (7.7,1.2) {disagree:\\label 1};
\node[tag, text=black!75, font=\sffamily\footnotesize\bfseries] (d2) at (7.7,-0.55) {agree:\\label 0};
\draw[bp/flow] (6.42,1.2) -- (d1.west); \draw[bp/flow] (6.42,-0.55) -- (d2.west);
\draw[bpGray, line width=0.5pt] (6.3,1.8) -- (6.42,1.8) -- (6.42,0.6) -- (6.3,0.6); \draw[bpGray, line width=0.5pt] (6.3,0.05) -- (6.42,0.05) -- (6.42,-1.15) -- (6.3,-1.15);
\node[bp/ours, text width=14mm, minimum height=1.1cm] (r) at (10.1,0.325) {router\\(CasArt)};
\draw[bp/flow] (d1.east) -- ++(0.25,0) |- ([yshift=2mm]r.west); \draw[bp/flow] (d2.east) -- ++(0.25,0) |- ([yshift=-2mm]r.west);
\node[tag, text=bpOurs] at (4.9,-1.75) {no answer key, no calls to the frontier model};
\end{tikzpicture}}
\end{minipage}\hfill
\begin{minipage}[b]{0.515\textwidth}
\includegraphics[width=\linewidth]{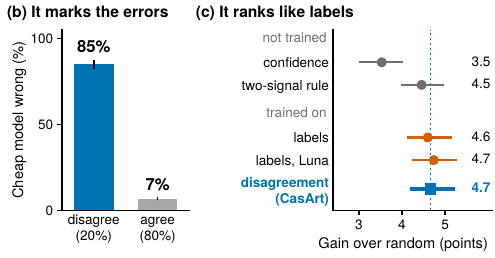}
\end{minipage}
\caption{\textbf{Disagreement between two models can replace labels when training a cascade router.}
(a) A cheap model (Qwen3-32B) and an open teacher (gpt-oss-120b) answer unlabeled queries once; CasArt learns where they disagree (two real training questions; Figure~\ref{fig:overview} gives the full method).
(b) On the main study's 3{,}707 fresh questions, the cheap model was wrong on most questions where the two disagreed and on few where they agreed (in parentheses: share of questions; tasks where agreement was often wrong had been screened out).
(c) Mean accuracy gain over escalating random questions to GPT-5.6 Luna, pooled over three tasks: CasArt, which never saw Luna in training, is within 0.1 points of routers trained on labels, or on labels and Luna's answers. The two-signal rule ranks by log-probability and length. Error bars: 95\% intervals.}
\label{fig:teaser}
\end{figure*}

\section{Introduction}
\label{sec:intro}

Large language model (LLM) cascades reduce inference costs by answering queries with a cheap model and selectively escalating them to a more capable frontier model \citep{chen2023frugalgpt,aggarwal2023automix,ong2024routellm}. The effectiveness of a cascade depends on the router's ability to identify queries that benefit most from escalation under a limited budget. On medical licensing questions, for example, replacing the answer of Qwen3-32B \citep{qwen3} with that of GPT-5.6 Luna \citep{openai2026gpt56} changes answer correctness on approximately one in eight questions. The challenge is to identify these queries without first invoking the frontier model.

Existing learned routers typically require either correctness supervision or access to the target model. FrugalGPT learns from correctness labels \citep{chen2023frugalgpt}, while RouteLLM relies on human preferences \citep{ong2024routellm}. Label-free approaches, such as C3PO \citep{valkanas2025c3po} and weak-to-strong routing \citep{noorani2026disagreement}, avoid explicit annotation but require answers from the deployment target. Training-free approaches based on model confidence avoid both requirements \citep{jitkrittum2023cascade,gupta2024cascades}, but can underperform learned routers. This creates a practical challenge when adapting a router to new tasks for which neither correctness labels nor frontier-model answers are readily available.

We show that, for tasks with short, checkable answers, disagreement with an offline second model provides sufficient supervision for training effective cascade routers. This finding stems from two observations. First, model disagreement closely approximates the cheap model's errors: in our main study, Qwen3-32B is incorrect on 85\% of questions where it disagrees with gpt-oss-120b, compared with 7\% where they agree (Figure~\ref{fig:teaser}b). Moreover, errors missed by disagreement are often shared by the frontier model, limiting the benefit of escalating them. Second, routing performance depends primarily on the signals available from the cheap model's generation, particularly token log-probability and response length. Consequently, routers trained on different supervision signals achieve similar ranking performance.

Building on these findings, we introduce \emph{CasArt} (cascade agreement routing without targets), a lightweight router trained to predict disagreement between a cheap model and an open teacher on unlabeled queries (Figure~\ref{fig:teaser}). Unlike existing target-dependent approaches, CasArt uses the teacher exclusively during offline training and escalates queries to a frontier model unseen during training. The teacher need not be more accurate than the cheap model and, in some settings, can be replaced by the cheap model's own resamples. We further introduce CasArt+1, which combines the learned routing score with self-consistency \citep{wang2023selfconsistency} using one additional cheap-model generation.

We evaluate our approach across seven internally preregistered studies spanning six tasks. On 3,707 fresh evaluation questions, CasArt preserves the advantage of correctness-supervised routing over confidence and achieves mean routing lift within 0.1 accuracy points of both correctness-supervised and target-aware routers. These findings extend across multiple cheap models and alternative router formulations. CasArt+1 further improves upon standard self-consistency outside code generation. Our analysis also reveals that simple, training-free combinations of token log-probability and response length recover most of the gains of learned routers, while disagreement-based training is particularly useful when these signals are weaker. Together, these results suggest that improving the signals available to a router is more important than refining its supervision, enabling task-specific router training without annotation or frontier-model calls.

\section{Problem Setup}
\label{sec:setup}

\paragraph{Cascade routing.}
Given a query $x$, a cheap model $C$ generates an initial
answer, and a router assigns an escalation score $r(x)$.
Under an escalation budget $q$, the $\mathrm{round}(qn)$
highest-scoring queries among $n$ queries, denoted by
$\mathrm{top}_q(r)$, are escalated to a stronger target
model $T$, whose answer replaces that of $C$.
Let $c(x),s(x)\in\{0,1\}$ indicate whether $C$ and $T$
answer correctly, respectively. The accuracy gain from
escalating query $x$ is
\begin{equation}
g(x)=s(x)-c(x)\in\{-1,0,+1\},
\end{equation}
corresponding to a \emph{repair} ($g=+1$),
a \emph{damage} ($g=-1$), or no change ($g=0$).
For a fixed escalation budget, the objective of the
router is to rank queries so as to maximize the
expected accuracy of the cascade.

\paragraph{Optimal ranking.}
Let $\phi(x)$ denote the features available to the
router after $C$ has generated its answer, and let
$e_C(\phi)=\Pr(c=0\mid\phi)$ and
$e_T(\phi)=\Pr(s=0\mid\phi)$ denote the conditional
error probabilities of the cheap and target models,
respectively. The expected accuracy gain from
escalation is
\begin{equation}
\mathbb{E}[g\mid\phi]=e_C(\phi)-e_T(\phi).
\label{eq:identity}
\end{equation}
Under uniform escalation costs, ranking queries by
their expected gain maximizes expected cascade
accuracy at any fixed budget
\citep{chow1970optimum,jitkrittum2023cascade}.
We discuss unequal escalation costs in
Appendix~\ref{app:details}.
When $e_T(\phi)$ is small across queries, the expected
gain is well approximated by the cheap model's error
probability $e_C(\phi)$. The central question of this
work is whether an effective ranking can be learned
without correctness labels or access to the target
model during training.

\paragraph{Evaluation metrics.}
Randomly escalating a fraction $q$ of queries yields
an expected accuracy gain of $q\bar g$, where
$\bar g=\frac{1}{n}\sum_i g_i$.
To isolate the contribution of the router, we measure
the accuracy gain beyond random escalation at the
same budget:
\begin{equation}
\begin{split}
\mathrm{lift}(q)
&=\frac{1}{n}\sum_{i\in\mathrm{top}_q(r)}g_i
-q\,\bar g,\\
\overline{\mathrm{lift}}
&=\frac{1}{|Q|}\sum_{q\in Q}\mathrm{lift}(q).
\end{split}
\label{eq:lift}
\end{equation}
We report \emph{mean lift} $\overline{\mathrm{lift}}$
in accuracy points over escalation budgets
$Q=\{0.05,0.10,\dots,0.60\}$.
For tied scores, we compute the expected lift under
uniform random tie-breaking to avoid dependence on
an arbitrary ordering (Appendix~\ref{app:ties}).
We additionally report cascade accuracy at $q=0.2$
and $0.4$, and the token cost of approaching the
target-only accuracy within one point
(Section~\ref{sec:cost}).

\section{CasArt and CasArt+1}
\label{sec:method}

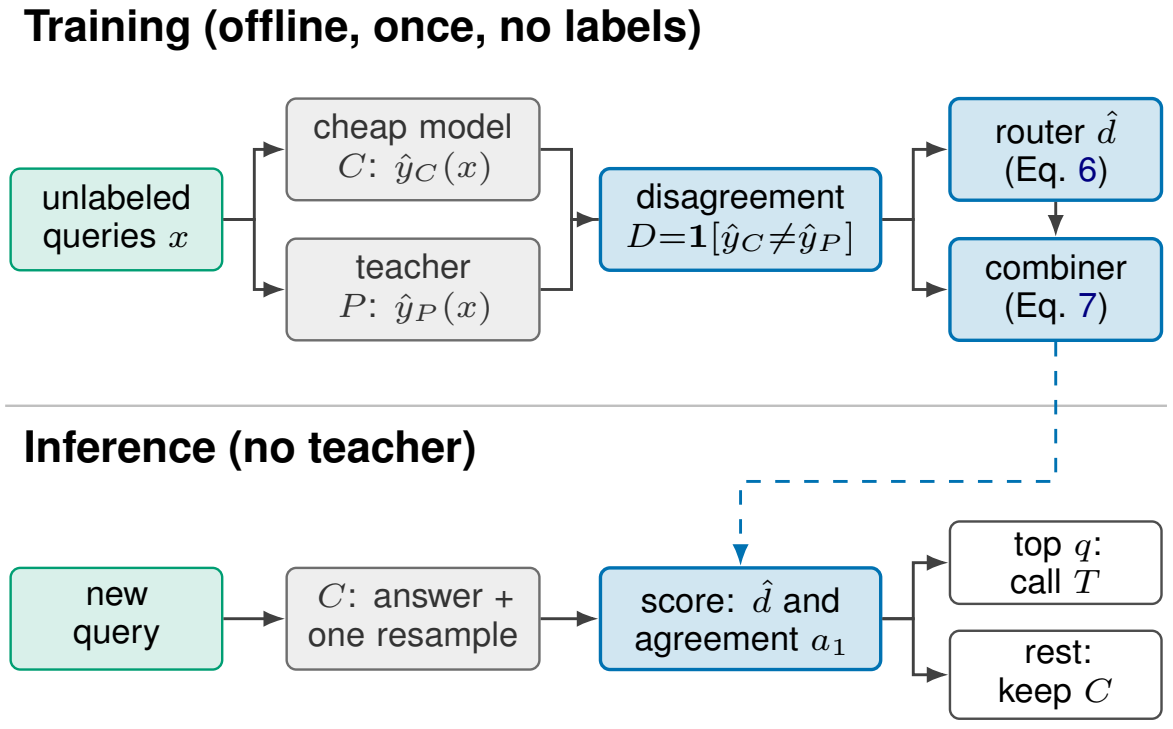
\begin{figure}[t]
\centering
\resizebox{\columnwidth}{!}{%
\begin{tikzpicture}[x=0.9cm,y=1.02cm,every node/.append style={execute at begin node={\hyphenpenalty=10000\relax}}]
\tikzset{h/.style={minimum height=0.74cm}, bp/base/.append style={inner sep=2pt}}
\node[bp/panel] at (-0.1,1.5) {Training (offline, once, no labels)};
\node[bp/data, h, text width=14mm] (x) at (0.8,0.15) {unlabeled\\queries $x$};
\node[bp/frozen, h, text width=17mm] (c) at (3.2,0.65) {cheap model\\$C$: $\hat y_C(x)$};
\node[bp/frozen, h, text width=17mm] (p) at (3.2,-0.35) {teacher\\$P$: $\hat y_P(x)$};
\node[bp/ours, h, text width=19mm] (d) at (5.85,0.15) {disagreement\\\mbox{$D{=}\mathbf{1}[\hat y_C{\neq}\hat y_P]$}};
\node[bp/ours, h, text width=14mm] (r) at (8.4,0.65) {router $\hat d$\\(Eq.~\ref{eq:router})};
\node[bp/ours, h, text width=14mm] (g) at (8.4,-0.35) {combiner\\(Eq.~\ref{eq:comb})};
\draw[bp/flow] (x.east) -- ++(0.25,0) |- (c.west); \draw[bp/flow] (x.east) -- ++(0.25,0) |- (p.west);
\draw[line width=0.6pt, black!75] (c.east) -- ++(0.25,0) |- (d.west); \draw[bp/flow] (p.east) -- ++(0.25,0) |- (d.west);
\draw[bp/flow] (d.east) -- ++(0.25,0) |- (r.west); \draw[bp/flow] (d.east) -- ++(0.25,0) |- (g.west);
\draw[bp/flow] (r) -- (g);
\draw[black!25, line width=0.5pt] (-0.1,-1.18) -- (9.3,-1.18);
\node[bp/panel] at (-0.1,-1.5) {Inference (no teacher)};
\node[bp/data, h, text width=14mm] (nx) at (0.8,-2.7) {new\\query};
\node[bp/frozen, h, text width=17mm] (cc) at (3.2,-2.7) {$C$: answer +\\one resample};
\node[bp/ours, h, text width=19mm] (s) at (5.85,-2.7) {score: $\hat d$ and\\agreement $a_1$};
\node[bp/module, text width=14mm] (up) at (8.4,-2.3) {top $q$: call $T$};
\node[bp/module, text width=14mm] (keep) at (8.4,-3.1) {rest: keep $C$};
\draw[bp/flow] (nx) -- (cc); \draw[bp/flow] (cc) -- (s);
\draw[bp/flow] (s.east) -- ++(0.25,0) |- (up.west); \draw[bp/flow] (s.east) -- ++(0.25,0) |- (keep.west);
\draw[bp/flow, dashed, bpOurs] (g.south) |- (5.85,-1.72) -- (s.north);
\end{tikzpicture}}
\caption{\textbf{CasArt and CasArt+1.} Green: queries; grey: fixed models; blue: computed or learned without labels. Offline, $C$ and the teacher $P$ answer unlabeled queries once; the router learns their disagreement $D$ (the cheap model's resamples can replace $P$). The combiner and the resample belong to CasArt+1; CasArt alone ranks by $\hat d$. At run time only $C$ runs before the decision, and the top-$q$ queries by score go to the target $T$.}
\label{fig:overview}
\end{figure}

CasArt learns a cascade router from unlabeled queries
using disagreement between the cheap model and an
offline teacher. The resulting router requires neither
correctness labels nor target-model answers during
training and relies only on the query and the cheap
model's outputs at inference time
(Figure~\ref{fig:overview}).

\subsection{Disagreement as a Supervision Signal}
\label{sec:disagree}

Estimating the cheap model's error probability
$e_C(\phi)$ typically requires correctness labels.
Instead, we introduce an offline teacher $P$ and
define the disagreement signal
\[
D(x)=\mathbf{1}[\hat y_C(x)\neq\hat y_P(x)],
\]
where $\hat y_C(x)$ and $\hat y_P(x)$ are the
answers generated by $C$ and $P$, respectively.
Unparseable answers are treated as disagreements.

By the law of total probability,
\begin{equation}
\begin{split}
\Pr(D{=}1\mid\phi)=e_C(\phi)
&-\underbrace{\Pr(c{=}0,D{=}0\mid\phi)}
_{\text{shared mistakes}}\\
&+\underbrace{\Pr(c{=}1,D{=}1\mid\phi)}
_{\text{correct but disagreeing}}.
\end{split}
\label{eq:disagree}
\end{equation}
Disagreement approximates the cheap model's error
probability up to two correction terms: shared
mistakes, where both models produce the same
incorrect answer, and disagreements where the cheap
model is correct, either because the teacher is
incorrect or because two valid answers fail to match.

Shared mistakes are particularly relevant to cascade
routing. Although disagreement does not identify
these errors, escalating them may provide limited
benefit if the target model also fails on them.
Let $\kappa_s$ and $\kappa_d$ denote the target's
error rates on shared mistakes and other cheap-model
errors, respectively, and let $\delta$ denote its
error rate when the cheap model is correct.
Let $m(\phi)$ be the fraction of cheap-model errors
shared with the teacher.

\begin{proposition}
\label{prop:sufficient}
Assume that $\kappa_s$, $\kappa_d$, $\delta$, and
$\Pr(c{=}1,D{=}1\mid\phi)$ are constant in $\phi$,
with $\kappa_d<1$.
Then the cheap model's error probability, expected
escalation gain, and disagreement probability induce
rankings of the form
$(1-\lambda\,m(\phi))\,e_C(\phi)$,
where
\begin{equation}
\lambda=\begin{cases}
0 & \text{answer key,}\\
\rho=\frac{\kappa_s-\kappa_d}
{1-\kappa_d+\delta}\leq 1
& \text{expected gain,}\\
1 & \text{disagreement.}
\end{cases}
\label{eq:discount}
\end{equation}
\end{proposition}

The proposition characterizes how the three
ranking objectives differ in their treatment of
shared mistakes. When the target fails equally often
on shared and other errors, $\rho=0$, and ranking
by the cheap model's error probability is optimal.
When the target fails on all shared mistakes and
never damages correct answers, $\rho=1$, and
disagreement induces the optimal ranking.
If $m(\phi)$ is constant and the multiplicative
factors are positive, all three rankings coincide
(Appendix~\ref{app:proof}), consistent with ranking
preservation under constant-rate label noise
\citep{natarajan2013noisy,menon2015corrupted}.

Empirically, $m(\phi)$ varies and $\rho$ is
approximately 0.4--0.5 on the main study's
MMLU-Pro and MedQA tasks
(Section~\ref{sec:why}).
Although neither supervision signal is exact,
this analysis motivates disagreement as a proxy
for expected escalation gain without access to
the target model.

\begin{table*}[t]
\centering\small
\begin{adjustbox}{max width=\textwidth}
\begin{tabular}{@{}lll@{\hspace{12pt}}l@{\hspace{12pt}}l@{\hspace{12pt}}l@{}}
\toprule
 & & & \textbf{As good as labels?} & \multicolumn{2}{l}{\textbf{Better than self-consistency?} (CasArt+1 $-$ SC+1)} \\
Study & Cheap model & Held-out questions & CasArt $-$ answer key & random ties & confidence ties \\
\midrule
1 & 1.7B & MMLU-Pro (two targets)\smash{$^{a}$} & \textcolor{bpOurs}{\cmark}~~$+$0.3 to $+$0.5 & -- & -- \\
2 & 1.7B & MATH & \textcolor{bpOurs}{\cmark}~~$-$0.1 & -- & -- \\
3 & 1.7B & MMLU-Pro, MATH (fresh) & -- & \textcolor{bpOurs}{\cmark}~~$+$1.4 to $+$1.7 & $+$0.1 to $+$0.4 (0 of 2) \\
4 & 1.7B & MedQA, FinQA & \textcolor{bpOurs}{\cmark}~~$+$0.3 & \textcolor{bpOurs}{\cmark}~~$+$1.1 to $+$1.3 & 0.0 to $+$1.0 (0 of 2) \\
5 & 32B & MMLU-Pro, MATH, MedQA & \textcolor{bpOurs}{\cmark}~~$-$0.1 to $+$0.6 & \textcolor{bpOurs}{\cmark}~~$+$1.0 to $+$1.6 & $+$0.3 to $+$0.7 (1 of 3) \\
\textbf{6} & \textbf{32B} & \textbf{Main study: same tasks, fresh} & \textcolor{bpOurs}{\cmark}~~$+$0.1 & \textcolor{bpOurs}{\cmark}~~$+$1.3 & $+$0.3 (1 of 1) \\
7 & 32B & Natural Questions & \textcolor{bpOurs}{\cmark}~~$-$0.2 & \textcolor{bpOurs}{\cmark}~~$+$2.1 & $+$0.5 (0 of 1) \\
-- & Mistral & Main-study questions & \textcolor{bpOurs}{\cmark}~~0.0 & $+$1.2 & $+$0.6 (1 of 1) \\
\midrule
4 & 1.7B & Code & \textcolor{bpOurs}{\cmark}~~$+$0.3 & \textcolor{bpPrior}{\xmark}~~$-$1.3 & $-$0.6 (0 of 1) \\
5 & 32B & Code & \textcolor{bpOurs}{\cmark}~~$+$0.1 & \textcolor{bpPrior}{\xmark}~~$-$0.4 & $-$0.2 (0 of 1) \\
\bottomrule
\end{tabular}

\end{adjustbox}
\caption{\textbf{CasArt achieves routing performance
comparable to correctness-supervised routers across
seven preregistered studies.}
Differences in mean lift (accuracy points) across
the seven studies and the Mistral-Small-24B evaluation.
Ranges indicate minimum and maximum differences
across tasks.
SC+1 denotes self-consistency with one additional
sample.
\cmark/\xmark: preregistered test passed/failed;
--: no preregistered test.
Parentheses indicate the number of held-out sets
whose 95\% confidence interval lies above zero
(study 6 and Mistral: pooled).
$^{a}$Study 1 uses a hidden-state router.
Full results appear in
Appendix Table~\ref{tab:studiesfull}.}
\label{tab:studies}
\end{table*}

\begin{table*}[t]
\centering\small
\setlength{\tabcolsep}{5pt}
\begin{adjustbox}{max width=\textwidth}
\begin{tabular}{llc*{6}{w{c}{10.5mm}}}
\toprule
 & & \textbf{Gain over} & \multicolumn{6}{c}{Accuracy (\%) with 20\% / 40\% of questions sent to Luna} \\
\cmidrule(lr){4-9}
Router & Trained on & \textbf{random} & \multicolumn{2}{c}{MMLU-Pro ($n=1{,}500$)} & \multicolumn{2}{c}{MATH ($n=707$)} & \multicolumn{2}{c}{MedQA ($n=1{,}500$)} \\
\midrule
Cheap model only & & & \multicolumn{2}{c}{71.4}& \multicolumn{2}{c}{76.4}& \multicolumn{2}{c}{84.4} \\
\addlinespace[2pt]\multicolumn{9}{l}{\emph{No extra sample}} \\
Confidence (mean log-prob.) & -- & 3.5 & 77.9 & 80.1 & 87.8 & 92.2 & 88.5 & 90.6 \\
Total log-prob.\smash{$^{\dagger}$} & -- & 4.4 & 78.5 & 81.2 & 89.7 & 94.1 & 89.4 & 91.7 \\
Two-signal rule\smash{$^{\dagger}$} & -- & 4.5 & 78.4 & 81.3 & 89.8 & 94.5 & 89.4 & 91.5 \\
Answer-key router & labels & 4.6 & 78.8 & 81.7 & 90.0 & 94.2 & 89.3 & 91.6 \\
Target-aware router & labels, Luna's answers & 4.7 & 78.7 & 82.2 & 90.4 & 94.8 & 89.3 & 92.0 \\
\rowcolor{bpOurs!12}\textbf{CasArt} & disagreement & \textbf{4.7} & 78.8 & 82.1 & 89.8 & 94.2 & 89.3 & 92.1 \\
\addlinespace[2pt]\multicolumn{9}{l}{\emph{One extra sample of the cheap model}} \\
SC+1 & -- & 4.5 & 80.0 & 81.4 & 89.2 & 93.9 & 90.2 & 91.4 \\
SC+1 (confidence ties)\smash{$^{\dagger}$} & -- & 5.4 & 80.2 & 82.8 & 90.7 & 94.9 & 90.8 & 92.3 \\
SC+1 (rule ties)\smash{$^{\dagger}$} & -- & 5.7 & 80.0 & 82.9 & 90.7 & 95.7 & 91.0 & 93.0 \\
\rowcolor{bpOurs!12}\textbf{CasArt+1} & disagreement & \textbf{5.8} & 80.1 & 83.3 & 90.9 & 95.6 & 91.2 & 93.2 \\
\addlinespace[2pt]\multicolumn{9}{l}{\emph{Two extra samples of the cheap model}} \\
SC+2 & -- & 5.4 & 80.2 & 82.5 & 91.8 & 95.2 & 91.4 & 92.3 \\
SC+2 (confidence ties)\smash{$^{\dagger}$} & -- & 5.9 & 80.6 & 83.1 & 92.0 & 95.5 & 91.6 & 92.9 \\
\rowcolor{bpOurs!12}\textbf{CasArt+2} & disagreement & \textbf{6.1} & 80.4 & 83.5 & 91.9 & 95.8 & 91.8 & 93.5 \\
\midrule
Teacher only (served live) & & & \multicolumn{2}{c}{78.8}& \multicolumn{2}{c}{93.2}& \multicolumn{2}{c}{93.1} \\
Luna only & & & \multicolumn{2}{c}{84.0}& \multicolumn{2}{c}{95.8}& \multicolumn{2}{c}{94.9} \\
\bottomrule
\end{tabular}

\end{adjustbox}
\caption{\textbf{CasArt matches correctness-supervised
and target-aware routers on fresh evaluation queries.}
Results from the main study (study 6).
Gain over random denotes mean lift in accuracy
points, pooled across the three tasks.
Sample-based results are averaged over three seeds.
SC+$k$ denotes self-consistency with $k$ additional
cheap-model samples.
Confidence and rule ties refer to tie-breaking
using model confidence and the training-free
two-signal rule, respectively.
$^{\dagger}$Exploratory results.
Teacher only denotes answering every query with
gpt-oss-120b without invoking Luna.
Statistical tests, confidence intervals, and cost
comparisons are reported in
Appendix Table~\ref{tab:maintests}.}
\label{tab:main}
\end{table*}

\subsection{CasArt: Offline Router Training}
\label{sec:router}

\paragraph{Training.}
Given a set of unlabeled queries, the cheap model
$C$ and the offline teacher $P$ each generate one
answer per query. CasArt learns to predict their
disagreement using an $L_2$-regularized logistic
regression:
\begin{equation}
\hat d(x)=\sigma\big(w^\top\phi(x)\big),
\label{eq:router}
\end{equation}
where $\sigma$ is the logistic function and $w$ is
fitted on the training pairs $(\phi(x),D(x))$.

The feature representation $\phi(x)$ combines
TF-IDF word unigrams and bigrams of the question
and the last 600 characters of the cheap model's
response with four generation features: mean token
log-probability, log response length, a truncation
indicator, and a missing-answer indicator.

We use a linear router because more complex
architectures do not improve ranking performance
given the same features
(Appendix Table~\ref{tab:arch}).
This design also avoids the need for access to
model hidden states or computationally expensive
router training.

\paragraph{Teacher choice.}
The teacher is distinct from the deployment target
and need not be more accurate than the cheap model
(Appendix~\ref{app:cpu6}).
Alternatively, the router can be trained on
\emph{self-disagreement}, using disagreement
between the cheap model's initial answer and its
own resamples (Section~\ref{sec:signal}).

Neither correctness labels nor target-model answers
are used to fit the router, although labeled data
and target-model answers were used during
experimental development and task selection
(Appendix~\ref{app:protocols}).
Feature variations in the earlier studies are
described in Appendix~\ref{app:fourfeat}.

\paragraph{Inference.}
For each new query, $C$ generates an answer and
CasArt computes its routing score $\hat d(x)$.
The highest-scoring fraction of queries, determined
by the escalation budget $q$, is sent to the target
model. No additional model calls are required
before the routing decision, and the teacher is
not used at inference time.

\subsection{CasArt+1: Incorporating Self-Consistency}
\label{sec:combiner}

An additional cheap-model generation provides
uncertainty information that may not be captured
by the initial response. However, self-consistency
with one additional sample (SC+1)
\citep{wang2023selfconsistency}
produces a binary ranking with many tied queries.

CasArt+1 combines the learned disagreement score
with the agreement signal from an additional
generation. Let $a_1(x)\in\{0,1\}$ indicate whether
an answer sampled at temperature 0.7 agrees with
the initial greedy answer. A second logistic
regression, trained on the same disagreement
signal, combines both sources of information:
\begin{equation}
\mathrm{score}(x)=\sigma\big(
\alpha\,\mathrm{logit}\,\hat d(x)
+\beta\,a_1(x)+\gamma
\big).
\label{eq:comb}
\end{equation}
The parameters $\alpha$, $\beta$, and $\gamma$
are fitted using five-fold cross-fitted router
scores on the training queries.

This formulation combines uncertainty signals
from the initial response with the additional
information provided by resampling, allowing
queries to be ranked within both agreement and
disagreement groups. It naturally extends to
$k$ additional samples by replacing $a_1(x)$
with the fraction of resampled answers that agree
with the initial answer, yielding CasArt+$k$.

\paragraph{Computational requirements.}
CasArt requires one generation from the cheap
model and one from the offline teacher per training
query, followed by fitting a lightweight logistic
regression on a CPU. CasArt+1 additionally requires
resampled answers during training.
At inference time, CasArt introduces no additional
model calls before routing, while CasArt+1 requires
one additional cheap-model generation, matching the
sampling budget of SC+1.
Neither method requires the teacher at inference
time or the target model during router fitting.

\section{Experimental Setup}
\label{sec:exp}

\paragraph{Experimental design.}
Our experiments investigate whether disagreement can
replace correctness supervision, how the choice of
routing features affects this comparison, and whether
resampling provides complementary information.
We conduct seven internally preregistered studies
(Table~\ref{tab:studies}), using Qwen3-1.7B with
Qwen3-8B as the teacher in studies 1--4, and
Qwen3-32B with gpt-oss-120b in studies 5--7
\citep{qwen3,openai2025gptoss}.
Study 6 provides the main confirmatory evaluation
of the final method on 3{,}707 fresh questions.
We repeat this evaluation with Mistral-Small-24B
to assess robustness across model families
(Appendix~\ref{app:panel3}).

\paragraph{Tasks and models.}
We evaluate six benchmarks covering general knowledge
(MMLU-Pro \citep{wang2024mmlupro}), mathematical
reasoning (MATH \citep{hendrycks2021math}),
medical reasoning (MedQA \citep{jin2021medqa}),
financial reasoning (FinQA \citep{chen2021finqa}),
open-ended question answering (Natural Questions
\citep{kwiatkowski2019nq}), and code generation
(CodeContests \citep{li2022alphacode} for training
and LiveCodeBench \citep{jain2024livecodebench}
for evaluation).
Each task uses 2{,}000 unlabeled training queries.
Agreement is determined using task-specific answer
matching, including symbolic verification
\citep{mathverify}, normalized text matching,
and program execution.
The frontier targets are GPT-5.6 Luna and Sol
\citep{openai2026gpt56}, with additional open
targets evaluated in study 1.
Open models generate greedy answers with thinking
disabled, while frontier models use their default
settings.
Full data, model, and matching configurations are
provided in Appendices~\ref{app:assets}
and~\ref{app:details}.

\paragraph{Evaluation scope.}
Before studies 2, 4, and 5, we screened candidate
settings on 200 labeled questions to assess teacher
agreement reliability and the accuracy gap between
the cheap and target models.
This excluded SuperGPQA, BIRD, and FinQA with
Qwen3-32B. Natural Questions was evaluated without
screening (Appendix~\ref{app:negative}).
Although labels and target answers informed task
selection, neither was used to fit CasArt.
The fresh evaluation questions in study 6 were
unused in previous routing analyses, but some
originate from public benchmark training splits
and may have been encountered during model
pretraining.

\paragraph{Baselines.}
To isolate the effect of supervision, we compare
CasArt with the same classifier trained on
correctness labels (\emph{answer-key router})
or target-model repairs (\emph{target-aware router}).
To assess the contribution of learning, we compare
against three training-free scores: mean token
log-probability (\emph{confidence}), total
log-probability
\citep{gupta2024cascades,aichberger2026rethinking},
and a two-signal rule combining confidence and
response length.
For comparisons involving additional generations,
we use self-consistency (SC+$k$) with the same
sampling budget, considering random, confidence-based,
and two-signal tie-breaking.

We further benchmark CasArt against established
routing approaches. These include the FrugalGPT
scorer, $k$NN, and Avengers-Pro in the main study,
with additional comparisons against RouteLLM,
AutoMix, and weak-to-strong routing in study 1
\citep{chen2023frugalgpt,ong2024routellm,
aggarwal2023automix,noorani2026disagreement}.
Unlike CasArt, the weak-to-strong baseline is
trained on 8{,}000 answers from the frontier target.
Implementation details are provided in
Appendix~\ref{app:baselines}.

\paragraph{Statistical analysis.}
Experimental protocols, data splits, hypotheses,
and evaluation metrics were specified and hashed
before held-out routing analysis.
We report paired 95\% bootstrap confidence intervals
using 1{,}000 resamples unless otherwise specified,
without adjustment for multiple comparisons.
Noninferiority is assessed using a preregistered
margin of one accuracy point in mean lift.
The main study pools queries across tasks and
averages sample-based results over three seeds.
Full protocols and amendments are provided in
Appendix~\ref{app:protocols}.

\section{Results}
\label{sec:results}

We first test whether disagreement can replace correctness supervision,
then examine the roles of text features, generation statistics, and the
training signal. We next compare published routers and resampling
baselines, before assessing robustness and inference costs.
Unless stated otherwise, differences are in mean lift, measured in
accuracy points, with paired 95\% confidence intervals.

\begin{figure*}[t]
\centering
\includegraphics[width=\textwidth]{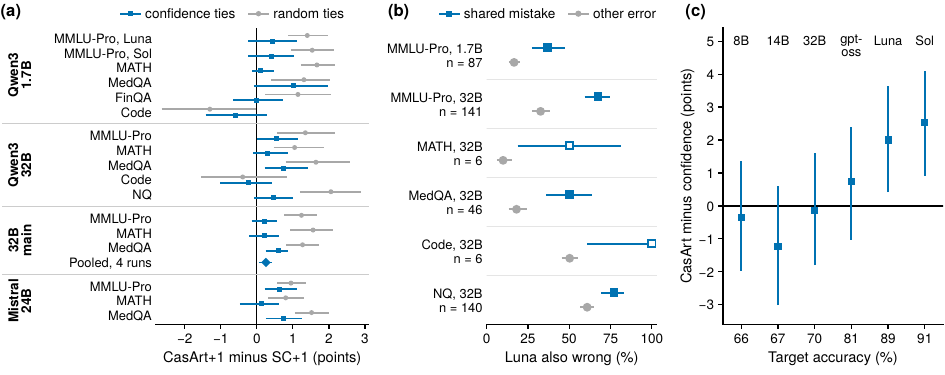}
\caption{\textbf{Routing performance, shared mistakes, and target capability.}
(a) CasArt+1 minus SC+1 in mean lift, with confidence-based (blue) or
random (grey) tie-breaking. Random ties are the preregistered comparison
in studies 3--7. Rows identify the cheap model and evaluation set:
1.7B uses studies 3 and 4; 32B uses studies 5 and 7; 32B main uses study 6;
Mistral is reported in Appendix~\ref{app:panel3}.
(b) The share of cheap-model errors also made by Luna, separating mistakes
shared with the teacher from other errors. Here $n$ counts shared
mistakes; hollow markers indicate $n<10$.
(c) CasArt minus confidence across targets on the study 1 holdout
($n=500$; exploratory; gpt-oss was added later).
Error bars are 95\% intervals. The target is Luna unless specified.}
\label{fig:evidence}
\end{figure*}

\subsection{Routing without Correctness Supervision}
\label{sec:main}
\label{sec:h2}

All three preregistered accuracy hypotheses are supported on the main
study's \mainnum{MainNtotal} fresh questions
(Tables~\ref{tab:main} and~\ref{tab:maintests}).
CasArt differs from the answer-key router by
\mainnum{MainHtwo} points (H2) and from the target-aware router by
\mainnum{MainHthree} points (H3), satisfying the registered
one-point noninferiority margin in both comparisons.
It also exceeds confidence by $1.1$ [0.8, 1.5] points
(exploratory). With one additional cheap-model sample, CasArt+1
exceeds SC+1 with random tie-breaking by \mainnum{MainHone} points
(H1).

Across studies 1, 2, and 4--7, CasArt passes all eleven registered
noninferiority tests against the answer-key router, with point
estimates ranging from $-0.2$ to $+0.6$ points
(Table~\ref{tab:studies}). These comparisons are not equally
informative: in five, the answer-key router itself does not clearly
outperform confidence (Appendix Table~\ref{tab:nicheck}).
The main study provides a stronger comparison because correctness
supervision improves on confidence, and disagreement preserves that
advantage.

The result also extends to another routing formulation. A deferral
rule based on token log-probability quantiles
\citep{gupta2024cascades}, cross-fitted on the main study's fresh
questions, differs by only $+0.06$ [$-0.09$, 0.16] points when trained
on disagreement rather than the answer key. Both versions trail CasArt
by approximately 0.3 points (exploratory;
Appendix~\ref{app:cpu6}).

\subsection{What Determines Routing Performance?}
\label{sec:signal}

\paragraph{Feature and supervision ablations.}
Table~\ref{tab:feature_supervision} reports individual generation
signals, reduced feature combinations, text-only and full-router
variants, and the training-free two-signal reference. For the text-only,
statistics-only, and full feature sets, we compare teacher disagreement,
answer-key errors, and target repairs. We additionally report the full
router trained on self-disagreement.

\begin{table*}[t]
\centering
\small
\setlength{\tabcolsep}{5pt}
\begin{tabular*}{\textwidth}{@{\extracolsep{\fill}}llrrr@{}}
\toprule
\textbf{Feature set / variant} & \textbf{Supervision}
& \textbf{MMLU-Pro} & \textbf{MATH} & \textbf{MedQA} \\
\midrule
\multicolumn{5}{@{}l}{\textit{Generation-feature ablations}} \\
Mean log-probability (confidence) & None
& 3.45 & 7.30 & 1.83 \\
Log response length & Teacher disagreement
& 3.35 & 7.55 & 2.07 \\
Truncation flag & Teacher disagreement
& 1.96 & 4.71 & 0.04 \\
Missing-answer flag & Teacher disagreement
& 1.76 & 4.31 & 0.04 \\
Mean log-probability + log length & Teacher disagreement
& 4.40 & 8.33 & 2.61 \\
Mean log-probability + both flags & Teacher disagreement
& 3.71 & 7.61 & 1.82 \\
All four statistics & Teacher disagreement
& 4.51 & 8.60 & 2.59 \\
All four statistics & Answer-key error
& 4.36 & 8.59 & 2.52 \\
All four statistics & Target repairs
& 4.6 & 8.6 & 2.5 \\
\midrule
\multicolumn{5}{@{}l}{\textit{Text-only variants}} \\
TF-IDF only & Teacher disagreement
& 2.9 & 7.0 & 1.8 \\
TF-IDF only & Answer-key error
& 2.9 & 7.3 & 1.7 \\
TF-IDF only & Target repairs
& 3.4 & 7.5 & 1.8 \\
\midrule
\multicolumn{5}{@{}l}{\textit{Full-router variants}} \\
TF-IDF + all four statistics (CasArt) & Teacher disagreement
& 4.68 & 8.54 & 2.82 \\
TF-IDF + all four statistics & Answer-key error
& 4.6 & 8.7 & 2.7 \\
TF-IDF + all four statistics & Target repairs
& 4.7 & 8.8 & 2.8 \\
TF-IDF + all four statistics & Self-disagreement
& 4.75 & 8.55 & 2.84 \\
\midrule
\multicolumn{5}{@{}l}{\textit{Training-free reference}} \\
Two-signal rule & None
& 4.32 & 8.54 & 2.66 \\
\bottomrule
\end{tabular*}
\caption{\textbf{Feature and supervision ablations.}
Mean lift in accuracy points on the main study.
Label-free variants use teacher disagreement or
self-disagreement; correctness-supervised variants
predict cheap-model errors or target repairs.
Only target-repair supervision requires deployment-target
answers during fitting.
All learned variants use the same classifier and
training queries.
The four generation statistics are defined in
Section~\ref{sec:router}.
Results are exploratory; reported numerical precision
is retained.}
\label{tab:feature_supervision}
\end{table*}

The four generation statistics achieve 4.51, 8.60, and 2.59 points
under teacher-disagreement supervision, compared with 4.68, 8.54,
and 2.82 for the full router on MMLU-Pro, MATH, and MedQA,
respectively. Combining mean log-probability and log response length
already yields 4.40, 8.33, and 2.61 points; combining log-probability
with the two format flags instead yields 3.71, 7.61, and 1.82.
Thus, the detailed ablation identifies probability and length as the
main contributors among the generation features tested.

TF-IDF alone scores 2.9, 7.0, and 1.8 with disagreement supervision.
Target-repair supervision raises the corresponding scores to 3.4,
7.5, and 1.8, whereas the supervision differences are smaller when
generation statistics are included. The full self-disagreement variant
scores 4.75, 8.55, and 2.84, close to teacher-disagreement training.
These point estimates support a limited additional benefit from
correctness or target-aware supervision given these features,
not a general claim that text or supervision is unnecessary.

\paragraph{The training signal must remain informative.}
Disagreement coincides with the cheap model's error indicator on
92\% of the main study's questions. However, retaining the label
frequency while randomly permuting disagreement labels reduces
pooled mean lift from 4.66 to 0.18. The router therefore needs an
informative training signal even though several such signals produce
similar results (Appendix~\ref{app:cpu6}).

The learned scores also agree beyond aggregate performance.
Across teacher disagreement, self-disagreement, answer-key errors,
and target repairs, held-out score correlations are 0.91--1.00
(Spearman), and the highest-ranked 20\% of queries overlap by
75--96\%. Every signal assigns negative weight to mean token
log-probability and positive weight to response length on the main
tasks, although the fitted weights differ. These exploratory
analyses support the interpretation that the routers learn similar
rankings from related error signals (Appendix~\ref{app:cpu6}).

\paragraph{Shared mistakes explain part of the remaining difference.}
Disagreement misses errors on which the cheap model and teacher give
the same wrong answer. Such errors are often less useful to escalate:
on MMLU-Pro, Luna is wrong on 67\% [59, 75] of shared mistakes and
33\% of other cheap-model errors; on MedQA, the corresponding rates
are 50\% [36, 64] and 18\% (Figure~\ref{fig:evidence}b).
An oracle comparison that ranks shared mistakes last among known
cheap-model errors changes mean lift by only 0.1--0.5 points across
the main tasks (Appendix~\ref{app:deploy}).

The estimated shared-mistake discounts in
Proposition~\ref{prop:sufficient} are 0.48 [0.36, 0.59] on MMLU-Pro
and 0.38 [0.19, 0.56] on MedQA. The constant-rate assumptions are
not exact empirically: $\rho$ ranges from 0.36 to 0.78 across score
quintiles. The proposition thus provides an interpretation of the
supervision signals, not an exact characterization of the observed
rankings (Appendices~\ref{app:deploy} and~\ref{app:cpu6}).

\paragraph{Simple rules capture much of the available signal.}
The feature decomposition in Table~\ref{tab:feature_supervision}
identifies log-probability and response length as the main generation
signals among those tested. On the main tasks, total
log-probability and the training-free two-signal rule come within
0.3 points of the learned routers (Table~\ref{tab:main}).
Training on self-disagreement also performs similarly to training
on teacher disagreement. These findings limit the claim that
learning a router or using a separate teacher is essential in
these settings.

Fixed rules are less reliable across other settings. On FinQA,
code with Qwen3-1.7B, and Natural Questions, CasArt performs
comparably to confidence and exceeds the two-signal rule by
0.6--1.8 points; teacher disagreement exceeds self-disagreement
by 0.4--0.8 points. Disagreement can also select between confidence
and the two-signal rule without correctness labels, choosing the
better held-out rule in 13 of 14 settings. These settings are not
independent, and fitting CasArt adds only a small margin over this
selection procedure (Appendix~\ref{app:cpu6}).

\subsection{Comparison with Existing Routers}
\label{sec:published}

Table~\ref{tab:published} reports absolute mean lift by task and
pooled over the main evaluation, grouping routers by supervision
regime. CasArt scores 4.66 pooled, compared with 4.60 for the
answer-key router and 4.74 for the target-aware router. Our
correctness-supervised implementations of the FrugalGPT scorer,
$k$NN, and Avengers-Pro score 3.01, 2.06, and 1.61, respectively,
compared with 3.53 for confidence and 4.45 for the two-signal rule.
Replacing correctness supervision with disagreement changes the
published routers' pooled lift by at most 0.04 points
(Appendix Table~\ref{tab:mainbaselines}). These exploratory
comparisons differ in their input representations; the controlled
feature and supervision ablations appear separately in
Table~\ref{tab:feature_supervision}.

\begin{table}[t]
\centering
\footnotesize
\setlength{\tabcolsep}{2.5pt}
\renewcommand{\arraystretch}{1.05}
\begin{tabular*}{\columnwidth}{@{\extracolsep{\fill}}lrrrr@{}}
\toprule
\textbf{Router}
& \shortstack{\textbf{MMLU-}\\\textbf{Pro}}
& \textbf{MATH}
& \textbf{MedQA}
& \textbf{Pooled} \\
\midrule
\multicolumn{5}{@{}l}{\textit{Training-free}} \\
Confidence
& 3.5 & 7.3 & 1.8 & 3.53 \\
Two-signal rule
& 4.3 & 8.5 & 2.7 & 4.45 \\
\midrule
\multicolumn{5}{@{}l}{
\textit{Correctness-supervised, target-independent}} \\
FrugalGPT scorer
& 3.2 & 7.4 & 0.7 & 3.01 \\
$k$NN
& 2.4 & 4.9 & 0.4 & 2.06 \\
Avengers-Pro
& 2.2 & 3.3 & 0.3 & 1.61 \\
Answer-key router
& 4.6 & 8.7 & 2.7 & 4.60 \\
\midrule
\multicolumn{5}{@{}l}{
\textit{Correctness-supervised, target-dependent}} \\
Target-aware router
& 4.7 & 8.8 & 2.8 & 4.74 \\
\midrule
\multicolumn{5}{@{}l}{
\textit{Label-free, target-independent}} \\
\textbf{CasArt}
& 4.7 & 8.5 & 2.8 & 4.66 \\
\bottomrule
\end{tabular*}
\caption{\textbf{Routing performance on the main study.}
Mean lift in accuracy points on 3{,}707 questions;
higher is better.
Groups indicate supervision requirements during
router fitting.
All rows use no additional cheap-model samples
at inference time.
Published-router comparisons are exploratory.
Confidence intervals and additional supervision
variants appear in
Appendix Table~\ref{tab:mainbaselines}
and Appendix~\ref{app:cpu6}.}
\label{tab:published}
\end{table}

The closest label-free alternatives are competitive. A semantic
entropy probe \citep{kossen2024semantic} differs from CasArt by
$+0.02$ [$-0.41$, 0.36] points. The corrected weak-to-strong signal
of \citet{noorani2026disagreement}, constructed with our offline
teacher and evaluated on CasArt's features, differs by
$+0.00$ [$-0.14$, 0.10]. Neither comparison establishes an advantage
over CasArt. They also show that effective label-free routing is
not unique to our disagreement label (Appendix~\ref{app:cpu6}).

Study 1 separately compares RouteLLM, AutoMix, and our weak-to-strong
implementation trained on 8{,}000 Luna answers. CasArt exceeds the
latter in pooled mean lift, but these results use a different cheap
model and partly reuse validation questions; we do not combine
them with the main-study estimates (Appendix~\ref{app:baselines}).

\subsection{Combining Routing with Self-Consistency}
\label{sec:hybrid}

CasArt+1's advantage depends on how SC+1 handles tied scores
(Figure~\ref{fig:evidence}a). Against random tie-breaking, it gains
1.0--2.1 points across the non-code comparisons. With
confidence-based tie-breaking, the main-study margin is
$+0.25$ [0.06, 0.43] points across four cheap-model runs.
With Mistral-Small-24B, where this comparison was preregistered,
the margin is $+0.58$ [0.32, 0.87]
(Appendix~\ref{app:panel3}).

Stronger generation-based tie-breakers recover most of the
remaining difference. On the main study, CasArt+1 leads SC+1 with
two-signal and total-log-probability tie-breaking by only 0.07 and
0.05 points. With Mistral, the margin over two-signal tie-breaking
is $+0.16$ [$-0.01$, 0.32], and the rule performs better on MATH
by 0.42 [0.10, 0.79] points. An additional sample is another
alternative: SC+2 with confidence ties scores 5.9 points, compared
with 5.8 for CasArt+1 (Table~\ref{tab:main}).

Answer parsing accounts for part of the registered SC+1 comparison.
Unlike CasArt and confidence, registered SC+1 does not automatically
escalate unparseable cheap answers first. Aligning this policy raises
SC+1's main-study lift from 4.47 to 4.66 and reduces CasArt+1's
margin from 1.31 to 1.12 points, without reversing it
(Appendix~\ref{app:controls}).

On Natural Questions, CasArt+1 exceeds SC+1 by
\mainnum{OQHone} points with random ties and by
$+0.5$ [$-0.1$, 1.0] with confidence ties
(Appendix~\ref{app:openqa}). On code, it underperforms SC+1 with
Qwen3-1.7B and shows no clear difference with Qwen3-32B
(Appendix~\ref{app:controls}). The evidence therefore supports
complementarity between resampling and generation-based scores,
not a consistent advantage of the learned combiner over strong
training-free tie-breakers.

\subsection{Robustness and Conditions for Effective Routing}
\label{sec:why}

\paragraph{Cheap-model family and generation variability.}
With Mistral-Small-24B, CasArt differs from the answer-key router by
$-0.01$ [$-0.11$, 0.16] points and from the target-aware router by
$-0.09$ [$-0.22$, 0.11], while exceeding confidence by
$2.02$ [1.51, 2.61]. These pooled results satisfy the registered
noninferiority criteria, but parity does not hold equally on every
task: on MATH, CasArt trails the two labeled routers by 0.42 and
0.45 points, respectively (Appendix~\ref{app:panel3}).

The main supervision result also persists when Qwen3-32B's answers
are regenerated three times and scored without refitting.
Noninferiority to both labeled routers holds in all three new runs.
The smaller CasArt+1 advantage over confidence-based SC+1 is less
stable: one new run's interval includes zero. The reported pooled
margin of $+0.25$ [0.06, 0.43] therefore resamples both runs and
questions, rather than relying on the original run alone
(Appendix~\ref{app:panel3}).

\paragraph{Teacher capability.}
A teacher need not be more accurate than the cheap model.
Replacing gpt-oss-120b with Qwen3-14B or Qwen3-8B, both less
accurate than Qwen3-32B, changes lift by
$+0.08$ [$-0.11$, 0.20] and $+0.02$ [$-0.17$, 0.17] points,
respectively. However, self-disagreement is not a uniformly
interchangeable replacement, and full routing evaluations were
not completed on settings excluded for unreliable agreement
(Appendices~\ref{app:cpu6} and~\ref{app:negative}).

\paragraph{Target capability.}
The advantage over confidence depends on the target
(Figure~\ref{fig:evidence}c; exploratory). In study 1, CasArt's
text router exceeds confidence by 2.0 and 2.5 points with Luna
and Sol, both approximately 90\% accurate. No learned router
clearly exceeds confidence with the Qwen targets (66--70\%),
and CasArt's advantage with gpt-oss-120b (81\%) is inconclusive.
With Qwen3-235B as a separate target, confidence exceeds CasArt
by 0.64 points pooled over the main tasks; this target also
frequently reaches the generation limit on MMLU-Pro and MATH
(Appendix~\ref{app:cpu6}). These results limit the generality of
cheap-error prediction as a routing objective, consistent with
the target-error term in Equation~\ref{eq:identity}.

\subsection{Inference Costs}
\label{sec:cost}

Mean lift evaluates ranking at fixed escalation fractions, not
fixed monetary cost. We therefore separately count all Luna
tokens, including reasoning, and price a cheap-model token at
$1/30$ of a Luna token. For each method, we select the escalation
budget on training queries to reach Luna-only accuracy minus
one point, then apply it unchanged to the fresh questions.
Unlike router fitting, this calibration requires correctness
labels and Luna's answers.

CasArt+1 incurs 73\% of Luna-only token cost, compared with 83\%
for SC+1 with random ties, 76\% with two-signal ties, and 71\%
with confidence ties (Appendix Table~\ref{tab:maintests}).
The confidence-tie baseline costs 1.6 [0.5, 2.8] percentage
points less than CasArt+1. All methods miss the calibrated
accuracy target on MATH; CasArt+1 misses that target by 1.1
accuracy points. These costs therefore do not establish that
the requested accuracy was achieved on every task.

Without resampling, CasArt costs 82\% of Luna-only, compared
with 80\% for confidence. Approaching the target's accuracy
requires escalating approximately four queries in five, beyond
the 5--60\% range used for mean lift. The registered H4 analysis,
which instead selects budgets directly from the fresh-set
operating curves, also finds CasArt costlier than confidence
and both labeled routers (Appendix Table~\ref{tab:h4}).
Cost--accuracy curves and additional price ratios remain in
Figure~\ref{fig:cost} and Appendix~\ref{app:round3}; selecting a
budget from an evaluation curve is distinct from applying a
training-calibrated budget.

A teacher served at inference time provides a stronger routing
signal in our main-study comparison. Escalating on its
disagreement improves accuracy over CasArt+1 by 1.8--3.6 points
at the same Luna share. The resulting cascade costs 26--58\%
of Luna-only across tasks when teacher tokens cost as little
as cheap tokens, and 52--123\% when they cost one-third of a
Luna token (Appendix Table~\ref{tab:teachercascade}). The teacher
alone also matches CasArt with 20\% escalation on MMLU-Pro and
exceeds it on MATH and MedQA (Table~\ref{tab:main}).
CasArt's practical contribution is therefore reducing the
supervision needed to fit a router without serving the teacher
live, rather than consistently minimizing inference cost among
all evaluated alternatives.

\section{Related Work}
\label{sec:related}

\paragraph{Supervised cascade routing.}
LLM cascades selectively defer to more capable models
using confidence scores
\citep{varshney-baral-2022-model},
learned answer scorers \citep{chen2023frugalgpt},
or self-verification \citep{aggarwal2023automix}.
Learned routing approaches exploit human preferences
\citep{ong2024routellm}, predicted quality gaps
\citep{ding2024hybrid}, or model performance across
query clusters \citep{zhang2025avengerspro}.
These approaches are closely related to learning
to defer
\citep{madras2018predict,mozannar2020consistent}.
Recent benchmarks suggest that learned routers
often achieve similar performance and do not
consistently outperform simple baselines
\citep{hu2024routerbench,huang2025routereval,
knnrouting2025,llmrouterbench2026,lu2025routerarena,
lu2026plateau,wang2026misguided}.
Our work investigates whether the supervision
required to train these routers can be replaced
without sacrificing routing performance.

\paragraph{Label-free and target-dependent routing.}
Several approaches reduce annotation requirements
by exploiting model-generated supervision, including
annotations from larger models
\citep{ramirez2024cache,nie2024online}
and reward-model scores \citep{lu2024zooter}.
C3PO \citep{valkanas2025c3po} learns the relationship
between sample consistency and agreement with the
strongest model, requiring its answers during
training and multiple samples during inference.
TRACER \citep{rida2026tracer} similarly learns
agreement with the model to which it defers.
Closest to our work,
\citet{noorani2026disagreement} train hidden-state
probes using disagreement between weak and strong
models, corrected by the strong model's
self-disagreement.
Unlike these target-dependent approaches, CasArt
uses a separate offline teacher and requires no
answers from the deployment target during fitting.
Moreover, we investigate why disagreement and
correctness supervision yield comparable routing
performance, rather than treating disagreement
solely as an alternative training signal.

\paragraph{Generation-based uncertainty signals.}
A complementary line of work estimates uncertainty
directly from model outputs.
\citet{jitkrittum2023cascade} characterize conditions
under which confidence-based deferral is optimal,
while \citet{ramirez2024twotier} demonstrate the
competitiveness of uncertainty-based routing.
\citet{gupta2024cascades} investigate token
log-probabilities, response length, and learned
deferral rules based on token-level statistics.
APRICOT \citep{ulmer-etal-2024-calibrating}
and Self-REF \citep{chuang2025selfref} learn confidence
estimators using correctness supervision.
Recent studies also demonstrate the predictive
value of token log-probability
\citep{nguyen2026zeroshot}
and response length
\citep{hassid2025dont,janiak2025illusion}.
Building on these observations, we examine how
generation-based features interact with different
supervision signals and show that they account
for most of the routing performance in our main
evaluation.

\paragraph{Resampling and model disagreement.}
Self-consistency \citep{wang2023selfconsistency}
exploits agreement across sampled responses,
with subsequent work improving its efficiency
through confidence weighting
\citep{taubenfeld-etal-2025-confidence}
and adaptive sampling
\citep{aggarwal-etal-2023-lets}.
Related approaches use agreement across models
\citep{kolawole2025agreement,soiffer2025semantic}
or sampled responses \citep{yue2024mot},
semantic entropy
\citep{kuhn2023semantic,farquhar2024semantic},
and model-based self-assessment
\citep{kadavath2022language,tian2023just,xiong2024llms}.
These approaches generally incur additional
inference-time computation.
Semantic entropy probes \citep{kossen2024semantic}
and \citet{zollo2026unsupervised} instead learn
to predict sample consistency offline from a
single generation, closely relating to our
self-disagreement variant.

Cross-model agreement has also been used for
accuracy estimation \citep{baek2022agreement},
routing \citep{niu2026cascal},
output selection \citep{guha2024smoothie},
uncertainty estimation \citep{hamidieh2026complementing},
and correctness scoring \citep{gorbett2026crossmodel}.
However, agreement is imperfect when models share
systematic errors
\citep{ding2026agree,kim2025correlated}.
Our analysis connects these shared mistakes to
the expected benefit of escalation and examines
when offline disagreement provides sufficient
supervision for cascade routing.

\section{Conclusion}
\label{sec:conclusion}

We show that cascade routers can be trained without
correctness labels or frontier-model answers on
tasks with short, checkable responses.
Disagreement with an offline teacher provides
effective supervision because it captures much
of the cheap model's error signal, while routing
performance depends primarily on generation
features rather than the source of supervision.
Across seven preregistered studies, CasArt achieves
performance comparable to correctness-supervised
routers, with the main evaluation also establishing
parity with target-aware routing.

Our analysis further reveals that simple
generation-based scores recover much of the
performance of learned routers, and that additional
generations provide complementary uncertainty
signals.
These findings suggest that improving the
information available to cascade routers may be
more beneficial than refining their supervision.

\section*{Limitations}

\paragraph{Task and model coverage.}
Our evaluation focuses on English-language tasks
with short, comparable answers.
The applicability of CasArt to long-form generation
and tasks requiring subjective evaluation remains
unexplored.
Its effectiveness also depends on the relative
capabilities of the cheap and target models and
the reliability of teacher agreement.
Although we evaluate three cheap models, two
belong to the same model family, and the main
confirmatory evaluation uses a single frontier
target.

\paragraph{Supervision requirements.}
Although fitting CasArt requires neither correctness
labels nor target-model answers, labeled data and
frontier answers informed experimental development
and task selection.
Practical deployments still require evaluation
data to assess teacher agreement reliability,
verify routing performance, and calibrate escalation
budgets for specific accuracy requirements.
Label-free router fitting therefore does not
eliminate the need for deployment validation.

\paragraph{Computational trade-offs.}
CasArt does not consistently improve inference
costs over training-free confidence scores, and
the improvements of CasArt+1 over self-consistency
with confidence-based tie-breaking are modest
and do not extend to code generation.
When the teacher can be served at inference time,
direct disagreement provides a stronger routing
signal in our experiments.
Furthermore, on our hardware, cascades reduce
monetary cost rather than latency.
Hosted models may also restrict access to the
token log-probabilities used by CasArt.

\paragraph{Evaluation data and reproducibility.}
Some questions in the main evaluation originate
from public benchmark training splits and may
have been encountered during model pretraining.
Moreover, frontier-model outputs exhibit
call-to-call variability, and the evaluated API
versions were not pinned to dated snapshots.
Additional experimental details and protocol
limitations are provided in
Appendix~\ref{app:protocols}.

\bibliography{refs}

\appendix
\addtocontents{toc}{\protect\setcounter{tocdepth}{1}}
\begingroup\small\renewcommand{\contentsname}{Contents of the Appendix}\tableofcontents\endgroup

\section{Experimental Protocols and Study History}
\label{app:protocols}

\paragraph{Protocol registration.}
For each of the seven studies, an internal protocol specified the data splits, models, prompts, parsers, primary router, comparators, evaluation metrics, hypotheses, and statistical margins before held-out routing analysis. We recorded each protocol's SHA-256 hash. Table~\ref{tab:hashes} reports the protocol and analysis-code hashes, freezing dates, and outputs available at registration.

Registration did not occur at the same stage in every study. In studies 2, 3, 4, and 6, protocols preceded held-out answer generation, apart from four-question smoke tests in study 6. In studies 1, 5, and 7, open-model outputs were already available. Study 5 also reused Luna answers from studies 1, 2, and 4, so those answers and the earlier repair outcomes were known when that study was designed. Study 2's accidental printing of open-model holdout accuracies before analysis freezing is documented in Table~\ref{tab:amend}.

\paragraph{Analysis freezing and reuse of evaluation sets.}
For evaluations requiring new frontier-model answers, the analysis code was frozen and hashed in a \texttt{freeze.txt} file before those answers were generated. The reuse of existing frontier outputs in study 5 is recorded separately. In study 6, we tested the complete grading and analysis pipeline with teacher predictions as placeholder target answers. This test ranked held-out queries against the teacher rather than Luna; its output was discarded without inspection before freezing.

Each held-out set received one primary analysis within its original study, except study 1, which was rerun to add a secondary target. Later studies and exploratory analyses sometimes reused these questions and outputs. They should therefore not be interpreted as independent replications on new data.

\paragraph{Amendments and registered outcomes.}
Changes to a protocol were appended with a date and a reason (Table~\ref{tab:amend}). No amendment changed a hypothesis, primary router, or metric after the corresponding held-out outputs existed. Table~\ref{tab:studiesfull} reports the main registered comparisons and their intervals. Study 1's noninferiority criterion required both Luna and Sol and counts as one joint test. Study 2 also tested whether CasArt was within one point of SC+1; this criterion was not met. Study 3's primary tests used MMLU-Pro and MATH with Luna; its positive Sol comparison was secondary.

The registered SC+1 comparisons in studies 1--5 used a fixed pseudo-random tie order. The main study and study 7 used the exact expectation over random tie orders. Subsequent analyses of earlier studies also average ties exactly and compare against confidence-based tie-breaking (Appendix~\ref{app:ties}). Against confidence ties, the main study's pooled margin was $+0.4$ [0.2, 0.5] points in the original run and $+0.25$ [0.06, 0.43] across four cheap-model runs; the corresponding Natural Questions margin was $+0.5$ [$-0.1$, 1.0]. Figure~\ref{fig:evidence}a summarizes the tie-averaged comparisons.

\begin{table*}[t]
\centering\footnotesize
\setlength{\tabcolsep}{4pt}\renewcommand{\arraystretch}{0.93}
\begin{adjustbox}{max width=\textwidth}
\begin{tabular}{@{}llrllll@{}}
\toprule
 & & & \textbf{No labels needed} & \textbf{Beats SC+1} & \textbf{Beats confidence} & \textbf{Beats SC+1 (conf.\ ties)} \\
 & Held-out set & $n$ & CasArt $-$ answer key ($>-1$) & CasArt+1 $-$ SC+1 ($>0$) & CasArt $-$ confidence ($>0$) & CasArt+1 $-$ SC+1 (conf.) \\
\midrule
\multicolumn{7}{@{}l}{\emph{Cheap model Qwen3-1.7B, teacher Qwen3-8B}} \\
1 & MMLU-Pro, Luna\smash{$^{a}$} & 500 & $+$0.5 [$-$0.5, 1.6]\smash{$^{\dagger}$}~\cmark & -- & $+$1.8 [0.2, 3.5]~\cmark & -- \\
 & MMLU-Pro, Sol\smash{$^{a}$} & 500 & $+$0.3 [$-$0.8, 1.3]\smash{$^{\dagger}$}~\cmark & -- & $+$1.1 [$-$0.5, 2.9]~\xmark & -- \\
2 & MATH & 500 & $-$0.1 [$-$0.5, 0.1]~\cmark & -- & $+$1.0 [$-$0.3, 2.1]~\xmark & -- \\
3 & MMLU-Pro, fresh & 1{,}000 & -- & $+$1.4 [0.7, 2.2]~\cmark & -- & \textcolor{black!55}{$+$0.4 [$-$0.2, 1.1]} \\
 & MATH, fresh & 1{,}000 & -- & $+$1.5 [1.0, 2.2]~\cmark & -- & \textcolor{black!55}{$+$0.1 [$-$0.1, 0.5]} \\
4 & MedQA & 500 & $+$0.3 [$-$0.8, 1.2]~\cmark & $+$2.0 [0.9, 3.0]~\cmark & \textcolor{black!55}{$+$2.5 [0.3, 4.3]} & \textcolor{black!55}{$+$1.0 [$-$0.1, 2.0]} \\
 & FinQA & 500 & $+$0.3 [$-$0.7, 1.4]\smash{$^{\dagger}$}~\cmark & $+$1.8 [0.4, 3.0]~\cmark & \textcolor{black!55}{$+$0.8 [$-$0.4, 2.0]} & \textcolor{black!55}{0.0 [$-$0.7, 0.7]} \\
 & Code & 410 & $+$0.3 [$-$0.04, 0.7]\smash{$^{\dagger}$}~\cmark & $-$2.0 [$-$4.0, $-$0.2]~\xmark & \textcolor{black!55}{$+$0.2 [$-$0.8, 1.1]} & \textcolor{black!55}{$-$0.6 [$-$1.4, 0.3]} \\
\addlinespace[3pt]
\multicolumn{7}{@{}l}{\emph{Cheap model Qwen3-32B, teacher gpt-oss-120b}} \\
5 & MMLU-Pro & 500 & $+$0.6 [0.0, 1.0]~\cmark & $+$1.1 [0.2, 2.1]~\cmark & \textcolor{black!55}{$+$2.6 [1.2, 3.8]} & \textcolor{black!55}{$+$0.6 [0.0, 1.1]} \\
 & MATH & 500 & $-$0.1 [$-$0.3, 0.2]~\cmark & $+$1.2 [0.4, 2.1]~\cmark & \textcolor{black!55}{$+$1.5 [0.5, 2.6]} & \textcolor{black!55}{$+$0.3 [$-$0.1, 0.9]} \\
 & MedQA & 500 & $+$0.3 [0.1, 0.7]~\cmark & $+$1.5 [0.4, 2.7]~\cmark & \textcolor{black!55}{$+$1.6 [0.8, 2.6]} & \textcolor{black!55}{$+$0.7 [0.2, 1.4]} \\
 & Code & 410 & $+$0.1 [$-$0.1, 0.3]\smash{$^{\dagger}$}~\cmark & $-$0.6 [$-$2.2, 1.0]~\xmark & \textcolor{black!55}{$+$0.9 [$-$0.1, 1.9]} & \textcolor{black!55}{$-$0.2 [$-$1.0, 0.4]} \\
6 & \textbf{Main: three tasks, fresh} & 3{,}707 & $+$0.1 [$-$0.04, 0.2]~\cmark & $+$1.3 [1.1, 1.5]~\cmark & \textcolor{black!55}{$+$1.1 [0.8, 1.5]} & \textcolor{black!55}{$+$0.3 [0.1, 0.4]} \\
7 & Natural Questions & 1{,}000 & $-$0.2 [$-$0.6, 0.3]\smash{$^{\dagger}$}~\cmark & $+$2.1 [1.2, 2.9]~\cmark & \textcolor{black!55}{$+$0.1 [$-$0.3, 0.6]} & \textcolor{black!55}{$+$0.5 [$-$0.1, 1.0]} \\
\bottomrule
\end{tabular}
\end{adjustbox}

\caption{\textbf{Complete registered study comparisons.}
Differences in mean lift (accuracy points, 95\% intervals); the target is Luna unless specified.
\cmark/\xmark: the preregistered criterion was met/not met; grey entries are exploratory.
SC+1 uses one additional cheap-model sample. Its random-tie results retain the fixed pseudo-random ordering used in studies 1--5, whereas the last column uses confidence-based tie-breaking.
This distinction explains differences from the tie-averaged results in Table~\ref{tab:studies}; see Appendix~\ref{app:ties}.
$^{\dagger}$The answer-key router does not clearly outperform confidence in this setting (Table~\ref{tab:nicheck}).
$^{a}$Study 1's primary router uses hidden states, and its joint criterion requires both targets.
For study 6, the last column averages four cheap-model runs; its other tests appear in Table~\ref{tab:maintests}.
Study 5 reuses earlier Luna answers. The Mistral replication appears in Appendix~\ref{app:panel3}.}
\label{tab:studiesfull}
\end{table*}

\begin{table*}[t]
\centering\footnotesize
\setlength{\tabcolsep}{3pt}
\begin{tabular}{@{}p{0.16\textwidth}p{0.20\textwidth}p{0.20\textwidth}p{0.12\textwidth}p{0.25\textwidth}@{}}
\toprule
Study & Protocol & Analysis code & Frozen & Held-out answers existing when the protocol was written\\
\midrule
1. MMLU-Pro & \texttt{b54af5dd26a6e67d} & \texttt{1c3493171a73ff49} & 2026-10-21 & Qwen3-1.7B, 8B and 14B\\
2. MATH & \texttt{8d9a184a2089996d} & \texttt{c41a947c7c3a0141} & 2026-11-08 & none\\
3. Fresh confirmation & \texttt{d3e5ea847f67da49} & \texttt{75c8fd3b8daecce2} & 2026-11-09 & none\\
4. Applications & \texttt{8457fcb437fd622f} & \texttt{d0a49db017fe29d1} & 2026-11-11 & none\\
5. Realistic setup & \texttt{d8380b68ad1489fd} & \texttt{48bc42aa7d7cef1c} & 2026-11-16 & Qwen3-32B, gpt-oss-120b, Luna\\
6. Main confirmation & \texttt{263539523e894ae0} & \texttt{a569c1eb2a81c2ae} & 2026-11-29 & none\\
7. Open-ended answers & \texttt{248e43d1f84423fa} & \texttt{1c9982d05aed0699} & 2026-11-29 & Qwen3-32B, gpt-oss-120b\\
\bottomrule
\end{tabular}
\caption{Protocol and analysis-code hashes recorded at freezing.
The table shows the first 16 hexadecimal digits of each SHA-256 hash; full hashes and files are \artifacts.
The final column records which held-out outputs already existed when each protocol was written.
Hashes incorporate documented amendments; the pre-amendment protocol hashes for studies 2 and 6 begin \texttt{0b4683dd} and \texttt{941925fc}, respectively.
Records for later preregistered analyses in Appendices~\ref{app:round3}--\ref{app:panel3} are also included in the supplementary materials.}
\label{tab:hashes}
\end{table*}

\begin{table*}[t]
\centering\small
\begin{tabular}{p{0.16\linewidth}p{0.78\linewidth}}
\toprule
Study & Amendment (made before the held-out analysis, except study 1's re-run) \\
\midrule
1. MMLU-Pro & Holdout re-run once to add Qwen3-32B as a secondary target; primary numbers unchanged. \\
2. MATH & Context length raised from 4{,}096 to 4{,}608 tokens after prompt-length assertions failed; holdout accuracies of the open models were printed by mistake before freezing and are disclosed. \\
3. Fresh confirmation & MATH context length 4{,}608 $\rightarrow$ 4{,}800 tokens. \\
4. Applications & Code self-consistency agreement re-run with early stopping after the first execution job hit its time limit; no analysis had been run. \\
6. Main confirmation & Before any output: token log-probabilities saved for the answer-line confidence; ties handled in exact expectation instead of an average over 100 sampled orders (the limit of the pre-specified average). \\
7. Open-ended answers & Run without the 200-question screen; training-split agreement statistics were recorded in the protocol before freezing, and the 200 screening questions were reported as a secondary set. \\
\bottomrule
\end{tabular}
\caption{Documented protocol amendments.
Except for the explicitly identified study 1 reanalysis, amendments preceded the corresponding held-out routing analysis.}
\label{tab:amend}
\end{table*}

\paragraph{Method development and unsuccessful tests.}
Study 1's labeled validation set informed feature selection. After the primary hidden-state router failed its confidence comparison on Sol, subsequent studies adopted the text-based router. CasArt+1 was developed after studies 1 and 2. Three registered tests involving routers without extra samples were unsuccessful: superiority to confidence in study 1 on Sol and in study 2, and noninferiority to SC+1 in study 2. The main study's descriptive cost analysis, H4, also did not favor CasArt without resampling (Table~\ref{tab:h4}). Study 6 provides the principal confirmation of the final method on questions unused in earlier routing analyses.

\paragraph{Scope and remaining uncertainties.}
The task screen favored settings with reliable teacher agreement, and full routing evaluations were not completed on the excluded settings. Published-router comparisons in study 1 partly reuse validation questions. The Natural Questions matching rule was not validated against human judgments, the code-generation failure remains unexplained, and robustness to a new Luna version is untested. The main study's teacher and frontier target also come from the same provider; additional model comparisons are reported separately.

\paragraph{Additional and incomplete experiments.}
Three further studies were preregistered and open-model answers were generated, but the planned routing analyses could not be completed because frontier answers were unavailable. These studies concerned weak generation signals, Swahili and Japanese questions, and previously excluded settings (SuperGPQA and FinQA with Qwen3-32B). Their protocols and available outputs are included in the supplement. Other analyses examine additional cheap-model computation (Appendix~\ref{app:compute}), an open target for studies 1--4 (Appendix~\ref{app:gptoss}), final-answer distillation (Appendix~\ref{app:distill}), and speculative decoding (Appendix~\ref{app:specdec}).

\section{Implementation Details}
\label{app:details}

The proof of Proposition~\ref{prop:sufficient} and the discussion of unequal escalation costs are collected in Appendix~\ref{app:theory}.

\subsection{Prompting and Answer Parsing}

Multiple-choice prompts request step-by-step reasoning followed by a final line of the form ``\#\#\#\# X''. The parser extracts the letter after the last ``\#\#\#\#'' and falls back to a final boxed letter. Parser development used training outputs only; an earlier, stricter parser accepted 14 of 40 smoke-test answers.

For MATH and FinQA, the parser extracts the final \verb|\boxed{}| expression. For code, it extracts the final fenced Python block. Programs run in a network-isolated sandbox with a 4~GB memory limit and a 6-second timeout per test input, using at most 20 test inputs per problem. Unparseable answers are counted as incorrect and as disagreements.

\subsection{Decoding and Output Variability}

Qwen models generate their initial answers greedily with thinking disabled. Generation limits are 1{,}536 tokens for multiple-choice tasks, 3{,}072 for MATH, and 6{,}144 for code. Additional samples use temperature 0.7 and top-$p=0.95$. The gpt-oss-120b teacher uses reasoning effort ``medium'', and only its final channel is parsed. Luna and Sol use default API settings.

Greedy decoding does not make the recorded batched runs bit-reproducible. Two Qwen3-32B runs agreed on 85\% of final answers, while Luna samples agreed on approximately 93\%. We distinguish results from the original generations from analyses using regenerated answers.

\subsection{Router Features and Hyperparameters}

TF-IDF uses word unigrams and bigrams, a minimum document frequency of 3, and at most 50{,}000 features. Scalar features are standardized using the training queries. Logistic regressions use scikit-learn's $L_2$ penalty \citep{pedregosa2011sklearn}, with inverse regularization strength set to 1. This value was selected in study 1 by five-fold cross-validation for predicting disagreement, from the candidate values $\{0.1,1\}$, and was fixed in later studies.

The primary hidden-state router in study 1 uses layer 21 of Qwen3-1.7B at the final answer token, projected to 256 dimensions by PCA. Text-based variants in studies 1--3 use the additional scalar features described below. CasArt+1's combiner is fitted using five-fold cross-fitted router scores on the training queries.

\subsection{Feature Variations Across Studies}
\label{app:fourfeat}

The early text routers use more scalar features than the final specification in Section~\ref{sec:router}. On MMLU-Pro, these include answer-option probabilities, subject, and question length. On MATH, they include answer-span log-probability, subject, a level-5 indicator, and question length. Within each study, the answer-key router receives the same features, so the supervision comparison holds the input representation fixed. Confidence and self-consistency do not use all of these additional inputs.

Table~\ref{tab:fourfeat} refits the text routers with scalar inputs restricted to the final four generation features. This post-hoc analysis preserves the direction and significance status of the comparisons against confidence and SC+1. On study 1's Sol target, the text router's difference from the answer-key router becomes $-0.5$ [$-1.2$, 0.2] points, so its interval crosses the one-point noninferiority margin. This is a secondary comparison; study 1's primary hidden-state router is unchanged.

\begin{table*}[t]
\centering\footnotesize
\begin{adjustbox}{max width=\textwidth}\begin{tabular}{@{}llcccc@{}}
\toprule
Study, target & Scalars & CasArt $-$ answer key & CasArt $-$ confidence & CasArt+1 $-$ SC+1 & CasArt+1 $-$ SC+1 (conf.\ ties) \\
\midrule
1 MMLU-Pro, Luna & registered & $+0.1$ [$-$0.6, 0.7] & $+2.0$ [0.4, 3.7] & -- & -- \\
 & four scalars & 0.0 [$-$0.8, 0.5] & $+1.8$ [0.1, 3.5] & -- & -- \\
1 MMLU-Pro, Sol & registered & $-0.1$ [$-$0.9, 0.7] & $+2.5$ [0.9, 4.1] & -- & -- \\
 & four scalars & $-0.5$ [$-$1.2, 0.2] & $+1.9$ [0.3, 3.8] & -- & -- \\
2 MATH, Luna & registered & $-0.1$ [$-$0.5, 0.1] & $+1.0$ [$-$0.3, 2.1] & -- & -- \\
 & four scalars & $-0.2$ [$-$0.5, 0.1] & $+1.0$ [$-$0.2, 2.0] & -- & -- \\
3 MMLU-Pro, Luna & registered & $+0.5$ [$-$0.0, 1.1] & $+2.1$ [0.8, 3.4] & $+1.4$ [0.9, 2.0] & $+0.4$ [$-$0.2, 1.1] \\
 & four scalars & $+0.4$ [$-$0.1, 0.9] & $+2.3$ [0.9, 3.6] & $+1.6$ [1.0, 2.1] & $+0.6$ [$-$0.1, 1.3] \\
3 MMLU-Pro, Sol & registered & $+0.3$ [$-$0.2, 0.8] & $+1.7$ [0.4, 3.0] & $+1.5$ [0.9, 2.1] & $+0.4$ [$-$0.2, 1.0] \\
 & four scalars & $+0.2$ [$-$0.3, 0.7] & $+1.8$ [0.5, 3.1] & $+1.7$ [1.1, 2.3] & $+0.6$ [$-$0.2, 1.2] \\
3 MATH, Luna & registered & 0.0 [$-$0.2, 0.1] & $+1.6$ [0.9, 2.4] & $+1.7$ [1.2, 2.2] & $+0.1$ [$-$0.1, 0.5] \\
 & four scalars & 0.0 [$-$0.2, 0.1] & $+1.5$ [0.9, 2.2] & $+1.6$ [1.2, 2.1] & $+0.1$ [$-$0.2, 0.4] \\
\bottomrule
\end{tabular}\end{adjustbox}
\caption{Sensitivity to the scalar feature set in studies 1--3.
Text-based routers use either the registered scalar features or the four generation features in Section~\ref{sec:router}.
Entries are paired differences in mean lift (accuracy points, 95\% intervals), with random ties averaged exactly.
The primary hidden-state router in study 1 is not affected by this analysis.}
\label{tab:fourfeat}
\end{table*}

\subsection{Tie Handling}
\label{app:ties}

A routing score with ties partitions queries into groups with equal scores. If the escalation boundary falls within a tied group of size $K$ and selects $j$ of its members, each member is selected with probability $j/K$ under uniform random tie-breaking. The group's expected contribution to the sum of escalation gains is
\[
\frac{j}{K}\sum_{i\in\mathrm{group}}g_i.
\]
Dividing by the total number of queries gives its contribution to cascade accuracy. Computing this expectation exactly is equivalent to averaging over all random orders of tied queries.

The registered analyses of studies 1--5 used one fixed pseudo-random order. Changing that order moved the FinQA margin over SC+1 from $+1.8$ to $+0.7$ points. We therefore use exact tie-averaged values in Section~\ref{sec:results} and Table~\ref{tab:studies}. Table~\ref{tab:studiesfull} and the individual study tables retain the original registered values. Study 6 and study 7 used exact expectations from the outset.

\subsection{Statistical Estimation and Figure Provenance}

Bootstrap intervals generally use 1{,}000 resamples. Appendix~\ref{app:cpu6} uses 2{,}000, while some exploratory pooled analyses use 300--500. Figure~\ref{fig:evidence}b uses study 1 for MMLU-Pro with Qwen3-1.7B, study 5 for code, study 7 for Natural Questions, and study 6 for the remaining rows.

\subsection{Computational Resources}

For one task with 3{,}000 queries, greedy generation and two additional samples took 15--40 minutes with Qwen3-32B and 3--8 minutes with gpt-oss-120b on two A100 80GB GPUs using vLLM \citep{kwon2023vllm}. Router fitting and evaluation take minutes on a CPU. The 50 refits in Table~\ref{tab:robust} took approximately ten minutes on eight CPU cores.

\section{Models, Datasets, and Licenses}
\label{app:assets}

Table~\ref{tab:assets} records the model and dataset versions and the licenses stated on the corresponding Hugging Face cards or, for FinQA and BIRD, in the original repositories. These resources were used for research experiments.

\paragraph{Benchmark splits.}
All MMLU-Pro questions come from the benchmark's test split. The MATH evaluations in studies 2 and 5 use its test split; study 3 and the main study's 707 fresh MATH questions use its public training split because the test questions had already been used. MedQA evaluations in studies 4 and 5 use the test split, whereas the main study's 1{,}500 fresh questions use its public training split.

Throughout the paper, \emph{fresh} means unused in earlier routing analyses, not necessarily unseen during the language models' pretraining. Results on public test splits also do not establish absence of model pretraining exposure. On the test-split evaluations in studies 2, 4, and 5, CasArt remained within one point of the answer-key router (Table~\ref{tab:studiesfull}).

\paragraph{MATH training composition.}
The router's 2{,}000 MATH training queries contain 1{,}538 questions from the benchmark test split and 462 from its training split. Qwen3-32B accuracy is 80\% and 75\% on these subsets, respectively, and 76\% on the fresh evaluation questions. These aggregate accuracies do not establish whether individual questions appeared in model pretraining.

Mistral-Small-24B accuracy is 59\%, 82\%, and 83\% on the same three sets. Its router therefore trains primarily on a subset with lower observed cheap-model accuracy than the fresh evaluation set. MATH is also the task on which CasArt trails the answer-key router with Mistral (Appendix~\ref{app:panel3}). Refitting on the 462 benchmark-training-split queries reduces the deficit from 0.42 to 0.11 [$-0.14$, 0.41] points. However, using an equally sized benchmark-test-split subset also reduces it to 0.21. These exploratory comparisons do not isolate a causal effect of the source split.

\begin{table}[t]
\centering\footnotesize
\setlength{\tabcolsep}{2pt}
\begin{tabular}{@{}lll@{}}
\toprule
Asset & Version & License \\
\midrule
Qwen3-1.7B & 70d244cc & Apache 2.0 \\
Qwen3-8B & b968826d & Apache 2.0 \\
Qwen3-14B & 40c06982 & Apache 2.0 \\
Qwen3-32B & 9216db57 & Apache 2.0 \\
gpt-oss-120b & b5c939de & Apache 2.0 \\
Mistral-Small-24B-Instruct & 8f4e4ef3 & Apache 2.0 \\
ModernBERT-base & 8949b909 & Apache 2.0 \\
\midrule
MMLU-Pro & b189ec76 & MIT \\
MATH & 21a56338 & MIT \\
MedQA (4 options) & -- & CC BY 4.0 \\
FinQA & -- & MIT \\
Natural Questions (open) & -- & CC BY-SA 3.0 \\
CodeContests & -- & CC BY 4.0 \\
LiveCodeBench & -- & CC \\
SuperGPQA (screen only) & -- & ODC-BY \\
BIRD (screen only) & dev 2024-06-27 & CC BY-SA 4.0 \\
\bottomrule
\end{tabular}
\caption{Model and dataset versions and licenses recorded for the experiments.
Model revisions are abbreviated commit identifiers; -- denotes an unspecified revision in the experimental record.}
\label{tab:assets}
\end{table}

\paragraph{Frontier API configurations.}
We queried the API using the model names \texttt{gpt-5.6-luna} and \texttt{gpt-5.6-sol}, without dated snapshots. Luna answered the original queries between October 19 and November 29, 2026; repeated queries were run on December 4 and 6. The December responses, the only responses for which the returned model name was stored, reported \texttt{gpt-5.6-luna}. Sol answered between October 19 and November 9, 2026. These records identify the requested endpoints and observed call dates but do not establish that the underlying model weights were unchanged throughout.

\section{Theoretical Analysis}
\label{app:theory}

\subsection{Proof of Proposition~\ref{prop:sufficient}}
\label{app:proof}

All probabilities below remain conditional on the observed features $\phi$; we suppress this dependence where convenient. Write
\[
b=\Pr(c=1,D=1\mid\phi).
\]
The proposition assumes that $b$, $\kappa_s$, $\kappa_d$, and $\delta$ are constant in $\phi$. The cheap-model error probability $e_C$ and shared-error fraction $m$ may vary with $\phi$.

An answer-key error predictor ranks by $e_C$, corresponding to $\lambda=0$ in Equation~\eqref{eq:discount}. Since the probability of a shared mistake is $m e_C$, Equation~\eqref{eq:disagree} gives
\[
\Pr(D=1\mid\phi)=(1-m)e_C+b.
\]
The additive term $b$ is constant, so disagreement induces the ranking of $(1-m)e_C$, corresponding to $\lambda=1$.

Partitioning queries into shared mistakes, other cheap-model errors, and correct cheap-model answers yields
\[
e_T=\kappa_s m e_C+\kappa_d(1-m)e_C+\delta(1-e_C).
\]
Substituting into Equation~\eqref{eq:identity},
\[
\begin{split}
\mathbb{E}[g\mid\phi]
&=e_C-e_T\\
&=\bigl(1-\kappa_d+\delta-(\kappa_s-\kappa_d)m\bigr)e_C-\delta\\
&=(1-\kappa_d+\delta)(1-\rho m)e_C-\delta,
\end{split}
\]
where
\[
\rho=\frac{\kappa_s-\kappa_d}{1-\kappa_d+\delta}.
\]
Because $\kappa_d<1$, the coefficient $1-\kappa_d+\delta$ is positive. It and the additive term $-\delta$ are constant in $\phi$, so expected gain induces the ranking of $(1-\rho m)e_C$.

Since $\kappa_s\leq1$ and $\delta\geq0$, we have $\rho\leq1$, with equality exactly when $\kappa_s=1$ and $\delta=0$. If $m$ is constant and $m<1$, then $1-\lambda m>0$ for $\lambda\in\{0,\rho,1\}$. Each score is consequently a positive affine transformation of $e_C$, and all three rankings coincide. \hfill$\square$

\paragraph{Interpretation of $\rho$.}
The proposition does not require $\rho\geq0$. A nonnegative discount corresponds to $\kappa_s\geq\kappa_d$: shared mistakes are at least as likely to defeat the target as other cheap-model errors. If $\kappa_s<\kappa_d$, then $\rho<0$, and shared mistakes instead receive greater weight in expected gain. The ranking result remains valid.

\subsection{Unequal Escalation Costs}

The fixed-fraction objective assumes that each escalation consumes the same unit of budget. With query-dependent escalation costs and a monetary budget, selecting a subset becomes a knapsack problem. Ordering by expected gain per unit cost solves its fractional relaxation, not the general discrete problem. Under an upper-bound budget, queries with negative expected gain need not be escalated.

CasArt ranks by predicted disagreement without explicitly optimizing query-dependent token costs. Section~\ref{sec:cost} evaluates the resulting cost--accuracy trade-off. A high target error rate alone does not imply that target error dominates the ranking; what matters is how $e_T(\phi)$ varies relative to $e_C(\phi)$ across queries.

\section{Complete Study Results}
\label{app:studies}

The following subsections report the individual study results, including unsuccessful hypotheses. Unless otherwise indicated, the study tables retain the registered analysis conventions; later tie-averaged comparisons are identified separately.

\subsection{Study 1: MMLU-Pro Across Five Targets}
\label{app:study1}

Table~\ref{tab:models} reports the target accuracies and repair/damage rates on the 500-question holdout. Tables~\ref{tab:holdout} and~\ref{tab:paired} report routing lift and paired comparisons; Table~\ref{tab:validation} reports the development split.

The primary hidden-state router exceeds confidence by $+1.8$ [0.2, 3.5] points with Luna and $+1.1$ [$-0.5$, 2.9] with Sol. The registered hypothesis required a positive margin on both targets and was therefore not supported. Noninferiority to the answer-key router was established on both: $+0.5$ [$-0.5$, 1.6] with Luna and $+0.3$ [$-0.8$, 1.3] with Sol.

Confidence achieves 4.0 points of mean lift on both frontier-target holdouts, compared with 2.8 and 3.2 on validation. Its stronger held-out performance reduces the router's apparent advantage relative to development. No router clearly improves over confidence with the 8B or 14B target. Qwen3-32B also behaves similarly to these intermediate targets, rather than falling between them and the frontier targets as anticipated.

\begin{table}[t]
\centering\footnotesize
\begin{adjustbox}{max width=\columnwidth}\begin{tabular}{lrrr}
\toprule
Target & Accuracy & Repair & Damage \\
\midrule
Qwen3-8B (teacher) & 66.2 & 24.4 & 5.6 \\
Qwen3-14B & 67.4 & 26.6 & 6.6 \\
Qwen3-32B & 70.0 & 27.8 & 5.2 \\
Luna & 89.4 & 43.8 & 1.8 \\
Sol & 90.8 & 45.4 & 2.0 \\
\bottomrule
\end{tabular}\end{adjustbox}
\caption{Target-model performance on the 500-question study 1 holdout.
All values are percentages. Repair and damage denote the shares of all questions on which escalation corrects or invalidates the answer of Qwen3-1.7B, whose accuracy is 47.4\%.}
\label{tab:models}
\end{table}

\begin{table*}[t]
\centering\footnotesize
\begin{adjustbox}{max width=\linewidth}\begin{tabular}{llccccc}
\toprule
Features & Training signal & To 8B (teacher) & To 14B & To 32B & To Luna & To Sol \\
\midrule
--- & none (confidence) & 1.8 [0.2, 3.3] & 2.6 [0.8, 4.1] & 1.6 [0.0, 3.2] & 4.0 [2.4, 5.6] & 4.0 [2.4, 5.6] \\
Text & answer key & 2.0 [0.6, 3.6] & 1.8 [0.2, 3.4] & 1.9 [0.3, 3.5] & 5.9 [4.3, 7.3] & 6.6 [5.0, 8.0] \\
Text & disagreement & 1.5 [$-$0.1, 3.0] & 1.3 [$-$0.4, 3.1] & 1.5 [$-$0.1, 3.0] & 6.0 [4.4, 7.4] & 6.5 [5.0, 7.9] \\
Answer hidden & answer key & 2.0 [0.4, 3.5] & 1.8 [0.2, 3.4] & 1.4 [$-$0.2, 3.0] & 5.2 [3.6, 6.7] & 4.8 [3.2, 6.4] \\
\textbf{Answer hidden} & \textbf{disagreement} & \textbf{2.4 [0.9, 4.0]} & \textbf{2.3 [0.7, 4.0]} & \textbf{1.6 [0.0, 3.3]} & \textbf{5.8 [4.2, 7.3]} & \textbf{5.1 [3.6, 6.7]} \\
Prompt hidden & answer key & $-$0.9 [$-$2.4, 0.7] & $-$0.1 [$-$1.8, 1.7] & $-$0.7 [$-$2.3, 0.9] & 3.3 [1.6, 4.8] & 3.9 [2.2, 5.5] \\
Prompt hidden & disagreement & $-$0.6 [$-$2.2, 0.9] & $-$0.5 [$-$2.1, 1.2] & 0.0 [$-$1.8, 1.5] & 4.6 [2.9, 6.2] & 4.7 [2.9, 6.2] \\
\bottomrule
\end{tabular}
\end{adjustbox}
\caption{Study 1 holdout: mean lift over random escalation (accuracy points, 95\% bootstrap intervals) on 500 questions.
Routers are trained on disagreement with Qwen3-8B or on cheap-model errors identified by the answer key.
The other four targets are not used during router fitting.
Bold identifies the preregistered primary router; text and prompt variants are prespecified secondary comparisons.
Paired differences appear in Table~\ref{tab:paired}, and validation results in Table~\ref{tab:validation}.}
\label{tab:holdout}
\end{table*}

\begin{table*}[t]
\centering\footnotesize
\begin{adjustbox}{max width=\linewidth}\begin{tabular}{lccccc}
\toprule
Features & To 8B (teacher) & To 14B & To 32B & To Luna & To Sol \\
\midrule
\multicolumn{6}{l}{\emph{Disagreement minus answer key}} \\
Text & $-$0.5 [$-$1.3, 0.1] & $-$0.5 [$-$1.4, 0.3] & $-$0.4 [$-$1.2, 0.3] & +0.1 [$-$0.6, 0.7] & $-$0.1 [$-$0.9, 0.7] \\
Answer hidden & +0.5 [$-$0.6, 1.6] & +0.4 [$-$0.5, 1.6] & +0.2 [$-$0.9, 1.4] & +0.5 [$-$0.5, 1.6] & +0.3 [$-$0.8, 1.3] \\
Prompt hidden & +0.3 [$-$1.2, 1.6] & $-$0.4 [$-$1.8, 1.1] & +0.7 [$-$0.7, 2.0] & +1.4 [$-$0.1, 2.5] & +0.8 [$-$0.8, 2.1] \\
\multicolumn{6}{l}{\emph{Disagreement minus confidence}} \\
Text & $-$0.4 [$-$2.0, 1.4] & $-$1.2 [$-$3.0, 0.6] & $-$0.2 [$-$1.8, 1.6] & \textbf{+2.0 [0.4, 3.7]} & \textbf{+2.5 [0.9, 4.1]} \\
Answer hidden & +0.6 [$-$0.9, 2.5] & $-$0.3 [$-$2.1, 1.6] & $-$0.1 [$-$1.7, 1.7] & \textbf{+1.8 [0.2, 3.5]} & +1.1 [$-$0.5, 2.9] \\
Prompt hidden & \textbf{$-$2.4 [$-$4.5, $-$0.2]} & \textbf{$-$3.0 [$-$5.1, $-$0.7]} & $-$1.7 [$-$3.9, 0.7] & +0.6 [$-$1.6, 2.7] & +0.7 [$-$1.4, 2.8] \\
\multicolumn{6}{l}{\emph{Answer key minus confidence}} \\
Text & +0.2 [$-$1.2, 1.8] & $-$0.8 [$-$2.3, 0.9] & +0.3 [$-$1.3, 1.8] & \textbf{+1.9 [0.4, 3.4]} & \textbf{+2.6 [1.1, 4.1]} \\
Answer hidden & +0.1 [$-$1.4, 1.9] & $-$0.7 [$-$2.4, 1.0] & $-$0.3 [$-$1.8, 1.5] & +1.3 [$-$0.4, 2.9] & +0.8 [$-$0.8, 2.5] \\
Prompt hidden & \textbf{$-$2.7 [$-$4.7, $-$0.5]} & \textbf{$-$2.7 [$-$4.8, $-$0.3]} & \textbf{$-$2.4 [$-$4.5, $-$0.2]} & $-$0.7 [$-$2.8, 1.4] & $-$0.1 [$-$1.9, 2.1] \\
\bottomrule
\end{tabular}
\end{adjustbox}
\caption{Study 1: paired differences in mean lift on the holdout (accuracy points, 95\% bootstrap intervals).
Comparisons use the same bootstrap resamples. Bold denotes an interval excluding zero.
Differences are computed before rounding and can therefore differ by 0.1 from differences between rounded entries in Table~\ref{tab:holdout}.}
\label{tab:paired}
\end{table*}

\begin{table*}[t]
\centering\footnotesize
\begin{adjustbox}{max width=\linewidth}\begin{tabular}{llcccc}
\toprule
Features & Training signal & To 8B (teacher) & To 14B & To Luna & To Sol \\
\midrule
--- & none (confidence) & 2.1 [0.2, 3.7] & 2.0 [0.5, 3.5] & 2.8 [1.2, 4.3] & 3.2 [1.6, 4.7] \\
Text & answer key & 2.5 [0.9, 4.1] & 1.7 [0.2, 3.2] & 4.3 [2.7, 5.9] & 4.7 [3.0, 6.3] \\
Text & disagreement & 2.3 [0.5, 3.8] & 1.7 [0.2, 3.1] & 5.3 [3.6, 6.9] & 5.3 [3.7, 6.8] \\
Answer hidden & answer key & 2.9 [1.2, 4.5] & 1.8 [0.2, 3.6] & 4.5 [2.8, 6.1] & 4.4 [2.8, 6.0] \\
Answer hidden & disagreement & 3.1 [1.5, 4.7] & 2.7 [1.1, 4.3] & 5.4 [3.9, 6.9] & 5.5 [4.1, 7.1] \\
Prompt hidden & answer key & 0.3 [$-$1.3, 2.0] & $-$0.6 [$-$2.3, 1.0] & 1.5 [$-$0.2, 3.2] & 1.6 [$-$0.1, 3.3] \\
Prompt hidden & disagreement & 0.4 [$-$1.5, 1.9] & 0.1 [$-$1.5, 1.7] & 3.4 [1.7, 4.9] & 3.3 [1.5, 4.8] \\
\bottomrule
\end{tabular}
\end{adjustbox}
\caption{Study 1 development split: mean lift over random escalation (accuracy points, 95\% bootstrap intervals) on 500 validation questions.
Training hyperparameters are selected by cross-validation on the training queries.
Qwen3-32B validation outputs were generated after protocol freezing and are omitted from this pre-freeze summary.}
\label{tab:validation}
\end{table*}

\paragraph{Teacher and supervision variants.}
Replacing Qwen3-8B with Qwen3-14B increases the fraction of disagreements that are cheap-model errors from 88.9\% to 91.4\%, but changes routing lift to Luna by only $+0.1$ [$-0.3$, 0.6] points. In an exploratory validation comparison, a router trained on the 8B teacher's repair label achieves 2.1 points of lift to Luna, below confidence at 2.8. Routers trained on cheap-model errors achieve 4.3--4.5 points, and those trained on disagreement achieve 5.3--5.4, depending on the text or answer-hidden-state representation. Table~\ref{tab:validation} reports these latter comparisons but does not include the repair-label variant.

\paragraph{Where the router improves and which queries it misses.}
In exploratory pooled subject-level comparisons, the text router's largest margins over confidence occur in computer science (+6.6 points), business (+5.4), and mathematics (+4.2); it trails confidence in law, history, psychology, and philosophy. No per-subject intervals were computed.

Of the 437 pooled queries that Luna would repair, the router places 151 in the lower half of its ranking. The median cheap-model confidence on these queries is 0.9999, and only 29 are shared mistakes. Most of these missed repairs are therefore confident teacher disagreements that the learned router does not predict, rather than errors absent from the disagreement signal.

\subsection{Study 2: MATH Levels 4--5}
\label{app:math}

CasArt is noninferior to the answer-key router, with a difference of $-0.1$ [$-0.5$, 0.1] points (Table~\ref{tab:math}). This result is consistent with reliable teacher agreement: on the training problems where the two models agree, the cheap answer is incorrect only 5\% of the time.

CasArt exceeds answer-token confidence by 4.1 [2.3, 5.8] points, but its margin over whole-response confidence is 1.0 [$-0.3$, 2.1]. The registered superiority-to-confidence hypothesis was therefore not supported. SC+1 exceeds CasArt by 1.6 [0.3, 3.0] points, motivating the combination of a learned routing score with information from an additional generation (Section~\ref{sec:combiner}).

\begin{table*}[t]
\centering\small
\begin{adjustbox}{max width=\textwidth}\begin{tabular}{lcccc}
\toprule
Router & To Luna & Acc.\ 20\% & Acc.\ 40\% & To Qwen3-32B \\
\midrule
\textbf{CasArt (label-free, text)} & \textbf{8.6 [7.2, 9.8]} & \textbf{73.8} & \textbf{83.4} & \textbf{2.5 [1.0, 3.9]} \\
CasArt (label-free, hidden) & 9.2 [7.9, 10.5] & 75.4 & 84.4 & 2.9 [1.4, 4.3] \\
Answer-key router (text) & 8.7 [7.4, 10.0] & 73.8 & 83.6 & 2.5 [1.0, 3.9] \\
Confidence, answer tokens & 4.5 [3.0, 6.1] & 70.2 & 77.4 & 2.2 [0.7, 3.7] \\
Confidence, whole response & 7.6 [6.1, 8.9] & 73.0 & 82.8 & 2.2 [0.6, 3.9] \\
kNN, disagreement & 4.5 [3.0, 6.1] & 71.0 & 78.8 & $-$0.1 [$-$1.8, 1.5] \\
SC+1 & 10.3 [9.0, 11.5] & 73.6 & 88.0 & 5.6 [3.9, 7.1] \\
SC+2 & 12.0 [10.7, 13.0] & 75.0 & 89.4 & 6.7 [5.0, 8.0] \\
SC+5 & 12.6 [11.5, 13.4] & 75.8 & 90.4 & 7.1 [5.6, 8.4] \\
\bottomrule
\end{tabular}\end{adjustbox}
\caption{Study 2: MATH levels 4--5 on the preregistered 500-question holdout.
The target columns report mean lift (accuracy points, 95\% bootstrap intervals); Acc.\ 20\% and Acc.\ 40\% report cascade accuracy when that fraction is escalated to Luna.
Random escalation achieves 65.5\% and 73.0\% accuracy, respectively.
SC+$k$ uses $k$ additional Qwen3-1.7B samples. Bold identifies the primary text-based CasArt variant.}
\label{tab:math}
\end{table*}

\subsection{Study 3: Confirmatory Evaluation of CasArt+1}
\label{app:confirm}

Table~\ref{tab:hybrid} records the exploratory analyses of studies 1--2 that motivated CasArt+1. Study 3 evaluates the resulting router and combiner, fitted once on the original training queries, on 2{,}000 fresh questions (Table~\ref{tab:confirm}). The protocol, data specification, generation code, and analysis code were frozen before any model answered those questions. Before freezing, the analysis was checked against the earlier exploratory results.

CasArt+1 also improves over CasArt alone by $+1.0$ [0.2, 1.7] points on MMLU-Pro and $+1.4$ [0.9, 2.0] on MATH with Luna. Its differences from self-consistency with two additional samples are $-0.2$ [$-1.0$, 0.7] and $+0.2$ [$-0.4$, 0.8], respectively. These intervals do not establish an advantage in either direction.

\begin{table*}[t]
\centering\small
\begin{adjustbox}{max width=\textwidth}
\begin{tabular}{llrrrrrr}
\toprule
 & & \multicolumn{2}{c}{MMLU-Pro $\rightarrow$ Luna} & \multicolumn{2}{c}{MMLU-Pro $\rightarrow$ Sol} & \multicolumn{2}{c}{MATH $\rightarrow$ Luna} \\
Router & Extra & 20\% & 40\% & 20\% & 40\% & 20\% & 40\% \\
\midrule
Cheap model only (no escalation) & 0 & 44.7 & 44.7 & 44.7 & 44.7 & 58.0 & 58.0 \\
Random escalation & 0 & 52.7 & 60.7 & 53.4 & 62.1 & 65.3 & 72.6 \\
CasArt & 0 & 57.5 & 66.4 & 58.0 & 68.3 & 73.5 & 84.9 \\
\midrule
Self-consistency & 1 & 56.7 & 68.1 & 57.0 & 69.0 & 72.7 & 86.6 \\
\textbf{CasArt+1} & 1 & \textbf{57.8} & \textbf{68.3} & \textbf{58.3} & \textbf{69.3} & \textbf{73.9} & \textbf{86.8} \\
\midrule
Self-consistency & 2 & 58.5 & 68.9 & 59.0 & 70.2 & 74.1 & 87.0 \\
Self-consistency & 5 & 59.7 & 69.9 & 60.4 & 71.1 & 75.1 & 88.9 \\
\midrule
Frontier model only & 0 & 84.8 & 84.8 & 88.2 & 88.2 & 94.4 & 94.4 \\
\midrule
\multicolumn{2}{l}{Pre-registered test: CasArt+1 $-$ self-consistency (1)} & \multicolumn{2}{c}{\textbf{+1.4 [0.7, 2.2]}} & \multicolumn{2}{c}{\textbf{+1.6 [0.8, 2.4]}} & \multicolumn{2}{c}{\textbf{+1.5 [1.0, 2.2]}} \\
\bottomrule
\end{tabular}
\end{adjustbox}
\caption{Study 3: preregistered confirmation on 2{,}000 fresh questions, with 1{,}000 per benchmark.
The upper block reports cascade accuracy (\%) at 20\% and 40\% escalation.
Extra denotes additional cheap-model answers per query; bold marks the higher accuracy among the one-extra-sample methods.
The final row gives the registered difference in mean lift over budgets of 5--60\% (accuracy points, 95\% bootstrap intervals), using the registered fixed tie order.
Table~\ref{tab:tiebreak} reports the corresponding exact tie-averaged differences: $+1.4$, $+1.5$, and $+1.7$.}
\label{tab:confirm}
\end{table*}

\begin{table*}[t]
\centering\small
\begin{adjustbox}{max width=\textwidth}
\begin{tabular}{lccccc}
\toprule
 & Extra & \multicolumn{2}{c}{MMLU-Pro} & \multicolumn{2}{c}{MATH} \\
Router & per problem & Luna & Sol & Luna & Qwen3-32B \\
\midrule
CasArt & 0 & 5.7 & 5.9 & 8.8 & 2.7 \\
SC+1 & 1 & 4.8 & 4.9 & 9.9 & 5.7 \\
\textbf{CasArt+1} & 1 & \textbf{6.2} & \textbf{6.5} & \textbf{11.0} & 5.1 \\
SC+2 & 2 & 6.6 & 6.5 & 11.5 & 6.7 \\
CasArt+2 & 2 & 7.0 & 7.0 & 11.8 & 5.9 \\
SC+5 & 5 & 7.7 & 7.7 & 12.2 & 7.0 \\
\bottomrule
\end{tabular}
\end{adjustbox}
\caption{Exploratory analysis that motivated CasArt+1.
Mean lift (accuracy points) on the pooled validation and held-out questions of studies 1--2, with 1{,}000 questions per benchmark.
Extra counts additional Qwen3-1.7B samples per query.
CasArt+$k$ and SC+$k$ use the same number of extra samples.}
\label{tab:hybrid}
\end{table*}

\subsection{Study 4: Additional Applications}
\label{app:apps}

MedQA, FinQA, and standard-input code generation passed the 200-question task screen. CasArt meets the noninferiority criterion against the answer-key router on all three tasks (Table~\ref{tab:apps}). CasArt+1 improves over SC+1 on MedQA and FinQA and performs similarly to SC+2, but underperforms SC+1 on code.

The CodeContests training set has a low solution rate (11\%) and a high disagreement rate (88\%). These properties motivated subsequent controls, but neither class balancing nor training on a small in-distribution set recovered an advantage over SC+1 (Appendix~\ref{app:controls}, Table~\ref{tab:code}). The cause of the code result therefore remains unresolved.

\begin{table*}[t]
\centering\small
\begin{adjustbox}{max width=\textwidth}\begin{tabular}{lcccc}
\toprule
Router & Extra & MedQA & FinQA & Code \\
\midrule
CasArt & 0 & 3.3 [1.8, 4.8] & 4.3 [2.7, 5.9] & 1.6 [$-$0.1, 3.2] \\
Answer-key router & 0 & 3.1 [1.5, 4.6] & 4.1 [2.4, 5.6] & 1.3 [$-$0.4, 3.0] \\
Confidence & 0 & 0.9 [$-$0.6, 2.5] & 3.5 [1.9, 4.9] & 1.4 [$-$0.2, 3.2] \\
Self-consistency & 1 & 1.3 [$-$0.1, 3.0] & 3.7 [2.3, 5.5] & 3.8 [2.1, 5.5] \\
\textbf{CasArt+1} & 1 & \textbf{3.4 [1.9, 4.9]} & \textbf{5.5 [4.1, 7.3]} & 1.7 [0.1, 3.5] \\
Self-consistency & 2 & 3.0 [1.5, 4.7] & 5.3 [3.8, 6.9] & 3.8 [2.1, 5.3] \\
Self-consistency & 5 & 3.9 [2.4, 5.5] & 6.3 [4.6, 7.9] & 3.1 [1.4, 4.6] \\
\midrule
H1: CasArt+1 $-$ SC+1 & & \textbf{+2.0 [0.9, 3.0]} & \textbf{+1.8 [0.4, 3.0]} & $-$2.0 [$-$4.0, $-$0.2] \\
H2: CasArt $-$ answer-key & & +0.3 [$-$0.8, 1.2] & +0.3 [$-$0.7, 1.4] & +0.3 [0.0, 0.7] \\
\bottomrule
\end{tabular}\end{adjustbox}
\caption{Study 4: preregistered application results with Luna as the target.
Entries report mean lift (accuracy points, 95\% bootstrap intervals); Extra counts additional cheap-model samples.
Cheap-model/Luna accuracies are 45.6\%/95.2\% for MedQA ($n=500$), 58.2\%/80.2\% for FinQA ($n=500$), and 22.0\%/67.3\% for code ($n=410$).
The bottom rows report paired hypothesis tests.}
\label{tab:apps}
\end{table*}

\subsection{Study 5: A Larger Cheap Model}
\label{app:scale}

Study 5 replaces the small-model configuration with Qwen3-32B and gpt-oss-120b while reusing the held-out questions and Luna answers from earlier studies. FinQA was excluded after screening because Luna exceeded Qwen3-32B accuracy by only three points.

At 40\% escalation, CasArt+1 with Qwen3-32B is 2.0, 1.4, and 1.8 accuracy points below Luna-only performance on MMLU-Pro, MATH, and MedQA, respectively. With Qwen3-1.7B, the corresponding gaps are 17.8, 7.4, and 25.2 points (Table~\ref{tab:scale}). These comparisons separate the substantial effect of cheap-model capability from differences between routing scores.

\begin{table*}[t]
\centering\small
\begin{adjustbox}{max width=\linewidth}\begin{tabular}{lcccccccc}
\toprule
 & \multicolumn{2}{c}{MMLU-Pro} & \multicolumn{2}{c}{MATH} & \multicolumn{2}{c}{MedQA} & \multicolumn{2}{c}{Code} \\
Router (extra cheap answers) & 20\% & 40\% & 20\% & 40\% & 20\% & 40\% & 20\% & 40\% \\
\midrule
\multicolumn{9}{l}{\emph{Qwen3-32B cheap model, gpt-oss-120b teacher}} \\
32B only (no escalation) & 71.8 & 71.8 & 78.4 & 78.4 & 83.0 & 83.0 & 37.6 & 37.6 \\
Confidence (0) & 79.4 & 82.2 & 88.0 & 91.8 & 87.2 & 89.2 & 45.4 & 53.4 \\
CasArt, label-free (0) & 81.8 & 85.6 & 90.2 & 93.6 & 88.8 & 91.0 & 46.1 & 54.4 \\
Self-consistency (1) & 82.4 & 86.2 & 90.6 & 93.2 & 89.6 & 91.2 & \textbf{46.8} & \textbf{55.9} \\
\textbf{CasArt+1 (1)} & \textbf{83.2} & \textbf{87.4} & \textbf{91.8} & \textbf{94.2} & \textbf{91.0} & \textbf{93.4} & 45.6 & 54.4 \\
\midrule
\multicolumn{9}{l}{\emph{Qwen3-1.7B cheap model, Qwen3-8B teacher (same questions)}} \\
1.7B only (no escalation) & 47.4 & 47.4 & 58.0 & 58.0 & 45.6 & 45.6 & 22.0 & 22.0 \\
CasArt+1 (1) & 61.2 & 71.6 & 74.6 & 88.2 & 58.8 & 70.0 & 31.5 & 43.2 \\
\midrule
Luna only (100\% escalated) & 89.4 & 89.4 & 95.6 & 95.6 & 95.2 & 95.2 & 67.3 & 67.3 \\
\midrule
H1: CasArt+1 $-$ SC+1 & \multicolumn{2}{c}{\textbf{+1.1 [0.2, 2.1]}} & \multicolumn{2}{c}{\textbf{+1.2 [0.4, 2.1]}} & \multicolumn{2}{c}{\textbf{+1.5 [0.4, 2.7]}} & \multicolumn{2}{c}{$-$0.6 [$-$2.2, 1.0]} \\
H2: CasArt $-$ answer-key router & \multicolumn{2}{c}{+0.6 [0.0, 1.0]} & \multicolumn{2}{c}{$-$0.1 [$-$0.3, 0.2]} & \multicolumn{2}{c}{+0.3 [0.1, 0.7]} & \multicolumn{2}{c}{+0.1 [$-$0.1, 0.3]} \\
CasArt $-$ confidence & \multicolumn{2}{c}{+2.6 [1.2, 3.8]} & \multicolumn{2}{c}{+1.5 [0.5, 2.6]} & \multicolumn{2}{c}{+1.6 [0.8, 2.6]} & \multicolumn{2}{c}{+0.9 [$-$0.1, 1.9]} \\
\midrule
Sent to Luna for Luna $-$ 1 pt: CasArt+1 / SC+1 & \multicolumn{2}{c}{\textbf{67\%} / 91\%} & \multicolumn{2}{c}{\textbf{32\%} / 59\%} & \multicolumn{2}{c}{\textbf{55\%} / 87\%} & \multicolumn{2}{c}{\textbf{64\%} / 78\%} \\
\bottomrule
\end{tabular}\end{adjustbox}
\caption{Study 5: routing with Qwen3-32B, gpt-oss-120b as teacher, and Luna as target.
Each held-out task contains 500 questions, except code ($n=410$).
The upper blocks report accuracy (\%) at 20\% and 40\% escalation and compare the two cheap-model configurations on the same questions.
The lower blocks report registered differences in mean lift (accuracy points, 95\% intervals) and escalation fractions required to reach Luna-only accuracy minus one point.
Qwen3-32B accuracy differs from Table~\ref{tab:models} because the answers come from separate batched greedy runs, which agree on 85\% of answers.}
\label{tab:scale}
\end{table*}

\subsection{Study 6: Main Confirmatory Evaluation}
\label{app:study6overview}

Study 6 evaluates the final method on 3{,}707 questions unused in earlier routing analyses. The primary results appear in Table~\ref{tab:main}, and the registered tests and training-calibrated cost comparison appear in Table~\ref{tab:maintests}. Appendix~\ref{app:round3} provides the main-study ablations and additional analyses. The Mistral replication and evaluations with regenerated cheap-model answers are reported in Appendix~\ref{app:panel3}.

\subsection{Study 7: Open-Ended Factual Answers}
\label{app:openqa}

Natural Questions permits free-form answers with multiple reference aliases. We use 2{,}000 questions from its training split for router fitting and 1{,}200 validation questions for evaluation: 1{,}000 held out and 200 reported as a secondary set. The study bypasses the task screen.

On the held-out set, Qwen3-32B accuracy is 33.9\% and Luna accuracy is 52.3\%. On the training set, the cheap model agrees with gpt-oss-120b on 42\% of questions, but 41\% of agreed answers are incorrect. Teacher agreement is therefore substantially less reliable than on the main multiple-choice and mathematical tasks. Table~\ref{tab:openqa} reports the registered routing comparisons.

\begin{table}[t]
\centering\footnotesize
\begin{adjustbox}{max width=\columnwidth}\begin{tabular}{lc}
\toprule
Router & Mean lift \\
\midrule
Confidence & 4.5 \\
Answer-key router & 4.8 \\
CasArt & 4.6 \\
SC+1 & 2.7 \\
\textbf{CasArt+1} & \textbf{4.7} \\
SC+2 & 3.8 \\
CasArt+2 & 4.9 \\
\midrule
H1: CasArt+1 $-$ SC+1 & $+2.1$ [1.2, 2.9] \\
H2: CasArt $-$ answer-key & $-0.2$ [$-$0.6, 0.3] \\
CasArt+2 $-$ SC+2 & $+1.2$ [0.4, 1.8] \\
Secondary set ($n=200$), H1 & $+1.1$ [$-$0.8, 2.8] \\
\bottomrule
\end{tabular}\end{adjustbox}
\caption{Study 7: Natural Questions results on 1{,}000 held-out questions.
Entries report mean lift (accuracy points); hypothesis-test rows include 95\% intervals.
The final row reports the separate 200-question secondary set.}
\label{tab:openqa}
\end{table}

\section{Robustness and Generalization}
\label{app:robustmain}

\subsection{Study 5 Robustness Checks}
\label{app:robust}

Table~\ref{tab:robust} evaluates exact tie averaging, exclusion of truncated answers, router refitting, held-out subjects, and cross-benchmark transfer. Across the first three checks, the study 5 margins change by at most 0.4 points. The held-out-subject comparisons show no loss in point estimates. Training on another benchmark reduces CasArt lift by approximately 0.3--0.4 points, although the reported intervals include zero. These results describe the evaluated shifts rather than establishing robustness to arbitrary distribution change.

\begin{table*}[t]
\centering\small
\setlength{\tabcolsep}{2.5pt}
\begin{adjustbox}{max width=\textwidth}\begin{tabular}{lcccc}
\toprule
 & MMLU-Pro & MATH & MedQA & Code \\
\midrule
As pre-registered (fixed tie order) & +1.1 [0.2, 2.1] & +1.2 [0.4, 2.1] & +1.5 [0.4, 2.7] & $-$0.6 [$-$2.2, 1.0] \\
Ties averaged & +1.3 [0.5, 2.2] & +1.0 [0.5, 1.9] & +1.6 [0.8, 2.6] & $-$0.4 [$-$1.5, 0.8] \\
Truncated answers excluded & +1.1 [0.2, 2.0] & +1.1 [0.3, 1.8] & +1.6 [0.9, 2.6] & $-$0.6 [$-$1.8, 0.6] \\
50 router refits & +1.1 $\pm$ 0.1 (100\%) & +1.0 $\pm$ 0.1 (100\%) & +1.2 $\pm$ 0.2 (100\%) & $-$0.4 $\pm$ 0.1 (0\%) \\
\midrule
Cost: CasArt+1 / SC+1 / SC+2 & \textbf{86\%} / 94\% / 94\% & \textbf{66\%} / 89\% / 71\% & \textbf{73\%} / 96\% / 96\% & \textbf{88\%} / 94\% / 95\% \\
Luna tokens per escalated query: CasArt / random & 755 / 539 & 1{,}081 / 672 & 562 / 440 & 2{,}627 / 1{,}630 \\
\midrule
 & \multicolumn{2}{c}{Leave one subject out} & \multicolumn{2}{c}{Trained on another benchmark} \\
 & MMLU-Pro & MATH & MMLU-Pro$\to$MedQA & MedQA$\to$MMLU-Pro \\
CasArt, shifted $-$ in-domain & +0.2 [$-$0.1, 0.5] & 0.0 [$-$0.3, 0.2] & $-$0.4 [$-$0.7, 0.1] & $-$0.3 [$-$0.6, 0.1] \\
CasArt+1, shifted $-$ SC+1 & +0.5 [0.0, 1.1] & +0.9 [0.4, 1.3] & +1.6 [1.1, 2.3] & +0.8 [0.3, 1.4] \\
\bottomrule
\end{tabular}\end{adjustbox}
\caption{Study 5 robustness checks with Qwen3-32B, gpt-oss-120b as teacher, and Luna as target.
Upper block: CasArt+1 minus SC+1 in mean lift (accuracy points, 95\% intervals), except the refit row, which reports mean $\pm$ standard deviation and the percentage of refits with a positive difference.
Middle block: token cost relative to Luna-only inference at the one-point accuracy threshold, and mean Luna tokens per escalated query at 40\% escalation.
Lower block: held-out-subject and cross-benchmark transfer results on pooled validation and held-out sets.}
\label{tab:robust}
\end{table*}

\subsection{Main-Study Refits and Regenerated Outputs}

The 50 registered bootstrap training refits yield a CasArt+1-minus-SC+1 margin of $+0.98\pm0.06$ points. Duplicated training queries can appear in different cross-fitting folds in this procedure, allowing information to pass between folds. A post-hoc correction that keeps all copies of each query in the same fold yields $+1.27\pm0.04$; refitting on 80\% subsamples without replacement yields $+1.29\pm0.02$ (Appendix~\ref{app:round3}). This issue concerns the bootstrap-refit procedure, not overlap between the original training and held-out evaluation sets.

The routing margins also persist without refitting when Luna answers 500 earlier holdout questions twice more in December, despite changes to 6--8\% of its answers (Appendix~\ref{app:round3}). A secondary target-aware ridge regression trained on net Luna gain exceeds CasArt only on MATH, where CasArt minus that comparator is $-0.5$ [$-1.0$, $-0.1$] points. Further results using regenerated cheap-model answers are reported in Appendix~\ref{app:panel3}.

\section{Exploratory Controls and Routing-Signal Analyses}
\label{app:controls}

Unless explicitly identified otherwise, the analyses in this section reuse existing outputs and were conducted after the primary registered analyses. Their purpose is to examine baseline strength, the effects of supervision, and the limits of the main comparisons.

\subsection{Self-Consistency Tie-Breaking and Answer Parsing}

SC+1 assigns each query to an agreement or disagreement group, leaving many queries tied. Ordering ties by cheap-model confidence requires no additional generation or fitting. Table~\ref{tab:tiebreak} compares CasArt+1 with both random and confidence-based tie-breaking.

Against confidence ties, CasArt+1 has a positive point estimate in 11 of 12 non-code settings and is level in the remaining setting; these signs do not imply that every interval excludes zero. On the main study, the pooled margin is $+0.36$ [0.16, 0.54] points in the original run and $+0.25$ [0.06, 0.43] over four cheap-model runs (Appendix~\ref{app:panel3}). With more samples, CasArt and confidence order ties similarly on MMLU-Pro and MATH, while CasArt is ahead by 0.2--0.3 points on MedQA (Table~\ref{tab:sck}; no intervals computed).

The registered SC+1 baseline also differs in its handling of unparseable cheap-model answers: unlike confidence and CasArt, it does not automatically escalate them first. Applying this rule raises its main-study mean lift from 4.47 to 4.66 points and reduces the registered H1 margin from 1.31 to 1.12. This parsing-policy control should be distinguished from the tie-breaking comparisons.

\begin{table*}[t]
\centering\small
\begin{adjustbox}{max width=\textwidth}\begin{tabular}{lccc}
\toprule
Setting & CasArt+1 $-$ SC+1 & CasArt+1 $-$ SC+1 (conf.\ ties) & SC+1 (conf.\ ties) $-$ SC+1 \\
\midrule
1.7B fresh, MMLU-Pro $\to$ Luna & $+1.4$ [0.9, 2.0] & $+0.4$ [$-$0.2, 1.1] & $+1.0$ [0.4, 1.6] \\
1.7B fresh, MMLU-Pro $\to$ Sol & $+1.5$ [0.9, 2.1] & $+0.4$ [$-$0.2, 1.0] & $+1.1$ [0.6, 1.7] \\
1.7B fresh, MATH & $+1.7$ [1.2, 2.2] & $+0.1$ [$-$0.1, 0.5] & $+1.6$ [1.1, 2.0] \\
1.7B, MedQA & $+1.3$ [0.4, 2.0] & $+1.0$ [$-$0.1, 2.0] & $+0.3$ [$-$0.4, 1.0] \\
1.7B, FinQA & $+1.1$ [0.2, 2.1] & $0.0$ [$-$0.7, 0.7] & $+1.1$ [0.3, 1.9] \\
1.7B, code & $-1.3$ [$-$2.6, 0.0] & $-0.6$ [$-$1.4, 0.3] & $-0.7$ [$-$2.2, 0.6] \\
32B study 5, MMLU-Pro & $+1.3$ [0.5, 2.2] & $+0.6$ [0.0, 1.1] & $+0.8$ [0.1, 1.4] \\
32B study 5, MATH & $+1.0$ [0.5, 1.9] & $+0.3$ [$-$0.1, 0.9] & $+0.8$ [0.2, 1.4] \\
32B study 5, MedQA & $+1.6$ [0.8, 2.6] & $+0.7$ [0.2, 1.4] & $+0.9$ [0.1, 1.6] \\
32B study 5, code & $-0.4$ [$-$1.5, 0.8] & $-0.2$ [$-$1.0, 0.4] & $-0.2$ [$-$1.3, 1.0] \\
32B, Natural Questions & $+2.1$ [1.2, 2.9] & $+0.5$ [$-$0.1, 1.0] & $+1.6$ [1.0, 2.1] \\
32B fresh, MMLU-Pro & $+1.2$ [0.8, 1.7] & $+0.2$ [$-$0.1, 0.6] & $+1.0$ [0.6, 1.4] \\
32B fresh, MATH & $+1.6$ [0.9, 2.1] & $+0.2$ [$-$0.2, 0.6] & $+1.3$ [0.8, 1.8] \\
32B fresh, MedQA & $+1.3$ [0.8, 1.7] & $+0.6$ [0.2, 0.9] & $+0.7$ [0.3, 1.1] \\
\bottomrule
\end{tabular}\end{adjustbox}
\caption{CasArt+1 versus SC+1 under different tie-breaking rules.
Entries are differences in mean lift (accuracy points, 95\% intervals).
Random-tie results average over tie orders exactly; confidence ties use the cheap model's confidence.
The per-task main-study entries correspond to the original cheap-model run, rather than the four-run aggregate.}
\label{tab:tiebreak}
\end{table*}

\begin{table}[t]
\centering\footnotesize
\begin{adjustbox}{max width=\columnwidth}\begin{tabular}{lccc}
\toprule
 & $k=2$ & $k=4$ & $k=6$ \\
\midrule
MMLU-Pro & +0.1 & +0.0 & -0.0 \\
MATH & +0.0 & -0.1 & -0.1 \\
MedQA & +0.3 & +0.3 & +0.2 \\
\bottomrule
\end{tabular}\end{adjustbox}
\caption{Additional sampling in the main study.
Entries are the difference in mean lift between SC+$k$ with ties ordered by CasArt and SC+$k$ with ties ordered by confidence (accuracy points; sampling seeds pooled).
Confidence intervals were not computed for these comparisons.}
\label{tab:sck}
\end{table}

\subsection{Shared Mistakes and the Effect of Supervision}

Table~\ref{tab:mech} compares two oracle rankings that identify true cheap-model errors. One places shared mistakes last among those errors; the other orders them randomly with the remaining errors. Deprioritizing shared mistakes increases mean lift by 0.1--0.5 points on the main tasks. This measures the contribution of that ordering decision within an error-aware oracle, rather than a general upper bound on improvements to CasArt.

A learned router trained on the label ``cheap model wrong and disagrees with the teacher'' is within 0.2 points of the answer-key router. The learning curves in Table~\ref{tab:curves} are nearly flat from 250 to 2{,}000 queries on MMLU-Pro and MATH across all three supervision signals. On MedQA, lift increases by 0.5--0.7 points. Together, these observations are consistent with the available features limiting the benefit of alternative supervision; they do not prove a universal ceiling for other representations or training procedures.

\begin{table*}[t]
\centering\small
\begin{adjustbox}{max width=\textwidth}\begin{tabular}{lcccc}
\toprule
 & cheap errors & shared mistakes & Oracle: shared last & Relabel \\
\midrule
MMLU-Pro & 429 & 141 & $+0.5$ [0.4, 0.7] & $+0.2$ [$-$0.1, 0.4] \\
MATH & 167 & 6 & $+0.1$ [0.0, 0.2] & $0.0$ [$-$0.1, 0.1] \\
MedQA & 234 & 46 & $+0.1$ [0.0, 0.2] & $+0.1$ [0.0, 0.3] \\
\bottomrule
\end{tabular}\end{adjustbox}
\caption{Effect of deprioritizing shared mistakes in the main study.
Oracle compares two rankings that place true cheap-model errors first: shared mistakes are either placed last among those errors or ordered randomly with them.
Relabel compares a router trained on ``cheap model wrong and disagrees with the teacher'' with the answer-key router.
Differences are in mean lift (accuracy points, 95\% intervals); the first two columns give error counts.}
\label{tab:mech}
\end{table*}

\begin{table*}[t]
\centering\small
\begin{adjustbox}{max width=\textwidth}
\begin{tabular}{llcccc}
\toprule
Task & Router & 250 & 500 & 1{,}000 & 2{,}000 \\
\midrule
MMLU-Pro & CasArt & 4.5 & 4.6 & 4.6 & 4.7 \\
MMLU-Pro & Answer-key & 4.5 & 4.4 & 4.5 & 4.6 \\
MMLU-Pro & Target-aware & 4.6 & 4.6 & 4.6 & 4.7 \\
MMLU-Pro & Confidence & \multicolumn{4}{c}{3.5} \\
\midrule
MATH & CasArt & 8.5 & 8.5 & 8.5 & 8.5 \\
MATH & Answer-key & 8.6 & 8.6 & 8.6 & 8.7 \\
MATH & Target-aware & 8.7 & 8.7 & 8.7 & 8.8 \\
MATH & Confidence & \multicolumn{4}{c}{7.3} \\
\midrule
MedQA & CasArt & 2.3 & 2.6 & 2.8 & 2.8 \\
MedQA & Answer-key & 2.1 & 2.5 & 2.7 & 2.7 \\
MedQA & Target-aware & 2.1 & 2.5 & 2.8 & 2.8 \\
MedQA & Confidence & \multicolumn{4}{c}{1.8} \\
\bottomrule
\end{tabular}
\end{adjustbox}
\caption{Main-study learning curves.
Mean lift (accuracy points) by number of training queries; results below 2{,}000 queries average three subsamples.
Confidence requires no training and is repeated as a reference.}
\label{tab:curves}
\end{table*}

\subsection{Strength of the Noninferiority Reference}

Matching an answer-key router is more informative when that reference itself clearly improves over a simple baseline. Table~\ref{tab:assay} shows that the answer-key router exceeds confidence with an interval above zero in 7 of the 11 task-specific settings from studies 4--7. In the remaining settings, noninferiority alone provides limited evidence of an advantage over confidence.

\begin{table}[t]
\centering\footnotesize
\begin{adjustbox}{max width=\columnwidth}\begin{tabular}{lc}
\toprule
Setting & Answer-key $-$ confidence \\
\midrule
Main, MMLU-Pro & $+1.1$ [0.6, 1.7] \\
Main, MATH & $+1.4$ [0.6, 2.3] \\
Main, MedQA & $+0.9$ [0.5, 1.3] \\
Study 5, MMLU-Pro & $+2.0$ [1.0, 2.8] \\
Study 5, MATH & $+1.5$ [0.6, 2.6] \\
Study 5, MedQA & $+1.2$ [0.5, 2.1] \\
Study 5, code & $+0.8$ [$-$0.3, 1.8] \\
1.7B, MedQA & $+2.2$ [0.4, 3.7] \\
1.7B, FinQA & $+0.5$ [$-$0.5, 1.5] \\
1.7B, code & $-0.1$ [$-$1.0, 0.6] \\
Natural Questions & $+0.3$ [$-$0.3, 0.8] \\
\bottomrule
\end{tabular}\end{adjustbox}
\caption{Strength of the answer-key reference in the noninferiority comparisons.
Entries are answer-key-router minus confidence differences in mean lift (accuracy points, 95\% intervals).
These 11 task-specific settings should be distinguished from the registered test count, which includes pooled and joint tests.}
\label{tab:assay}
\end{table}

\subsection{Per-Setting Equivalence and a Label-Free Diagnostic}

Table~\ref{tab:equiv14} applies the $\pm0.3$-point equivalence margin from Table~\ref{tab:equiv} to the 14 settings in studies 3--7. CasArt's 90\% interval relative to the answer-key router lies above $-0.3$ in ten settings and above zero in four. Two-sided equivalence is established in three. In other settings, the interval is too wide or extends beyond the upper equivalence bound, including cases where CasArt is ahead. Failure to establish equivalence is not evidence of inferior performance.

The table also reports two statistics computed from unlabeled training queries: the two-signal rule's AUROC for predicting teacher disagreement ($A$), and CasArt's cross-fitted AUROC improvement over the rule ($\Delta A$). Across eight distinct training sets, $\Delta A$ has a Spearman correlation of 0.64 with CasArt's later held-out advantage over the rule (exact $p=0.10$). This exploratory association motivates a possible label-free diagnostic but does not establish its reliability for deployment.

\begin{table*}[t]
\centering\small
\setlength{\tabcolsep}{2.5pt}
\begin{adjustbox}{max width=\textwidth}\begin{tabular}{lcccc}
\toprule
Study, task & CasArt $-$ answer-key & At $\pm0.3$ & $A$ / $\Delta A$ & CasArt $-$ rule \\
\midrule
Main, MMLU-Pro & +0.12 [$-$0.07, 0.37] & noninferior & 0.785 / +0.024 & +0.27$^{*}$ \\
Main, MATH & $-$0.18 [$-$0.33, 0.00] & -- & 0.878 / +0.011 & $-$0.10$^{*}$ \\
Main, MedQA & +0.13 [0.01, 0.28] & equivalent & 0.664 / +0.026 & +0.18$^{*}$ \\
5, MMLU-Pro & +0.65 [0.13, 0.97] & noninferior & 0.785 / +0.024 & +0.44 \\
5, MATH & $-$0.05 [$-$0.28, 0.15] & equivalent & 0.878 / +0.011 & +0.09 \\
5, MedQA & +0.33 [0.08, 0.65] & noninferior & 0.664 / +0.026 & +0.56 \\
5, code & +0.14 [$-$0.02, 0.30] & noninferior & 0.813 / +0.011 & +0.17 \\
7, Natural Questions & $-$0.23 [$-$0.52, 0.20] & -- & 0.782 / +0.041 & +1.78 \\
3, MMLU-Pro (Luna) & +0.54 [0.09, 1.02] & noninferior & -- & +0.75 \\
3, MMLU-Pro (Sol) & +0.30 [$-$0.11, 0.77] & noninferior & -- & +0.49 \\
3, MATH & 0.00 [$-$0.19, 0.10] & equivalent & -- & +0.21 \\
4, MedQA & +0.27 [$-$0.65, 1.05] & -- & 0.589 / +0.018 & +0.83 \\
4, FinQA & +0.27 [$-$0.53, 1.20] & -- & 0.651 / +0.041 & +1.50 \\
4, code & +0.28 [0.00, 0.61] & noninferior & 0.818 / +0.003 & +0.56 \\
\bottomrule
\end{tabular}\end{adjustbox}
\caption{Exploratory equivalence checks and disagreement-based diagnostics.
The second column reports CasArt minus the answer-key router in mean lift (accuracy points, 90\% bootstrap intervals).
The third reports equivalence within $\pm0.3$ points or one-sided noninferiority at $-0.3$; -- indicates neither criterion was established.
$A$ is the two-signal rule's training-query AUROC for disagreement, and $\Delta A$ is CasArt's cross-fitted improvement over it.
Study 5 and the main study share training queries.
$^{*}$Missing answers are escalated first, followed by truncated answers, as in Appendix~\ref{app:round3}.
These intervals were generated separately from the 95\% intervals elsewhere.}
\label{tab:equiv14}
\end{table*}

\subsection{Controls for the Code-Generation Result}

We tested whether the code-generation failure could be remedied by addressing the highly imbalanced disagreement labels in CodeContests. Neither class balancing nor fitting on 200 in-distribution LiveCodeBench problems recovered an advantage over SC+1 (Table~\ref{tab:code}). These controls do not support label imbalance or training-set mismatch as a sufficient explanation. The underlying failure remains unresolved.

\begin{table}[t]
\centering\footnotesize
\begin{adjustbox}{max width=\columnwidth}\begin{tabular}{lc}
\toprule
Variant & CasArt+1 $-$ SC+1 \\
\midrule
32B, class-balanced router and combiner & $-0.4$ [$-$1.6, 0.8] \\
1.7B, class-balanced router and combiner & $-1.1$ [$-$2.4, 0.1] \\
1.7B, trained on 200 LiveCodeBench problems & $-2.4$ [$-$3.8, $-$1.3] \\
\bottomrule
\end{tabular}\end{adjustbox}
\caption{Exploratory controls for code generation.
CasArt+1 minus SC+1 in mean lift (accuracy points, 95\% intervals) on held-out LiveCodeBench questions after class balancing or training on 200 in-distribution examples.}
\label{tab:code}
\end{table}

\section{Additional Cost Analyses}
\label{app:costadditional}

\begin{figure}[t]
\centering
\includegraphics[width=\columnwidth]{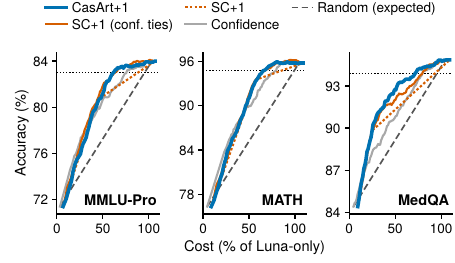}
\caption{Accuracy versus token cost on the main study's fresh questions, with Qwen3-32B as the cheap model and Luna as the target.
A cheap-model token is priced at $1/30$ of a Luna token; sample-based curves average three seeds.
The dotted line marks Luna-only accuracy minus one point.}
\label{fig:cost}
\end{figure}

Figure~\ref{fig:cost} plots accuracy against token cost on the main study's fresh questions. Table~\ref{tab:costci} reports intervals for the cost of reaching Luna-only accuracy minus one point, using 300 bootstrap resamples over questions and results from three sampling seeds. These threshold-crossing summaries should be read alongside the training-calibrated operating-point analysis in Section~\ref{sec:cost}: choosing a threshold from an evaluation curve is not the same procedure as choosing it on training queries and applying it unchanged.

Cost ratios are expressed as percentages of Luna-only token cost. Differences between those ratios are percentage points of relative cost, not accuracy points. Additional price-ratio and deployment analyses are reported in Appendix~\ref{app:round3}.

\begin{table*}[t]
\centering\small
\begin{adjustbox}{max width=\textwidth}\begin{tabular}{lcccc}
\toprule
 & CasArt+1 & SC+1 & SC+1 (conf.\ ties) & Confidence \\
\midrule
MMLU-Pro & 61 [53, 71] & 88 [77, 93] & 63 [51, 75] & 76 [68, 86] \\
MATH & 66 [57, 74] & 84 [64, 93] & 67 [57, 77] & 79 [68, 85] \\
MedQA & 71 [54, 78] & 92 [87, 96] & 78 [70, 85] & 79 [74, 86] \\
\bottomrule
\end{tabular}\end{adjustbox}
\caption{Main-study threshold-crossing costs as a percentage of Luna-only token cost, with 95\% bootstrap intervals.
The accuracy threshold is Luna-only accuracy minus one point.
Paired cost differences, CasArt+1 minus SC+1 with confidence ties, are $-1.5$ [$-7.9$, 6.3] percentage points on MMLU-Pro, $-1.1$ [$-7.2$, 4.9] on MATH, and $-7.1$ [$-20.0$, $-0.5$] on MedQA.}
\label{tab:costci}
\end{table*}

\section{Main-Study Analyses: Equivalence, Signals, Cost and Robustness}
\label{app:round3}
All analyses in this section use the main study's existing outputs and are exploratory.

\textbf{Tests and costs.} Table~\ref{tab:maintests} gives the pre-registered tests, the margins over SC+1 with ordered ties, and the costs.

\begin{table*}[!htbp]
\centering\footnotesize
\begin{adjustbox}{max width=\textwidth}\begin{tabular}{@{}lcccc@{}}
\toprule
 & Pooled & MMLU-Pro & MATH & MedQA \\
\midrule
H1: CasArt+1 $-$ SC+1 & \mainnum{MainHone} & \mainnum{MainHoneA} & \mainnum{MainHoneB} & \mainnum{MainHoneC} \\
H2: CasArt $-$ answer-key router & \mainnum{MainHtwo} & \mainnum{MainHtwoA} & \mainnum{MainHtwoB} & \mainnum{MainHtwoC} \\
H3: CasArt $-$ target-aware router & \mainnum{MainHthree} & \mainnum{MainHthreeA} & \mainnum{MainHthreeB} & \mainnum{MainHthreeC} \\
\midrule
CasArt+1 $-$ SC+1 (confidence ties)$^{\dagger}$ & $+0.4$ [0.2, 0.5] & $+0.2$ [$-$0.1, 0.6] & $+0.2$ [$-$0.2, 0.6] & $+0.6$ [0.2, 0.9] \\
CasArt+1 $-$ SC+1 (rule ties)$^{\dagger}$ & $+0.1$ [$-$0.1, 0.2] & $+0.1$ [$-$0.1, 0.2] & $0.0$ [$-$0.3, 0.2] & $+0.1$ [$-$0.1, 0.3] \\
\midrule
Cost (\%): CasArt+1 & 73 & 72 & 59* & 86 \\
Cost (\%): SC+1 & 83 & 88 & 62* & 95 \\
Cost (\%): SC+1 (confidence ties) & 71 & 67 & 58* & 88 \\
Cost (\%): SC+1 (rule ties) & 76 & 82 & 58* & 86 \\
\bottomrule
\end{tabular}\end{adjustbox}
\caption{Main study: the tests and costs behind Table~\ref{tab:main}. Top: pre-registered hypotheses, differences in mean lift (points, 95\% intervals); H1 must be above 0, H2 and H3 above $-1$, pooled. Middle: exploratory$^{\dagger}$ (the first row is the original run; over four runs of the cheap model it is $+0.25$ [0.06, 0.43]). Bottom: cost to come within one point of Luna-only accuracy, as a share of Luna-only token cost (cheap token $=1/30$ Luna token; budget set on training queries; *accuracy target missed, Section~\ref{sec:cost}).}
\label{tab:maintests}
\end{table*}

\textbf{Equivalence.} Table~\ref{tab:equiv} gives 90\% intervals for the differences in mean lift, the basis of a two one-sided tests equivalence procedure \citep{schuirmann1987tost} with margin $\pm0.3$ points. Pooled over tasks, CasArt is equivalent to both labeled routers; plain confidence is not equivalent to the answer-key router. Per task, equivalence holds on MMLU-Pro against the target-aware router and on MedQA against both, and fails in the other three comparisons.

\begin{table}[!htbp]
\centering\footnotesize
\begin{adjustbox}{max width=\linewidth}\begin{tabular}{lcccc}
\toprule
 & Pooled & MMLU-Pro & MATH & MedQA \\
\midrule
CasArt $-$ answer-key & +0.07 [$-$0.02, 0.20] & +0.12 [$-$0.07, 0.37] & $-$0.18 [$-$0.33, 0.00] & +0.13 [0.01, 0.28] \\
CasArt $-$ target-aware & $-$0.07 [$-$0.14, 0.05] & $-$0.05 [$-$0.16, 0.14] & $-$0.31 [$-$0.53, $-$0.03] & +0.01 [$-$0.13, 0.17] \\
Confidence $-$ answer-key & $-$1.07 [$-$1.34, $-$0.82] & $-$1.11 [$-$1.54, $-$0.69] & $-$1.42 [$-$2.09, $-$0.76] & $-$0.87 [$-$1.24, $-$0.53] \\
\bottomrule
\end{tabular}\end{adjustbox}
\caption{Main study: differences in mean lift (points) with 90\% bootstrap intervals (1{,}000 resamples, drawn separately from those of Table~\ref{tab:maintests}, so a 90\% interval here need not lie inside a 95\% interval there).}
\label{tab:equiv}
\end{table}

\textbf{Standard metrics.} Table~\ref{tab:auroc} reports the main study's routers in the metrics of selective prediction: the AUROC of the routing score for the cheap model's error and for a repair by Luna, and the area under the risk--coverage curve (AURC) of the cheap answers that are kept, with ties in expected random order (AUROC counts a tie as half). A repair is $g=+1$ against $g\in\{0,-1\}$; AURC averages the cheap model's error rate among kept answers over all coverages from $1/n$ to 1. Within routers that draw no extra sample, and within those that draw one, the ranking broadly agrees with mean lift: the labeled routers and CasArt are within 0.01 AUROC of each other, the two-signal rule trails them by 0.01--0.03 on MMLU-Pro and MedQA and ties on MATH, and CasArt+1 has the highest AUROC and lowest AURC on all three tasks. Across the two groups the metrics disagree: on MMLU-Pro and MedQA SC+1 has a lower AUROC for cheap error and a worse AURC than confidence but a higher mean lift, because these two metrics span all coverages and ignore the target, whereas mean lift covers escalating 5--60\% of queries and counts the target's answers. Its AUROC for repairs, which counts the target, is higher.

\begin{table*}[!htbp]
\centering\scriptsize
\setlength{\tabcolsep}{2.5pt}
\begin{tabular}{lccccccccc}
\toprule
 & \multicolumn{3}{c}{MMLU-Pro} & \multicolumn{3}{c}{MATH} & \multicolumn{3}{c}{MedQA} \\
\cmidrule(lr){2-4}\cmidrule(lr){5-7}\cmidrule(lr){8-10}
Router & Err. & Rep. & AURC & Err. & Rep. & AURC & Err. & Rep. & AURC \\
\midrule
Confidence & 0.744 & 0.716 & 0.156 & 0.849 & 0.851 & 0.080 & 0.689 & 0.677 & 0.084 \\
Two-signal rule & 0.785 & 0.778 & 0.130 & 0.901 & 0.901 & 0.059 & 0.714 & 0.716 & 0.081 \\
Answer-key router & 0.807 & 0.789 & 0.120 & 0.901 & 0.903 & 0.062 & 0.740 & 0.725 & 0.073 \\
Target-aware router & 0.799 & 0.795 & 0.127 & 0.897 & 0.903 & 0.064 & 0.741 & 0.728 & 0.073 \\
\textbf{CasArt} & 0.804 & 0.796 & 0.124 & 0.899 & 0.902 & 0.063 & 0.744 & 0.731 & 0.072 \\
\midrule
SC+1 & 0.733 & 0.758 & 0.179 & 0.865 & 0.861 & 0.082 & 0.686 & 0.706 & 0.103 \\
SC+1 (confidence ties) & 0.838 & 0.834 & 0.113 & 0.933 & 0.931 & 0.051 & 0.784 & 0.787 & 0.062 \\
\textbf{CasArt+1} & 0.848 & 0.852 & 0.106 & 0.945 & 0.942 & 0.045 & 0.818 & 0.817 & 0.052 \\
SC+2 & 0.789 & 0.819 & 0.150 & 0.918 & 0.915 & 0.062 & 0.744 & 0.768 & 0.086 \\
\bottomrule
\end{tabular}
\caption{Main study: AUROC for the cheap model's error (Err.) and for a repair (Rep.), and AURC of the kept cheap answers (lower is better). Sample-based scores averaged over three seeds; exploratory.}
\label{tab:auroc}
\end{table*}

\textbf{What the router learns from.} Table~\ref{tab:ablation} trains the same logistic regression on three feature sets and three labels. The four scalars of the cheap generation carry almost all of the lift, and with them the three labels give lifts within 0.3 points of each other. With text alone, the target-aware label is up to 0.5 points ahead.

\begin{table}[!htbp]
\centering\footnotesize
\begin{adjustbox}{max width=\columnwidth}\begin{tabular}{llccc}
\toprule
Features & Label & MMLU-Pro & MATH & MedQA \\
\midrule
Four scalars & Disagreement & 4.5 & 8.6 & 2.6 \\
 & Answer-key & 4.4 & 8.6 & 2.5 \\
 & Target-aware & 4.6 & 8.6 & 2.5 \\
\midrule
TF-IDF & Disagreement & 2.9 & 7.0 & 1.8 \\
 & Answer-key & 2.9 & 7.3 & 1.7 \\
 & Target-aware & 3.4 & 7.5 & 1.8 \\
\midrule
Both (CasArt) & Disagreement & 4.7 & 8.5 & 2.8 \\
 & Answer-key & 4.6 & 8.7 & 2.7 \\
 & Target-aware & 4.7 & 8.8 & 2.8 \\
\bottomrule
\end{tabular}\end{adjustbox}
\caption{Main study: mean lift (points) by feature set and training label. Confidence: MMLU-Pro 3.5, MATH 7.3, MedQA 1.8.}
\label{tab:ablation}
\end{table}

\textbf{Why a linear router.} Table~\ref{tab:arch} compares router architectures (exploratory). Given CasArt's own inputs, no architecture beat the linear router. An MLP had the same lift: the two differed by $+0.04$ [$-0.07$, 0.08] on the main study and $-0.02$ [$-0.37$, 0.39] on study 1. A fine-tuned encoder trailed on both, by 0.40 [0.18, 0.68] and 0.50 [0.04, 0.86]. A LoRA-tuned decoder trailed by 0.25 [0.05, 0.50] on the main study and tied on study 1 ($-0.02$ [$-0.56$, 0.68]).

The scalars of the cheap generation help every one of these models on the main study. Without them, the linear router lost 1.39 points, the encoder 0.51 and the decoder 0.84. Fine-tuned models do read text better: on text alone, the encoder led the linear router by 0.48 [0.16, 0.80] on the main study, and the decoder led it by 1.30 [0.45, 2.39] on study 1, where it came within 0.28 [$-0.70$, 1.13] points of CasArt. On the main study, however, both stayed about a point behind CasArt. The scalars alone gave the linear router and the MLP most of their lift, and the question alone gave them about half. A linear probe on the cheap decoder's hidden states tied CasArt but needs model internals. We therefore use the linear router, the simplest of the architectures that tie.

The encoder is ModernBERT-base \citep{warner2024modernbert} with all weights fine-tuned, and the decoder is Qwen3-0.6B with LoRA \citep{hu2022lora} of rank 16. Both train on the same disagreement labels and queries as CasArt, and the scalars enter through a linear term next to the text head. The learning rate (two values) and the number of epochs (one to eight) were chosen by 5-fold cross-validated log-loss on disagreement, and lifts average five seeds. The inputs, settings and comparisons were fixed before any result. The decoder first ran out of GPU memory, so we accumulated gradients at the same batch size of 32. The DistilBERT and GSM8K rows come from earlier runs that read only the question and the final answer.

The MLPs have one hidden layer; width (32 or 128), $L_2$ penalty and number of epochs were chosen by 5-fold cross-validated log-loss on disagreement, and lifts average five seeds. In a first run, with scikit-learn's default early stopping on validation accuracy, the MLP on CasArt's features trailed the linear router on the main study ($-0.54$ [$-0.77$, $-0.37$]); accuracy barely moves when disagreement is rare, so training stopped too early, and we replaced it. The plan was written before the first run and both changes were logged. The GSM8K decoder's checkpoint was selected on half of the GSM8K questions used here, which can only favor it.

\begin{table*}[!htbp]
\centering\footnotesize
\setlength{\tabcolsep}{4pt}
\begin{adjustbox}{max width=\textwidth}
\begin{tabular}{llclclcl}
\toprule
 & & \multicolumn{2}{c}{Study 1 ($n=1{,}000$)} & \multicolumn{2}{c}{Main study ($n=3{,}707$)} & \multicolumn{2}{c}{GSM8K ($n=1{,}000$)} \\
\cmidrule(lr){3-4}\cmidrule(lr){5-6}\cmidrule(lr){7-8}
Router & Reads & Lift & $-$ linear & Lift & $-$ linear & Lift & $-$ linear \\
\midrule
\addlinespace[3pt]\multicolumn{8}{l}{\emph{CasArt's features}} \\
\rowcolor{bpOurs!12}\textbf{Linear (CasArt)} & question, response, scalars & \textbf{5.7} &  & \textbf{4.7} &  & \textbf{4.3} &  \\
MLP & question, response, scalars & 5.7 & 0.0 [$-$0.4, 0.4] & 4.7 & 0.0 [$-$0.1, 0.1] &  &  \\
Fine-tuned encoder (ModernBERT-base) & question, response, scalars & 5.2 & $-$0.5 [$-$0.9, 0.0] & 4.3 & $-$0.4 [$-$0.7, $-$0.2] &  &  \\
Fine-tuned decoder (Qwen3-0.6B, LoRA) & question, response, scalars & 5.7 & 0.0 [$-$0.6, 0.7] & 4.4 & $-$0.2 [$-$0.5, 0.0] &  &  \\
\addlinespace[3pt]\multicolumn{8}{l}{\emph{Text only}} \\
Linear & question, response & 4.1 & $-$1.6 [$-$2.4, $-$0.7] & 3.3 & $-$1.4 [$-$1.8, $-$1.0] &  &  \\
Fine-tuned encoder (ModernBERT-base) & question, response & 4.0 & $-$1.7 [$-$2.4, $-$0.7] & 3.8 & $-$0.9 [$-$1.3, $-$0.6] &  &  \\
Fine-tuned decoder (Qwen3-0.6B, LoRA) & question, response & 5.4 & $-$0.3 [$-$1.1, 0.7] & 3.6 & $-$1.1 [$-$1.5, $-$0.8] &  &  \\
\addlinespace[3pt]\multicolumn{8}{l}{\emph{Scalars only}} \\
Linear & scalars & 5.2 & $-$0.5 [$-$0.9, 0.0] & 4.5 & $-$0.2 [$-$0.3, 0.0] &  &  \\
MLP & scalars & 5.5 & $-$0.2 [$-$0.7, 0.4] & 4.5 & $-$0.1 [$-$0.3, 0.0] &  &  \\
Boosted trees & scalars &  &  &  &  & 4.0 & $-$0.3 [$-$1.0, 0.4] \\
\addlinespace[3pt]\multicolumn{8}{l}{\emph{Question only}} \\
Linear & question embedding & 2.7 & $-$2.9 [$-$4.1, $-$1.6] &  &  &  &  \\
MLP & question embedding & 2.8 & $-$2.8 [$-$4.0, $-$1.5] &  &  &  &  \\
\addlinespace[3pt]\multicolumn{8}{l}{\emph{Other neural routers}} \\
Linear probe on the cheap decoder & its hidden states & 5.6 & $-$0.1 [$-$1.0, 0.9] & 4.4 & $-$0.2 [$-$0.6, 0.1] &  &  \\
Boosted trees on encoder embeddings & question, response, scalars &  &  & 4.0 & $-$0.7 [$-$1.1, $-$0.4] &  &  \\
Fine-tuned encoder (DistilBERT) & question, final answer & 3.6 & $-$2.1 [$-$3.1, $-$1.0] &  &  &  &  \\
Fine-tuned decoder (Qwen3-0.6B, LoRA) & question, final answer &  &  &  &  & 2.9 & $-$1.5 [$-$2.3, $-$0.7] \\
\midrule
Confidence, no training & log-probability & 3.4 & $-$2.3 [$-$3.5, $-$1.0] & 3.5 & $-$1.1 [$-$1.5, $-$0.8] & 4.1 & $-$0.3 [$-$0.9, 0.4] \\
\bottomrule
\end{tabular}
\end{adjustbox}
\caption{\textbf{Given the same inputs, no architecture beats the linear router.} Mean lift over random escalation (points) and difference from the linear router on CasArt's features (95\% paired bootstrap interval); exploratory. Studies: Qwen3-1.7B (study 1) and Qwen3-32B (main) to Luna, trained on disagreement; GSM8K: Qwen3-1.7B to Qwen3-8B, trained on labels (repair, damage or no change). Scalars: log-probability, length and format flags of the cheap generation. Blank: not run.}
\label{tab:arch}
\end{table*}

\textbf{A higher-capacity router.} To test whether the labels stay interchangeable when the router can exploit more, we trained gradient-boosted trees on ModernBERT-base \citep{warner2024modernbert} embeddings of the question and response, a 128-dimensional projection of the TF-IDF features and the four scalars (Table~\ref{tab:capacity}). With 2{,}000 queries, the disagreement and answer-key labels stayed within 0.2 points of each other, and no label gained over the linear router.

\begin{table*}[!htbp]
\centering\small
\begin{tabular}{llcccc}
\toprule
Task & Label & 250 & 500 & 1{,}000 & 2{,}000 \\
\midrule
MMLU-Pro & Disagreement & 2.8 & 3.3 & 3.9 & 3.9 \\
 & Answer key & 3.0 & 3.6 & 3.9 & 4.1 \\
 & Target-aware & 2.1 & 3.2 & 3.3 & 3.7 \\
\midrule
MATH & Disagreement & 7.3 & 7.7 & 8.2 & 8.5 \\
 & Answer key & 7.6 & 8.0 & 8.4 & 8.6 \\
 & Target-aware & 7.5 & 8.0 & 8.3 & 8.7 \\
\midrule
MedQA & Disagreement & 1.0 & 1.1 & 1.8 & 1.9 \\
 & Answer key & 0.4 & 1.1 & 2.1 & 2.1 \\
 & Target-aware & 0.8 & 1.0 & 2.1 & 1.9 \\
\bottomrule
\end{tabular}
\caption{Main study: mean lift (points) of a gradient-boosted router on embeddings, TF-IDF projection and scalars, by number of training queries and label.}
\label{tab:capacity}
\end{table*}

\textbf{More samples and other price ratios.} Table~\ref{tab:costk} extends the cost comparison to more extra samples and to cheap-token prices from $1/100$ to $1/3$ of a Luna token (share of Luna-only cost needed to come within one point of Luna-only accuracy; values above 100\% cost more than Luna alone).

\begin{table*}[!htbp]
\centering\scriptsize
\setlength{\tabcolsep}{3pt}
\begin{tabular}{lcccccccccccc}
\toprule
 & \multicolumn{4}{c}{MMLU-Pro} & \multicolumn{4}{c}{MATH} & \multicolumn{4}{c}{MedQA} \\
\cmidrule(lr){2-5}\cmidrule(lr){6-9}\cmidrule(lr){10-13}
Router & lift & $r{=}\frac{1}{100}$ & $\frac{1}{30}$ & $\frac{1}{3}$ & lift & $\frac{1}{100}$ & $\frac{1}{30}$ & $\frac{1}{3}$ & lift & $\frac{1}{100}$ & $\frac{1}{30}$ & $\frac{1}{3}$ \\
\midrule
Confidence & 3.5 & 73 & 76 & 106 & 7.3 & 75 & 79 & 119 & 1.8 & 76 & 79 & 121 \\
CasArt & 4.7 & 79 & 81 & 111 & 8.5 & 76 & 80 & 120 & 2.8 & 80 & 83 & 124 \\
SC+1 & 4.4 & 83 & 88 & 149 & 8.0 & 78 & 84 & 165 & 2.8 & 86 & 92 & 176 \\
SC+1 (conf.\ ties) & 5.5 & 58 & 63 & 124 & 9.4 & 60 & 67 & 147 & 3.5 & 71 & 78 & 161 \\
CasArt+1 & 5.7 & 56 & 61 & 122 & 9.6 & 59 & 66 & 146 & 4.1 & 64 & 71 & 154 \\
SC+2 (conf.\ ties) & 5.9 & 54 & 62 & 154 & 9.9 & 56 & 66 & 186 & 4.1 & 70 & 80 & 205 \\
CasArt+2 & 5.8 & 57 & 65 & 157 & 9.9 & 58 & 67 & 187 & 4.4 & 57 & 67 & 192 \\
SC+4 (conf.\ ties) & 6.2 & 56 & 68 & 222 & 10.2 & 54 & 70 & 269 & 4.5 & 71 & 87 & 297 \\
SC+6 (conf.\ ties) & 6.2 & 56 & 73 & 288 & 10.3 & 59 & 81 & 360 & 4.8 & 48 & 71 & 364 \\
\bottomrule
\end{tabular}
\caption{Main study: mean lift (points) and share of Luna-only cost (\%) by router and price ratio $r$ (cheap token / Luna token). Every sample-based row uses, for each of the three sampling seeds, that seed's own samples and is averaged over seeds. SC+4 and SC+6 pool the temperature-0.7 samples of two and three seeds on the same fresh questions, with their cheap tokens averaged per sample.}
\label{tab:costk}
\end{table*}

\textbf{The teacher as target.} Table~\ref{tab:teachtarget} escalates to gpt-oss-120b instead of Luna, with every router unchanged.

\begin{table*}[!htbp]
\centering\small
\begin{tabular}{lccccc}
\toprule
 & teacher only & Luna only & to teacher, 20\% / 40\% & to Luna, 20\% / 40\% & CasArt $-$ conf., to teacher \\
\midrule
MMLU-Pro & 78.8 & 84.0 & 76.3 / 78.2 & 78.8 / 82.1 & +1.1 \\
MATH & 93.2 & 95.8 & 88.4 / 91.8 & 89.8 / 94.2 & +0.9 \\
MedQA & 93.1 & 94.9 & 88.6 / 91.1 & 89.3 / 92.1 & +1.1 \\
\bottomrule
\end{tabular}
\caption{Main study: escalating to the teacher (gpt-oss-120b) or to Luna with our router. Accuracy (\%) and lift over confidence with the teacher as target (points).}
\label{tab:teachtarget}
\end{table*}

\textbf{Shared mistakes with intervals and refits without duplicates.} Table~\ref{tab:kappa} gives Wilson intervals \citep{wilson1927} for the share of the cheap model's mistakes that Luna also gets wrong. Refitting the routers on 30 subsamples of 80\% of the training queries, drawn without replacement, gave H1 $+1.29\pm0.02$, H2 $+0.08\pm0.03$ and H3 $-0.03\pm0.04$ points, in line with the headline estimates. The 50 pre-registered refits on bootstrap resamples gave H1 $+0.98\pm0.06$, H2 $+0.09\pm0.06$ and H3 $-0.01\pm0.06$; their lower H1 came from duplicated queries leaking across the combiner's cross-fitting folds: post hoc refits on the same 50 resamples with every copy of a question in one fold gave H1 $+1.27\pm0.04$ (positive in all 50; per task $+1.23$, $+1.52$, $+1.21$), with H2 and H3 unchanged.

\begin{table}[!htbp]
\centering\footnotesize
\begin{adjustbox}{max width=\columnwidth}\begin{tabular}{lcc}
\toprule
Set & Shared mistakes & Other mistakes \\
\midrule
Main, MMLU-Pro & 67\% [59, 75] (95/141) & 33\% [27, 38] (94/288) \\
Main, MATH & 50\% [19, 81] (3/6) & 10\% [6, 16] (16/161) \\
Main, MedQA & 50\% [36, 64] (23/46) & 18\% [13, 24] (34/188) \\
Study 5, MMLU-Pro & 69\% [58, 78] (55/80) & 23\% [17, 29] (44/194) \\
Study 5, MATH & 60\% [31, 83] (6/10) & 9\% [6, 13] (18/207) \\
Study 5, MedQA & 36\% [23, 51] (15/42) & 11\% [7, 17] (15/142) \\
Study 5, code & 100\% [61, 100] (6/6) & 50\% [45, 55] (197/392) \\
Study 1 (1.7B), MMLU-Pro & 37\% [27, 47] (32/87) & 17\% [13, 20] (76/458) \\
Study 7, Natural Questions & 77\% [70, 83] (108/140) & 61\% [57, 65] (317/521) \\
\bottomrule
\end{tabular}\end{adjustbox}
\caption{Share of the cheap model's mistakes that Luna also gets wrong (95\% Wilson interval; counts).}
\label{tab:kappa}
\end{table}

\textbf{Signal decomposition (Section~\ref{sec:signal}).} Table~\ref{tab:scalars} fits the router's logistic regression on subsets of its four scalar features, trained on teacher disagreement unless stated, with missing answers escalated first. The self-disagreement label marks a training question when the cheap model's greedy answer differs from at least one of its two samples at temperature 0.7; it marks 28, 31 and 20\% of training questions on MMLU-Pro, MATH and MedQA, against 25, 22 and 16\% for teacher disagreement. Pooled over the three tasks (stratified bootstrap, 500 resamples), the trained router beat the two-signal rule by $+0.21$ [0.03, 0.43] points, and CasArt+1 beat self-consistency with ties broken by the two-signal rule by $+0.07$ [$-$0.07, 0.15], against $+0.36$ [0.16, 0.54] with confidence-broken ties (original run; $+0.25$ over four runs).

\begin{table}[!htbp]
\centering\scriptsize
\begin{adjustbox}{max width=\columnwidth}\begin{tabular}{lccc}
\toprule
Features (label) & MMLU-Pro & MATH & MedQA \\
\midrule
Log-probability (= confidence) & 3.45 & 7.30 & 1.83 \\
Log length & 3.35 & 7.55 & 2.07 \\
Truncated & 1.96 & 4.71 & 0.04 \\
Missing answer & 1.76 & 4.31 & 0.04 \\
Log-prob.\ + length & 4.40 & 8.33 & 2.61 \\
Log-prob.\ + truncated + missing & 3.71 & 7.61 & 1.82 \\
All four & 4.51 & 8.60 & 2.59 \\
All four (answer-key label) & 4.36 & 8.59 & 2.52 \\
Untrained rank rule (log-prob.\ + length) & 4.32 & 8.54 & 2.66 \\
Full router, teacher label & 4.68 & 8.54 & 2.82 \\
Full router, self-disagreement label & 4.75 & 8.55 & 2.84 \\
\bottomrule
\end{tabular}\end{adjustbox}
\caption{Main study: mean lift (points) of routers on subsets of the four scalar features.}
\label{tab:scalars}
\end{table}

\textbf{The teacher as a served model.} Table~\ref{tab:teachercascade} compares two ways of using gpt-oss-120b at run time with the routers. To give the cascade a full operating curve, we escalate its disagreements first and order each block by CasArt; it was at least as accurate as CasArt+1 at every budget from 10\% to 60\% on all three tasks. Its fresh-set tokens per question are 643, 1{,}671 and 374 on MMLU-Pro, MATH and MedQA, against 535, 777 and 427 for Luna.

\begin{table}[!htbp]
\centering\scriptsize
\begin{adjustbox}{max width=\columnwidth}\begin{tabular}{lccc}
\toprule
 & MMLU-Pro & MATH & MedQA \\
\midrule
Cheap only / teacher only / Luna only & 71.4 / 78.8 / 84.0 & 76.4 / 93.2 / 95.8 & 84.4 / 93.1 / 94.9 \\
Teacher-agreement cascade & 82.6 & 96.0 & 94.0 \\
\quad share sent to Luna & 23.5\% & 24.8\% & 14.7\% \\
\quad cost at $r_T=1/30$, $1/10$, $1/3$ & 46 / 54 / 82\% & 58 / 73 / 123\% & 26 / 32 / 52\% \\
CasArt+1 at the same Luna share & 80.8 & 92.8 & 90.4 \\
\quad cascade $-$ CasArt+1 (95\% CI) & $+1.8$ [0.5, 2.8] & $+3.2$ [1.5, 4.3] & $+3.6$ [2.5, 4.3] \\
Mean lift, cascade ordered by CasArt / CasArt+1 & 6.4 / 5.7 & 10.5 / 9.6 & 5.7 / 4.1 \\
SC+1 (conf.\ ties) at the same Luna share & 81.0 & 93.0 & 90.0 \\
\bottomrule
\end{tabular}\end{adjustbox}
\caption{Main study: accuracy (\%) of the teacher at run time, and cost (share of Luna-only token cost, cheap token $=1/30$) of the teacher-agreement cascade at teacher-to-Luna per-token price ratios $r_T$.}
\label{tab:teachercascade}
\end{table}

\textbf{Untrained combinations (pre-registered).} A protocol frozen by hash before the analysis compared CasArt with 21 untrained combinations of nine label-free signals of the cheap generation: negative mean, minimum, 10th-percentile and last-64-token log-probability, the share of low-confidence tokens, the log-probability of the answer tokens, log answer length, hedging phrases per thousand tokens and log question length. Seven rules (rank average, z-score average, maximum rank, Fisher's and Stouffer's methods, the first principal component and the spectral meta-learner of \citet{parisi2014sml}) were applied to three signal sets (log-probability and length; the seven generation signals; all nine), with missing and then truncated answers escalated first. The pre-specified primary comparison, CasArt minus the spectral meta-learner on all nine signals, was $+0.40$ [0.13, 0.69] pooled over the main study. The best combination chosen on the other two tasks was $0.18$ [$-$0.03, 0.42] behind CasArt, the best in-sample combination (Stouffer on all nine) $0.11$ [$-$0.10, 0.37], and a logistic regression trained with labels on the nine signals matched CasArt ($-0.02$). Under the protocol's reading rule, a stronger untrained combination therefore matches CasArt on the main study; the spectral meta-learner and principal component were the weakest rules, because they weight redundant log-probability statistics. Ordering the ties of SC+1 by untrained combinations came within 0.02--0.09 points of CasArt+1 (intervals covering zero). On the secondary sets (study 5 and Natural Questions; best in-sample combination), CasArt was clearly ahead only on Natural Questions, by $+1.02$ [0.26, 1.93], and within $-0.05$ to $+0.50$ elsewhere. With truncated answers escalated after missing ones, as in this protocol, CasArt led the two-signal rule by $+0.16$ [$-$0.02, 0.38], against $+0.21$ with only missing answers first (Section~\ref{sec:signal}).

\textbf{Shared mistakes among agreements.} Among the main study's questions on which the cheap model agreed with the teacher (1{,}147 on MMLU-Pro with 141 shared mistakes, 1{,}279 on MedQA with 46, 532 on MATH with 6), label-free signals of the cheap generation separate shared mistakes from shared correct answers. AUROC on MMLU-Pro and MedQA: mean token log-probability 0.72 [0.68, 0.76] and 0.68 [0.60, 0.76]; the best of 21 untrained combinations of nine signals (token log-probability statistics, length, answer-token log-probability, hedging rate, question length) 0.74 [0.70, 0.78] and 0.71 [0.64, 0.77]; CasArt 0.73 [0.68, 0.77] and 0.70 [0.63, 0.77]. The answer-token log-probability alone was near chance on MMLU-Pro (0.53). Escalating every disagreement plus the 20\% of agreements ranked most uncertain raised accuracy from 82.6\% to 83.4--83.7\% on MMLU-Pro (random choice: 82.9\%) and by at most 0.5 points on MedQA and MATH; Luna was also wrong on 67\% and 50\% of the shared mistakes on MMLU-Pro and MedQA. Over all questions, additional signals of the cheap generation do not raise the ceiling (see the untrained combinations above).

\textbf{Luna's accuracy across MMLU-Pro sets, and call-to-call variation.} Luna answered 89.4\% of the study 5 MMLU-Pro holdout correctly, 85.4\% of the validation set drawn the same way in the same week, and 84.0\% of the fresh questions of the main study, with the same prompt, parser, model name and token use (about 315 output tokens per question). Reweighting the fresh questions to the holdout's subject or source mix leaves 84.2\%, and Luna was lower on the fresh questions within nearly every subject, so composition does not explain the gap. The cheap model's accuracy was similar on both sets (71.8\% and 71.4\%). Re-querying Luna on 4 and 6 December 2026 on the same 500 holdout questions, with the same model name, prompt, parser and default settings (protocol and its test--retest amendment hashed before the calls), gave 86.8\% and 89.0\%. Against October, the 4 December call turned 19 answers wrong and 6 right (exact McNemar test \citep{mcnemar1947}, $p=0.015$; 93.4\% answer agreement; output length unchanged, 320 against 317 tokens), but the 6 December call turned 11 wrong and 9 right ($p=0.82$; 94.2\% agreement), and the two December calls disagreed with each other on 7.6\% of the questions (10 against 21, $p=0.07$). Four same-day samples on the 2{,}000 main-study training questions in November agreed pairwise on 92.5--93.3\% of answers, with symmetric discordance. We therefore attribute the December 4 drop to call-to-call variation, not to a model change, and the October-to-November gap to question sampling (the validation set, drawn the same way in October, gave 85.4\%). Re-scored without refitting against each set of answers (October, 4 December, 6 December), the study 5 margins were: CasArt $-$ confidence $+2.61$, $+2.23$, $+2.43$ (lowest interval [0.94, 3.47]); CasArt $-$ answer-key $+0.65$, $+0.60$, $+0.67$ (lowest [$-$0.03, 1.07]); CasArt $-$ target-aware router trained on Luna's November answers $+0.12$, $0.00$, $+0.05$ (widest [$-$0.35, 0.30]); CasArt+1 $-$ SC+1 $+1.35$, $+1.08$, $+1.67$ (lowest [0.25, 1.93]); CasArt+1 $-$ SC+1 (conf.\ ties) $+0.55$, $+0.58$, $+0.65$ (lowest [$-$0.00, 1.23]).

\textbf{Signal decomposition in every study.} Table~\ref{tab:allstudies} repeats the decomposition on every other setting (held-out sets; the self-disagreement label uses the first two training samples). In the main study, the self-disagreement combiner was trained with the first training sample both in its label and as its agreement feature; with a disjoint split (label from the second sample only), CasArt+1 with the self-disagreement label gave 5.7, 9.6 and 4.1 points, unchanged (pooled difference to CasArt+1 $+0.02$ [$-$0.08, 0.09]). The trained router was ahead of the two-signal rule in all eleven settings, significantly where log-probability and length are weak signals (FinQA, code with the 1.7B, Natural Questions), where the rule falls below confidence. With one resample, CasArt+1 was ahead of self-consistency with rule-broken ties by more than 0.05 points in nine of eleven settings (within $\pm0.05$ in the other two), significantly on Natural Questions. The teacher label matched self-disagreement on the 32B multiple-choice and math tasks, except 32B MedQA, where self-disagreement was ahead ($+0.6$ [0.1, 1.0]), and was significantly better on FinQA, code with the 1.7B and Natural Questions, where the cheap model's own resamples are a weak label.

\begin{table*}[t]
\centering\scriptsize
\setlength{\tabcolsep}{3pt}
\begin{tabular}{lccccccc}
\toprule
Study, setting & Conf. & Rule & CasArt & Self-dis. & CasArt $-$ rule & CasArt+1 $-$ SC+1 (rule ties) & Self-dis.\ $-$ CasArt \\
\midrule
3 (1.7B) MMLU-Pro$\to$Luna & 3.1 & 4.4 & 5.2 & 5.5 & +0.8 [0.2, 1.7] & +0.3 [$-$0.1, 0.8] & +0.3 [$-$0.4, 0.9] \\
3 (1.7B) MMLU-Pro$\to$Sol & 3.6 & 4.8 & 5.3 & 5.5 & +0.5 [$-$0.1, 1.4] & +0.3 [$-$0.2, 0.7] & +0.2 [$-$0.5, 0.8] \\
3 (1.7B) MATH & 8.0 & 9.4 & 9.7 & 9.6 & +0.2 [$-$0.2, 0.6] & +0.0 [$-$0.1, 0.2] & $-$0.1 [$-$0.3, 0.2] \\
4 (1.7B) MedQA & 0.9 & 2.5 & 3.3 & 3.1 & +0.8 [$-$0.6, 2.3] & +0.3 [$-$0.5, 1.0] & $-$0.3 [$-$1.5, 1.0] \\
4 (1.7B) FinQA & 3.5 & 2.8 & 4.3 & 3.5 & +1.5 [0.4, 2.6] & +0.6 [$-$0.0, 1.4] & $-$0.8 [$-$1.6, $-$0.0] \\
4 (1.7B) Code & 1.4 & 1.0 & 1.6 & 1.0 & +0.6 [0.1, 1.0] & +0.3 [$-$0.1, 0.8] & $-$0.6 [$-$0.9, $-$0.1] \\
5 (32B) MMLU-Pro & 3.4 & 5.6 & 6.0 & 6.3 & +0.4 [$-$0.2, 1.0] & +0.1 [$-$0.2, 0.5] & +0.2 [$-$0.1, 0.7] \\
5 (32B) MATH & 5.7 & 7.1 & 7.2 & 7.3 & +0.1 [$-$0.5, 0.6] & $-$0.0 [$-$0.3, 0.3] & +0.2 [$-$0.2, 0.6] \\
5 (32B) MedQA & 1.6 & 2.6 & 3.2 & 3.8 & +0.6 [$-$0.1, 1.2] & +0.3 [$-$0.1, 0.7] & +0.6 [0.1, 1.0] \\
5 (32B) Code & 2.8 & 3.5 & 3.7 & 4.0 & +0.2 [$-$0.2, 0.7] & +0.1 [$-$0.2, 0.5] & +0.3 [$-$0.2, 0.5] \\
7 (32B) Nat.\ Questions & 4.5 & 2.8 & 4.6 & 4.1 & +1.8 [1.1, 2.5] & +1.3 [0.6, 1.8] & $-$0.4 [$-$0.8, $-$0.1] \\
\bottomrule
\end{tabular}
\caption{Signal decomposition across studies (mean lift, points; 95\% bootstrap CI over held-out queries; exploratory). Rule: the two-signal rule, the untrained rank average of low log-probability and long answer, missing answers first. Self-dis.: router trained on the cheap model's disagreement with its own resamples (no teacher). Main study in Table~\ref{tab:signal}.}
\label{tab:allstudies}
\end{table*}

\textbf{Pre-specified cost outcome (H4).} Table~\ref{tab:h4} gives the main study's pre-registered cost outcome for every router at the three pre-specified price ratios (SC+$k$ with random tie order; sample-based rows averaged over the three seeds). Without extra samples, the answer-key router reached Luna-only accuracy minus one point more cheaply than CasArt on all three tasks, and the target-aware router also on all three; CasArt alone was also costlier than confidence. CasArt+1 was cheaper than SC+1 with random ties, and than SC+1 with confidence ties by 3.2 points [$-0.7$, 8.5] pooled (Table~\ref{tab:costci}); with budgets set on training queries instead, SC+1 with confidence ties was cheaper (Section~\ref{sec:cost}).

\begin{table*}[!htbp]
\centering\scriptsize
\setlength{\tabcolsep}{3pt}
\begin{tabular}{lccccccccc}
\toprule
 & \multicolumn{3}{c}{MMLU-Pro} & \multicolumn{3}{c}{MATH} & \multicolumn{3}{c}{MedQA} \\
\cmidrule(lr){2-4}\cmidrule(lr){5-7}\cmidrule(lr){8-10}
Router & $\frac{1}{100}$ & $\frac{1}{30}$ & $\frac{1}{10}$ & $\frac{1}{100}$ & $\frac{1}{30}$ & $\frac{1}{10}$ & $\frac{1}{100}$ & $\frac{1}{30}$ & $\frac{1}{10}$ \\
\midrule
Confidence & 73 & 76 & 82 & 75 & 79 & 88 & 76 & 79 & 88 \\
Answer-key router & 67 & 69 & 76 & 73 & 76 & 85 & 77 & 81 & 90 \\
Target-aware router & 76 & 79 & 85 & 66 & 69 & 79 & 78 & 81 & 91 \\
CasArt & 79 & 81 & 88 & 76 & 80 & 89 & 80 & 83 & 92 \\
SC+1 & 83 & 88 & 102 & 78 & 84 & 102 & 86 & 92 & 111 \\
CasArt+1 & 56 & 61 & 75 & 59 & 66 & 83 & 64 & 71 & 89 \\
SC+2 & 73 & 80 & 101 & 60 & 70 & 96 & 82 & 91 & 119 \\
CasArt+2 & 57 & 65 & 85 & 58 & 67 & 94 & 57 & 67 & 95 \\
\bottomrule
\end{tabular}
\caption{Main study, pre-registered H4: cost to reach Luna-only accuracy minus one point, as a share of Luna-only token cost (\%), at cheap-to-Luna token price ratios $r=1/100$, $1/30$, $1/10$.}
\label{tab:h4}
\end{table*}

\section{Spending More Cheap-Model Compute}
\label{app:compute}
The main experiments run the cheap model without its thinking mode and allow at most one or two extra samples. Here we spend more cheap compute on the study 5 questions (Qwen3-32B, validation and held-out sets pooled, $n=1{,}000$ per task; exploratory): four extra samples at temperature 1.0, two answers with the multiple-choice options shuffled, and one answer with thinking enabled. We also trained the router on a label built from four teacher answers instead of one (the cheap answer counts as agreeing only if it matches all four).

Thinking makes the cheap model more accurate but leaves a wide gap to the frontier target (Table~\ref{tab:thinkacc}). Thinking-mode disagreement is the most precise detector of the cheap model's errors among those the teacher shares, and four hotter samples the most sensitive (Table~\ref{tab:detect}). Added to the combiner, these signals raise mean lift by about one point over the combination with one resample, at roughly four times the cheap-model tokens (Table~\ref{tab:compute}); with that much extra generation, breaking the new signal's ties by confidence does about as well as adding our router. The four-teacher label does not improve routing, consistent with the finding that the training label matters little (Appendix~\ref{app:round3}).

\begin{table*}[!htbp]
\centering\small
\begin{tabular}{lccccc}
\toprule
 & Greedy & Thinking & Luna & Tokens, greedy & Tokens, thinking \\
\midrule
MMLU-Pro & 72.6 & 76.2 & 87.4 & 545 & 2134 \\
MATH & 78.3 & 82.3 & 95.9 & 974 & 4513 \\
MedQA & 81.6 & 86.9 & 95.3 & 595 & 1185 \\
\bottomrule
\end{tabular}
\caption{Accuracy (\%) of Qwen3-32B without and with thinking, and of Luna; mean output tokens per question.}
\label{tab:thinkacc}
\end{table*}

\begin{table*}[!htbp]
\centering\small
\begin{tabular}{lcccccc}
\toprule
 & \multicolumn{2}{c}{MMLU-Pro} & \multicolumn{2}{c}{MATH} & \multicolumn{2}{c}{MedQA} \\
Signal & fixable & correct & fixable & correct & fixable & correct \\
\midrule
2 samples, temperature 0.7 & 52 & 12 & 100 & 13 & 52 & 11 \\
4 samples, temperature 1.0 & 76 & 21 & 100 & 42 & 70 & 17 \\
Thinking answer differs & 48 & 5 & 100 & 7 & 48 & 4 \\
Shuffled options change answer & 56 & 13 & --- & --- & 52 & 9 \\
\bottomrule
\end{tabular}
\vspace{2pt}

{\footnotesize Fixable shared mistakes: 25, 4 and 27 questions on MMLU-Pro, MATH and MedQA.}
\caption{Share (\%) of shared mistakes that Luna fixes and of correct agreements that each signal flags as uncertain. Study 5 questions (validation and held-out pooled).}
\label{tab:detect}
\end{table*}

\begin{table*}[!htbp]
\centering\scriptsize
\setlength{\tabcolsep}{3pt}
\begin{tabular}{lcccccc}
\toprule
 & \multicolumn{2}{c}{MMLU-Pro} & \multicolumn{2}{c}{MATH} & \multicolumn{2}{c}{MedQA} \\
Router & lift & $-$ CasArt+1 & lift & $-$ CasArt+1 & lift & $-$ CasArt+1 \\
\midrule
Confidence & 2.9 & $-$3.0 [$-$4.1, $-$2.1] & 5.6 & $-$3.2 [$-$4.0, $-$2.4] & 2.6 & $-$2.5 [$-$3.5, $-$1.7] \\
CasArt & 4.4 & $-$1.5 [$-$2.2, $-$0.8] & 7.7 & $-$1.1 [$-$1.6, $-$0.7] & 4.0 & $-$1.1 [$-$1.8, $-$0.5] \\
SC+1 (conf.\ ties) & 5.8 & $-$0.2 [$-$0.6, 0.2] & 8.4 & $-$0.4 [$-$0.7, 0.0] & 4.5 & $-$0.5 [$-$1.0, $-$0.2] \\
CasArt+1 & 5.9 & -- & 8.8 & -- & 5.1 & -- \\
4 samples at temperature 1 + conf.\ ties & 7.1 & +1.1 [0.4, 1.9] & 9.7 & +0.9 [0.4, 1.4] & 6.0 & +1.0 [0.2, 1.6] \\
CasArt with 4 samples & 7.0 & +1.1 [0.4, 1.8] & 9.5 & +0.7 [0.3, 1.2] & 6.2 & +1.1 [0.5, 1.7] \\
Thinking disagrees + conf.\ ties & 6.7 & +0.8 [0.0, 1.4] & 9.9 & +1.1 [0.6, 1.7] & 6.2 & +1.1 [0.2, 1.8] \\
CasArt with thinking & 6.7 & +0.8 [0.2, 1.4] & 9.8 & +1.0 [0.6, 1.6] & 6.5 & +1.4 [0.6, 2.0] \\
Shuffled options + conf.\ ties & 5.8 & $-$0.1 [$-$0.8, 0.7] & --- & --- & 5.7 & +0.6 [$-$0.2, 1.4] \\
CasArt with shuffled options & 6.0 & +0.1 [$-$0.6, 0.9] & --- & --- & 5.9 & +0.8 [0.0, 1.5] \\
CasArt+1 with 4 samples and thinking & 7.2 & +1.3 [0.7, 1.9] & 10.1 & +1.3 [0.8, 1.8] & 6.8 & +1.8 [1.1, 2.4] \\
CasArt trained on the four-teacher label (agrees with all four) & 4.4 & $-$1.6 [$-$2.2, $-$0.9] & 7.6 & $-$1.2 [$-$1.7, $-$0.7] & 3.9 & $-$1.2 [$-$1.9, $-$0.6] \\
\bottomrule
\end{tabular}
\caption{Mean lift (points) and difference from CasArt+1 (95\% CI) when more cheap compute is spent. Study 5 questions (validation and held-out pooled).}
\label{tab:compute}
\end{table*}

\section{Related Methods and Published-Router Comparisons}
\label{sec:litacc}

\subsection{Additional Related Work}
\label{app:related}

\paragraph{Prediction targets and evaluation controls.}
Signed rescue routing \citep{signedrescue2026} predicts repairs and damages with separate supervised heads, making the training objective target-dependent. In our exploratory study 1 comparison, training on the teacher's repairs transfers less effectively to Luna than training on cheap-model errors (Appendix~\ref{app:study1}). Other work identifies sensitivity to judge labels, truncation, formatting, and weak controls \citep{unsolvability2026,pishehvar2026escalation}, while agreement can remain confidently wrong \citep{ding2026agree}. Our evaluation uses internal preregistration, as in \citet{johnson2026frontdoor}, alongside explicit parsing rules, truncation controls, and alternative tie-breaking policies.

\paragraph{Routing, calibration, and supervision requirements.}
Routers designed to adapt to new users or model pools can learn from labeled outcomes for other models \citep{zeng2026metarouter,lai2026pretrainroute}. C3PO (Section~\ref{sec:related}) studies probabilistic cost constraints, while the unified routing and cascading formulation of \citet{dekoninck2025unified} emphasizes the role of quality estimates. CasArt supplies a routing score without correctness labels or target-model answers during fitting.

Selective question answering under distribution shift trains a correctness-based calibrator \citep{kamath2020selective}; the classical reject option thresholds posterior correctness \citep{chow1970optimum}. Learning to defer with limited expert predictions still uses some expert outputs and ground-truth labels \citep{hemmer2023limited}. UniRoute describes unseen models through their errors on labeled prompts \citep{jitkrittum2026uniroute}. In contrast, CasArt does not use deployment-target outputs to fit its ranking score.

\citet{zellinger2026rational} model the joint distribution of adjacent models' calibrated confidences using copulas fitted from correctness labels. Proposition~\ref{prop:sufficient} instead characterizes rankings under assumptions on the target's conditional error rates on shared mistakes, other errors, and correct cheap-model answers. The proposition motivates the supervision signal; its assumptions are not claimed to hold exactly in the empirical evaluations.

\paragraph{How many labels are needed?}
\citet{kapoor2024taught} fine-tune uncertainty estimates using approximately a thousand graded answers. Our learning curves also show that relatively few labels can suffice: with 250 labeled queries, the answer-key router is within 0.6 points of its 2{,}000-query lift on every main task (Table~\ref{tab:curves}). CasArt's advantage is avoiding grading during router fitting, not demonstrating that supervised routers necessarily require large labeled datasets.

\paragraph{Additional generations and uncertainty estimation.}
SelfCheckGPT \citep{manakul2023selfcheckgpt}, SAC$^3$ \citep{zhang2023sac3}, and LM vs LM \citep{cohen2023lmvslm} use repeated samples, perturbed queries, or another model to assess reliability. Inference-time distillation can fall back to a teacher when student samples disagree \citep{sarukkai2025itd}. DeepConf \citep{fu2026deepconf} filters sampled reasoning traces using token confidence; early-stopping self-consistency \citep{li2024escape} limits sampling after agreement; and CISC \citep{taubenfeld-etal-2025-confidence} weights sampled answers by confidence. These approaches use additional inference-time computation, whereas CasArt itself requires no extra generation and CasArt+1 uses one extra cheap-model sample.

Black-box uncertainty estimation \citep{lin2024generating}, sample-consistency calibration \citep{lyu2025calibrating}, and BSDetector \citep{chen2024bsdetector} likewise exploit information from multiple outputs or model assessments. Benchmarks show that the effectiveness of uncertainty scores varies across tasks and answer lengths \citep{vashurin2025polygraph}. Length-sensitive correctness measures can also interact with length-based uncertainty scores \citep{santilli2025revisiting}; Appendix~\ref{app:deploy} therefore re-scores Natural Questions with exact matching rather than the overlap-based matcher.

\paragraph{Model access and deployment computation.}
Contrast-consistent search uses model hidden states and paired statements \citep{burns2023discovering}. Surrogate confidence estimation evaluates a closed model's answer using an open model's probabilities at inference time \citep{shrivastava2023llamas}. Speculative cascades verify cheap-model tokens with a stronger model and require token-level target access \citep{narasimhan2025speculative}. CasArt instead fits its teacher-based signal offline and uses the query, cheap response, token log-probabilities, length, and format indicators when deployed. Table~\ref{tab:positioning} summarizes the supervision and inference-time requirements of the closest methods.

\begin{table*}[t]
\centering\small
\setlength{\tabcolsep}{3pt}
\begin{adjustbox}{max width=\textwidth}
\begin{tabular}{@{}p{2.8cm}p{4.2cm}p{1.2cm}p{1.7cm}p{4.3cm}@{}}
\toprule
Method & Training signal & Target answers & Extra & Routing features \\
\midrule
\multicolumn{5}{l}{\textit{Correctness-supervised learned methods}} \\
\citet{gupta2024cascades}
& Correctness of both models & Yes & 0
& Token-probability quantiles; optional embeddings \\
Post-hoc rules \citep{jitkrittum2023cascade}
& Correctness of both models & Yes & 0
& Cheap-model class probabilities \\
\midrule
\multicolumn{5}{l}{\textit{Label-free, target-dependent learned methods}} \\
\citet{noorani2026disagreement}
& Disagreement with strong-model samples, corrected by strong-model self-disagreement
& Yes & 0 (or several) & Weak-response hidden states \\
C3PO \citep{valkanas2025c3po}
& Agreement of own samples with the strongest model
& Yes & Several samples & Sample consistency \\
TRACER \citep{rida2026tracer}
& Agreement of a trained classifier with the model it defers to
& Yes & 0 & Classifier confidence \\
\midrule
\multicolumn{5}{l}{\textit{Label-free, target-independent learned methods}} \\
\citet{zollo2026unsupervised}
& Offline agreement among own samples
& No & 0 & Hidden-state embeddings of one generation \\
SEP \citep{kossen2024semantic}
& Semantic entropy of 5--10 offline samples
& No & 0 & Hidden states of one generation \\
CasArt
& Offline teacher disagreement or self-disagreement
& No & 0 & Query and response text, log-probability, length, and two format flags \\
CasArt+1
& Same supervision as CasArt
& No & 1 & CasArt score and agreement with one resample \\
\midrule
\multicolumn{5}{l}{\textit{Training-free methods}} \\
Confidence \citep{jitkrittum2023cascade}
& None & No & 0 & Cheap-model class probabilities \\
CISC \citep{taubenfeld-etal-2025-confidence}
& None & No & Several samples & Confidence of sampled answers \\
\citet{kolawole2025agreement}
& None & No & Model ensemble & Agreement within each cascade level \\
\bottomrule
\end{tabular}
\end{adjustbox}
\caption{\textbf{Training signals and inference-time requirements of related methods.}
Target answers indicates whether fitting requires outputs from the deployment target or strong model used by the method.
Extra counts additional inference-time generations beyond the initial cheap-model answer; ensemble methods use additional models rather than resamples from one model.
The two variants from \citet{jitkrittum2023cascade} are listed separately because their supervision requirements differ.
Entries describe the specified variants, not every configuration of each method.
Uncertainty-estimation methods are included for their scoring mechanisms.}
\label{tab:positioning}
\end{table*}

\subsection{Study 1 Comparisons}

On the study 1 data, CasArt has higher cascade accuracy than the evaluated published-router implementations with no additional cheap samples at both reported escalation budgets and with both frontier targets. Table~\ref{tab:litacc} shows the Luna comparison. These analyses pool validation and held-out questions and are exploratory.

Most published comparators are 3--7 accuracy points below CasArt at 40\% escalation. Question-only implementations, including RouteLLM, $k$NN, and Avengers-Pro, remain close to random escalation. This pattern is consistent with useful information being available in the generated response, but differences in architectures and implementations mean that the cross-method comparison does not isolate the causal effect of any one feature.

Weak-to-strong routing trained on 8{,}000 Luna answers is the closest published comparator at 40\% escalation in Table~\ref{tab:litacc}. In pooled mean lift, it trails CasArt by 1.2 points without its self-disagreement correction and by 1.5 [0.4, 2.5] with the correction. Across eight pooled comparisons involving $k$NN, an MLP, Avengers-Pro, and the FrugalGPT scorer, replacing cheap-error supervision with disagreement increases lift by 0.2--1.3 points.

A router distilled from self-consistency, following the offline-prediction approach of \citet{zollo2026unsupervised}, is not clearly different from CasArt: its differences are $+0.3$ [$-0.4$, 1.1] points on Luna and $-0.2$ [$-0.9$, 0.6] on Sol.

\begin{table}[t]
\centering\scriptsize
\setlength{\tabcolsep}{3pt}
\begin{adjustbox}{max width=\columnwidth}\begin{tabular}{lccc}
\toprule
Router & Extra samples & 20\% & 40\% \\
\midrule
Cheap model only & 0 & 45.5 & 45.5 \\
Random escalation & 0 & 53.9 & 62.3 \\
Cross-model perplexity \citep{gorbett2026crossmodel} & 0 & 54.7 & 62.4 \\
RouteLLM \citep{ong2024routellm} & 0 & 54.7 & 63.6 \\
Avengers-Pro \citep{zhang2025avengerspro} & 0 & 55.3 & 65.3 \\
$k$NN \citep{knnrouting2025} & 0 & 56.0 & 64.4 \\
AutoMix \citep{aggarwal2023automix} & 0 & 56.8 & 66.5 \\
Confidence & 0 & 57.7 & 65.4 \\
FrugalGPT scorer \citep{chen2023frugalgpt} & 0 & 57.3 & 65.5 \\
W2S on Luna \citep{noorani2026disagreement} & 0 & 57.0 & 68.2 \\
Answer-key router & 0 & 58.4 & 68.4 \\
\textbf{CasArt} & 0 & \textbf{59.1} & \textbf{69.5} \\
\midrule
Self-consistency \citep{wang2023selfconsistency} & 1 & 57.3 & \textbf{69.9} \\
\textbf{CasArt+1} & 1 & \textbf{59.3} & 69.6 \\
Self-consistency & 2 & 59.8 & 70.5 \\
Self-consistency & 5 & 60.9 & 71.6 \\
\midrule
Luna only & 0 & 87.4 & 87.4 \\
\bottomrule
\end{tabular}\end{adjustbox}
\caption{Study 1 comparison with published-router implementations.
Cascade accuracy (\%) on pooled MMLU-Pro validation and held-out questions ($n=1{,}000$), using Qwen3-1.7B and escalating 20\% or 40\% of queries to Luna.
Extra samples counts additional cheap-model answers, not all inference-time computation: AutoMix self-verification and cross-model perplexity each require an additional model call.
These comparisons are exploratory.}
\label{tab:litacc}
\end{table}

\subsection{Main-Study Comparisons}

Table~\ref{tab:mainbaselines} repeats the published-router comparison using Qwen3-32B. The router variants, supervision signals, and metric were fixed before this analysis, but earlier analyses had already used the same evaluation questions. These comparisons are therefore exploratory rather than an additional untouched confirmation.

All learned routers use the same 2{,}000 training queries per task as CasArt. Settings follow study 1, with two changes: $k$NN and Avengers-Pro use Qwen3-Embedding-0.6B rather than text-embedding-3-small, and the FrugalGPT scorer accepts up to 512 tokens rather than 384. RouteLLM is omitted because the released implementation uses text-embedding-3-small. The FrugalGPT implementation reads the question without its options and the final answer, rather than CasArt's full response features.

Unlike study 1, changing these baselines from cheap-error supervision to disagreement yields essentially unchanged lift in the main study. This contrast limits any general claim that disagreement must improve other routing architectures; the main result is that it can substitute for correctness supervision without a material loss in these evaluated configurations.

\begin{table*}[t]
\centering\footnotesize
\begin{adjustbox}{max width=\textwidth}
\begin{tabular}{@{}llccccl@{}}
\toprule
Router & Trained on & MMLU-Pro & MATH & MedQA & Pooled & Minus CasArt \\
\midrule
CasArt & disagreement & 4.7 & 8.5 & 2.8 & 4.66 & -- \\
Answer-key router & cheap error & 4.6 & 8.7 & 2.7 & 4.60 & -- \\
Confidence & -- & 3.5 & 7.3 & 1.8 & 3.53 & -- \\
\midrule
FrugalGPT scorer & cheap error & 3.2 & 7.4 & 0.7 & 3.01 & $-1.65$ [$-2.13$, $-1.25$] \\
 & disagreement & 3.3 & 7.4 & 0.6 & 3.00 & $-1.66$ [$-2.11$, $-1.27$] \\
$k$NN & cheap error & 2.4 & 4.9 & 0.4 & 2.06 & $-2.60$ [$-3.17$, $-2.08$] \\
 & disagreement & 2.3 & 4.8 & 0.4 & 2.02 & $-2.64$ [$-3.16$, $-2.15$] \\
 & per-model correctness & 2.1 & 4.7 & 0.5 & 1.95 & $-2.72$ [$-3.28$, $-2.18$] \\
Avengers-Pro & cheap error & 2.2 & 3.3 & 0.3 & 1.61 & $-3.05$ [$-3.66$, $-2.51$] \\
 & disagreement & 2.1 & 3.0 & 0.4 & 1.60 & $-3.06$ [$-3.68$, $-2.50$] \\
 & per-model correctness & 2.1 & 3.5 & 0.3 & 1.61 & $-3.05$ [$-3.63$, $-2.53$] \\
\bottomrule
\end{tabular}
\end{adjustbox}
\caption{Main-study comparison with published-router implementations.
Mean lift (accuracy points) on 3{,}707 fresh questions; intervals describe the pooled difference from CasArt.
The FrugalGPT scorer averages five seeds and reads the question without its options and the final answer, rather than the full response.
Per-model correctness predicts Luna correctness minus cheap-model correctness and therefore requires Luna answers for training.
The comparisons are exploratory; implementation details appear in Appendix~\ref{app:baselines}.}
\label{tab:mainbaselines}
\end{table*}

\subsection{Implementation Details of Published Baselines}
\label{app:baselines}

Table~\ref{tab:baselines} reports study 1 lift and intervals on the holdout and pooled sets. The descriptions below specify our implementations and adaptations; their results should not be read as a comparison of all possible configurations of the original methods.

\paragraph{Question-embedding routers.}
The $k$NN, MLP, Avengers-Pro, and RouteLLM variants use question embeddings to predict cheap-model error, per-model correctness, or disagreement. Study 1 uses text-embedding-3-small \citep{openai2024embeddings}. The $k$NN baseline uses $k=100$, and Avengers-Pro uses $k$-means clusters with $K$ selected by cross-validation. RouteLLM-MF uses the released \texttt{mf\_gpt4\_augmented} checkpoint, both unchanged and fine-tuned on 602 decisive Qwen3-8B-versus-Qwen3-1.7B pairs.

\paragraph{Answer scorers and weak-to-strong routing.}
DistilBERT scorers \citep{sanh2019distilbert} read the question and cheap-model answer, following the FrugalGPT scorer formulation. W2S is our reimplementation of \citet{noorani2026disagreement}; the linked repository contained only a README when we implemented it in December 2026. Probes use mean-pooled response hidden states and soft agreement with four sampled answers per training query from either Qwen3-8B or Luna. The Luna variant requires 8{,}000 frontier calls. We evaluate versions with and without the strong model's self-disagreement correction.

With the 8B teacher, the correction reduces routing performance. The teacher's own samples disagree on 27\% of questions in this setting; this observation motivates caution about the correction but does not by itself identify the cause of the reduction.

\paragraph{Additional inference-time signals.}
Self-consistency uses additional Qwen3-1.7B answers sampled at temperature 0.7. Self-verification asks the cheap model whether its initial answer is correct. Cross-model entropy and perplexity use the 8B model to score the cheap response. These verification and scoring operations incur additional inference-time computation even when they are not counted as extra cheap answer samples in Table~\ref{tab:litacc}.

\paragraph{Distilled self-consistency.}
The distilled router learns to predict disagreement with five cheap-model samples from the text and hidden-state features of one response. It requires no extra inference-time sample. It does not satisfy the prespecified criterion of an interval above zero relative to CasArt on both frontier targets, and it trails five-sample self-consistency by 1.8 [0.8, 2.8] points. Adding the five-sample agreement rate to the text router also produces no clear gain over self-consistency alone: $-0.4$ [$-1.1$, 0.2] points on Luna. These comparisons indicate that predicting sample agreement and observing the samples directly are not interchangeable.

\begin{table*}[t]
\centering\footnotesize
\begin{adjustbox}{max width=\linewidth}\begin{tabular}{lcccc}
\toprule
 & \multicolumn{2}{c}{Holdout ($n=500$)} & \multicolumn{2}{c}{Pooled ($n=1{,}000$)} \\
Router & To Luna & To Sol & To Luna & To Sol \\
\midrule
\textbf{CasArt (label-free, text)} & \textbf{6.0 [4.4, 7.4]} & \textbf{6.5 [5.0, 7.9]} & \textbf{5.7 [4.6, 6.8]} & \textbf{5.9 [4.8, 7.0]} \\
\textbf{CasArt (label-free, answer hidden)} & \textbf{5.8 [4.2, 7.3]} & \textbf{5.1 [3.6, 6.7]} & \textbf{5.6 [4.6, 6.7]} & \textbf{5.4 [4.3, 6.5]} \\
Answer-key router (text) & 5.9 [4.3, 7.3] & 6.6 [5.0, 8.0] & 5.1 [4.0, 6.3] & 5.7 [4.6, 6.7] \\
Distilled self-consistency & 6.0 [4.5, 7.5] & 5.6 [4.2, 7.0] & 6.0 [4.9, 7.1] & 5.8 [4.7, 6.8] \\
W2S, no correction, trained on Luna & 4.7 [3.1, 6.3] & 5.5 [3.9, 7.0] & 4.5 [3.4, 5.6] & 5.1 [4.0, 6.2] \\
W2S, full, trained on Luna & 4.3 [2.7, 5.8] & 4.8 [3.2, 6.5] & 4.2 [3.0, 5.3] & 4.8 [3.7, 6.0] \\
W2S, no correction, 8B teacher & 4.7 [2.9, 6.1] & 5.0 [3.4, 6.6] & 4.7 [3.6, 5.8] & 4.9 [3.7, 6.0] \\
W2S, full, 8B teacher & 2.0 [0.3, 3.6] & 2.3 [0.6, 4.1] & 2.4 [1.3, 3.6] & 2.8 [1.6, 3.9] \\
Confidence (no training) & 4.0 [2.4, 5.6] & 4.0 [2.4, 5.6] & 3.4 [2.2, 4.5] & 3.6 [2.5, 4.6] \\
kNN, disagreement & 3.8 [2.1, 5.3] & 3.6 [2.0, 5.1] & 2.1 [1.0, 3.2] & 1.9 [0.9, 3.0] \\
kNN, cheap-wrong & 2.4 [0.6, 4.0] & 2.7 [1.1, 4.3] & 0.8 [$-$0.3, 2.0] & 1.3 [0.2, 2.4] \\
kNN, per-model & 0.5 [$-$1.1, 2.1] & 0.3 [$-$1.2, 2.1] & $-$0.1 [$-$1.2, 1.0] & $-$0.2 [$-$1.3, 1.0] \\
RouteLLM-MF, fine-tuned & $-$1.3 [$-$2.9, 0.3] & $-$0.8 [$-$2.4, 0.8] & $-$0.7 [$-$1.8, 0.4] & $-$0.3 [$-$1.3, 0.8] \\
RouteLLM-MF, off the shelf & 0.4 [$-$1.3, 2.0] & 0.6 [$-$1.1, 2.2] & 1.0 [$-$0.2, 2.1] & 1.0 [$-$0.2, 2.1] \\
DistilBERT scorer, disagreement & 4.7 [3.2, 6.2] & 5.0 [3.5, 6.6] & 3.6 [2.5, 4.8] & 3.9 [2.7, 4.9] \\
FrugalGPT scorer (DistilBERT) & 4.3 [2.8, 5.9] & 4.8 [3.3, 6.4] & 3.3 [2.2, 4.4] & 3.7 [2.5, 4.8] \\
MLP router, disagreement & 4.0 [2.5, 5.6] & 3.5 [2.0, 5.1] & 2.9 [1.8, 4.1] & 2.6 [1.5, 3.7] \\
MLP router, cheap-wrong & 3.2 [1.5, 4.8] & 3.3 [1.6, 4.8] & 2.1 [1.0, 3.2] & 2.3 [1.1, 3.4] \\
MLP router, per-model & $-$1.0 [$-$2.7, 0.6] & $-$1.0 [$-$2.6, 0.7] & $-$1.1 [$-$2.2, 0.0] & $-$1.1 [$-$2.2, 0.0] \\
Avengers-Pro, disagreement & 3.1 [1.4, 4.7] & 2.8 [1.2, 4.3] & 2.2 [1.1, 3.3] & 2.2 [1.1, 3.2] \\
Avengers-Pro, cheap-wrong & 2.7 [1.0, 4.2] & 2.9 [1.3, 4.4] & 0.9 [$-$0.2, 2.0] & 1.5 [0.4, 2.5] \\
Avengers-Pro, per-model & $-$0.7 [$-$2.3, 1.0] & $-$1.2 [$-$2.9, 0.5] & 0.0 [$-$1.2, 1.1] & $-$0.4 [$-$1.6, 0.8] \\
\midrule
Self-consistency, 5 extra samples & 8.1 [6.7, 9.4] & 8.1 [6.7, 9.3] & 7.7 [6.8, 8.7] & 7.7 [6.7, 8.6] \\
Self-consistency, 2 extra samples & 6.7 [5.2, 8.1] & 6.4 [5.0, 7.8] & 6.6 [5.6, 7.7] & 6.5 [5.5, 7.5] \\
Self-consistency, 1 extra sample & 4.9 [3.3, 6.4] & 4.9 [3.2, 6.3] & 4.8 [3.7, 5.9] & 4.9 [3.9, 6.0] \\
Self-verification (AutoMix) & 4.2 [2.7, 5.5] & 4.6 [3.1, 5.9] & 3.4 [2.3, 4.5] & 3.8 [2.7, 4.8] \\
Cross-model entropy (8B) & 3.8 [2.3, 5.5] & 4.8 [3.1, 6.3] & 2.5 [1.4, 3.8] & 3.2 [2.1, 4.4] \\
Cross-model perplexity (8B) & 0.3 [$-$1.3, 1.9] & 1.2 [$-$0.5, 2.7] & 0.1 [$-$1.0, 1.3] & 0.5 [$-$0.5, 1.6] \\
Cross-model perplexity, answer span & $-$0.5 [$-$2.2, 1.1] & $-$0.4 [$-$2.0, 1.2] & $-$0.2 [$-$1.4, 0.9] & 0.1 [$-$1.0, 1.2] \\
\midrule
CasArt + self-consistency feature (5 samples) & 7.7 [6.3, 9.1] & 8.1 [6.8, 9.5] & 7.3 [6.2, 8.3] & 7.5 [6.4, 8.4] \\
\bottomrule
\end{tabular}
\end{adjustbox}
\caption{Study 1 published-router and uncertainty baselines.
Mean lift (accuracy points, 95\% bootstrap intervals) is reported separately for the holdout and for pooled validation and holdout questions.
All trained comparisons use the same set of 2{,}000 training questions.
W2S denotes our reimplementation; full includes the strong model's self-disagreement correction.
The labels identify each implementation's training signal and input representation.
Implementation details, training budgets, and additional inference-time computation are described in Appendix~\ref{app:baselines}.
All comparisons are exploratory.}
\label{tab:baselines}
\end{table*}

\section{Generalization Across Target Models}
\label{app:gptoss}

We specified this secondary analysis before generating gpt-oss-120b answers for the evaluation sets from studies 1--4. Routers and combiners were transferred without refitting; Qwen3-1.7B remains the cheap model and Qwen3-8B the teacher.

CasArt+1 improves over SC+1 with an interval above zero on five of the six non-code sets (Table~\ref{tab:gptoss}). The exception is the original MMLU-Pro set, where the margin is $+0.4$ points with an interval including zero. On that set, gpt-oss accuracy is 80\%, compared with 87\% for Luna. CasArt's advantage over confidence is also smaller with gpt-oss on MMLU-Pro and similar elsewhere.

These results show that a router fitted without the deployment target can transfer to another target in the evaluated settings. They do not establish that target accuracy alone determines transfer: Equation~\eqref{eq:identity} depends on conditional error patterns, not only aggregate accuracy.

\begin{table*}[t]
\centering\small
\setlength{\tabcolsep}{2pt}
\begin{adjustbox}{max width=\textwidth}\begin{tabular}{lcccc}
\toprule
 & \multicolumn{2}{c}{CasArt+1 $-$ SC+1} & \multicolumn{2}{c}{CasArt $-$ confidence} \\
\cmidrule(lr){2-3}\cmidrule(l){4-5}
Set ($n$; accuracy) & gpt-oss & Luna & gpt-oss & Luna \\
\midrule
MMLU-Pro (1{,}000; 46/80/87) & +0.4 [$-$0.3, 1.3] & +1.4 [0.6, 2.1] & +1.0 [$-$0.3, 2.2] & +2.3 [1.1, 3.5] \\
MMLU-Pro fresh (1{,}000; 45/79/85) & +1.1 [0.3, 2.0] & +1.4 [0.7, 2.2] & +0.8 [$-$0.5, 2.2] & +2.1 [0.8, 3.4] \\
MATH (1{,}000; 59/95/96) & +0.9 [0.2, 1.5] & +1.1 [0.6, 1.8] & +1.2 [0.3, 2.0] & +0.9 [0.1, 1.8] \\
MATH fresh (1{,}000; 58/93/94) & +0.9 [0.2, 1.6] & +1.5 [1.0, 2.2] & +1.6 [0.9, 2.3] & +1.6 [0.9, 2.4] \\
MedQA (500; 46/89/95) & +1.9 [0.7, 2.9] & +2.0 [0.9, 3.0] & +2.6 [0.3, 4.5] & +2.5 [0.3, 4.3] \\
FinQA (500; 58/76/80) & +1.8 [0.6, 2.9] & +1.8 [0.4, 3.0] & +1.3 [0.1, 2.6] & +0.8 [$-$0.4, 2.0] \\
Code (410; 22/60/67) & $-$1.8 [$-$3.8, 0.2] & $-$2.0 [$-$4.0, $-$0.2] & $-$0.1 [$-$1.3, 0.9] & +0.2 [$-$0.8, 1.1] \\
\bottomrule
\end{tabular}\end{adjustbox}
\caption{Transfer to gpt-oss-120b as an alternative target, without refitting routers or combiners.
The cheap model is Qwen3-1.7B and the teacher is Qwen3-8B.
Entries are paired differences in mean lift (accuracy points, 95\% intervals); the first column gives set size and cheap/gpt-oss/Luna accuracies (\%).
With gpt-oss as target, CasArt minus the answer-key router is $+0.4$ [$-0.7$, 1.3] on MedQA, $+0.7$ [$-0.3$, 1.6] on FinQA, and $+0.2$ [$-0.1$, 0.7] on code.}
\label{tab:gptoss}
\end{table*}

\section{Screened-Out Settings and Negative Results}
\label{app:negative}

\subsection{Unreliable Teacher Agreement and Small Target Gaps}

On 200 SuperGPQA questions \citep{du2025supergpqa}, accuracies are 27.5\% for the cheap model, 35.0\% for Qwen3-8B, 42.0\% for Qwen3-32B, and 63.5\% for Luna. Among answers on which the cheap model agrees with the 8B teacher, 57\% are incorrect; using the 32B teacher reduces this proportion to 49\%, compared with 5\% on MATH. These results indicate unreliable agreement, not that disagreement has no predictive information.

On BIRD text-to-SQL \citep{li2023bird}, where answers are compared by executed results, agreed cheap-model outputs are incorrect 42\% of the time with the 8B teacher and 38.5\% with the 32B teacher. The 32B model and Luna both achieve 51.5\% accuracy. With Qwen3-32B as the cheap model on FinQA, Luna is only three accuracy points better. The screen therefore excludes settings for two distinct reasons: unreliable teacher agreement and limited target advantage. Full routing evaluations were not completed on these excluded settings.

\subsection{Earlier Router Designs}

An earlier LoRA-tuned Qwen3-0.6B router predicted repair, damage, or no change using next-token probabilities. It did not establish the one-point noninferiority criterion relative to always escalating on GSM8K \citep{cobbe2021gsm8k} or SVAMP \citep{patel2021svamp}. Accuracy differences were $-1.4$ [$-3.0$, 0.0] points at 99.5\% of the target-only cost on GSM8K and $-0.2$ [$-1.4$, 0.9] at 64\% on SVAMP. The router's own inference cost reduced the available savings, and confidence performed similarly.

On GSM8K, confidence, disagreement-trained routers, and labeled routers all achieved approximately four points of lift with overlapping intervals. This evaluation did not clearly distinguish them. For the 10\% of MMLU-Pro queries missed by Qwen3-1.7B, Qwen3-8B, and Luna alike, the tested label-free signals achieved AUROCs of 0.47--0.63, indicating limited discrimination in that experiment.

\paragraph{Distilling sample agreement.}
The five-sample self-disagreement predictor described in Appendix~\ref{app:baselines} differs from CasArt by $+0.3$ [$-0.4$, 1.1] points but remains below directly computed five-sample self-consistency. This unsuccessful improvement attempt is retained because it distinguishes the information recoverable from one response from information observed through additional generations.

\subsection{Evaluation Artifacts}

In an earlier GSM8K analysis, a selector that retained the cheap answer when the target appeared incorrect seemed to exceed always-escalate accuracy by 2.4 points. Inspection showed that 19 of 34 apparent damages were correct target answers rejected by the parser. This apparent improvement was therefore not reliable evidence of better selection.

On an incident-diagnosis benchmark, a structural feature initially appeared comparable to a 26B language-model judge. Rebuilding labels from the injected faults reduced both scores and produced wide intervals. These examples motivate the explicit parsing and evaluation controls used in the reported studies.

\section{Complementary Approaches}
\label{app:complementary}

\subsection{Routing with Final-Answer-Distilled Cheap Models}
\label{app:distill}

We examine final-answer distillation as an alternative use of an offline teacher. Qwen3-1.7B is fully fine-tuned and Qwen3-32B is adapted with rank-16 LoRA \citep{hu2022lora}, using 10{,}906 final gpt-oss-120b answers on unlabeled queries disjoint from every evaluation set. Training uses two epochs and no correctness filter. The students do not receive the teacher's reasoning traces.

Both distilled models have lower accuracy on every held-out task under this procedure (Table~\ref{tab:distill}). The teacher reasons in a separate channel and produces short final answers; the distilled 1.7B model averages approximately 160 output tokens on MMLU-Pro. A shift toward shorter answers is consistent with the training format, but these observations do not establish why accuracy declined. Distillation with reasoning traces or other training choices could behave differently.

Routing remains useful with these distilled models (Table~\ref{tab:distillroute}). In exploratory analyses that reuse the held-out sets, CasArt is within one point of the answer-key router on every task. CasArt+1 has a higher point estimate than SC+1 in all six non-code comparisons, and CasArt exceeds confidence in six of eight comparisons. These are point-estimate comparisons, not additional registered equivalence or superiority tests.

\begin{table}[t]
\centering\footnotesize
\begin{adjustbox}{max width=\columnwidth}\begin{tabular}{lcccc}
\toprule
 & MMLU-Pro & MATH & MedQA & Code \\
\midrule
Qwen3-1.7B & 47.4 & 58.0 & 45.6 & 22.0 \\
Distilled 1.7B & 40.4 & 37.4 & 42.4 & 12.0 \\
Qwen3-32B & 71.8 & 78.4 & 83.0 & 37.6 \\
Distilled 32B & 68.8 & 64.4 & 79.0 & 33.2 \\
\bottomrule
\end{tabular}\end{adjustbox}
\caption{Accuracy (\%) before and after final-answer-only distillation on the held-out tasks from studies 1, 2, 4, and 5.
The results describe the tested distillation procedure, not distillation methods in general.}
\label{tab:distill}
\end{table}

\begin{table*}[t]
\centering\small
\begin{adjustbox}{max width=\textwidth}\begin{tabular}{lcccc}
\toprule
 & MMLU-Pro & MATH & MedQA & Code \\
\midrule
Distilled 1.7B & +1.9 / +0.8 / +3.4 & +2.8 / 0.0 / +2.2 & +1.2 / +0.1 / $-$0.3 & $-$1.0 / +0.1 / +1.3 \\
Distilled 32B & +0.7 / +0.5 / +1.8 & +1.3 / +0.1 / +3.4 & +1.5 / $-$0.1 / +0.2 & $-$1.1 / +0.2 / $-$0.2 \\
\bottomrule
\end{tabular}\end{adjustbox}
\caption{Routing with distilled cheap models on the reused held-out sets, with Luna as target.
Each cell reports, in order, CasArt+1 minus SC+1, CasArt minus the answer-key router, and CasArt minus confidence, in accuracy points of mean lift.
These are exploratory point estimates.}
\label{tab:distillroute}
\end{table*}

\subsection{Compatibility with Speculative Decoding}
\label{app:specdec}

Speculative decoding reduces the computation required for a target-model generation rather than deciding which queries should reach the target. Our implementation requires access to the target's token-level computation and therefore cannot be applied through the completion-only frontier API used in these experiments.

Using Qwen3-32B as the target and Qwen3-1.7B to draft three tokens \citep{leviathan2023speculative}, our vLLM experiment accepts 78\% of drafted tokens. Measured speedups are 1.6--2.6$\times$ with four concurrent requests and 0.8--1.4$\times$ under heavy batching, with unchanged accuracy. Values below $1\times$ indicate that the speculative configuration is slower at some batching conditions.

Routing and speculative decoding address different sources of cost: routing reduces the number of queries sent to the target, while speculative decoding can accelerate the target calls that remain when the required model access is available.
\section{Deployment and Mechanism Analyses}
\label{app:deploy}
All analyses in this section use existing outputs of the main study and study 7 and are exploratory.

\textbf{Thresholds set before deployment.} A deployment fixes a score threshold before it sees traffic. We set the threshold at the quantile of the training queries' scores that matches the planned Luna share $q\in\{0.1,0.2,0.3,0.4\}$ and applied it to the fresh questions. The realized share differed from the plan by at most 1.3 (MMLU-Pro), 4.4 (MATH) and 1.9 (MedQA) points, and the realized accuracy differed from the accuracy at the planned share by at most 0.1, 1.0 and 0.5 points (CasArt; confidence: 0.2, 0.7, 0.2). On Natural Questions the gaps were 4.3 and 0.8 points.

\textbf{Mixed traffic.} One CasArt router trained on the union of the three main tasks and ranked over their pooled fresh questions lifted accuracy by 4.8 points, against 4.7 for an answer-key router trained the same way ($+0.15$ [0.02, 0.30]), 4.8 for per-task CasArt routers merged by predicted probability ($+0.03$ [$-$0.05, 0.12]) and 2.8 for confidence ($+2.0$ [1.5, 2.4]). At a 20\% budget the pooled router sent 28\% of MMLU-Pro, 24\% of MATH and 10\% of MedQA questions to Luna, where confidence sent 18\%, 9\% and 27\%: confidence spends most of the budget on MedQA, where Luna's gain over the cheap model is smallest.

\begin{table}[!htbp]
\centering\footnotesize
\begin{adjustbox}{max width=\columnwidth}\begin{tabular}{llcccc}
\toprule
Task & Router & $r=1/30$ & $1/10$ & $1/3$ & break-even $r$ \\
\midrule
MMLU-Pro & CasArt+1 & 61\% & 75\% & 122\% & 0.22 \\
 & SC+1 (conf.\ ties) & 63\% & 76\% & 124\% & 0.22 \\
 & Confidence & 76\% & 82\% & 106\% & 0.27 \\
MATH & CasArt+1 & 66\% & 83\% & 146\% & 0.16 \\
 & SC+1 (conf.\ ties) & 67\% & 84\% & 147\% & 0.16 \\
 & Confidence & 79\% & 88\% & 119\% & 0.19 \\
MedQA & CasArt+1 & 71\% & 89\% & 154\% & 0.14 \\
 & SC+1 (conf.\ ties) & 78\% & 96\% & 161\% & 0.11 \\
 & Confidence & 79\% & 88\% & 121\% & 0.18 \\
\bottomrule
\end{tabular}\end{adjustbox}
\caption{Cost to come within one point of Luna-only accuracy (share of Luna-only token cost) by cheap-to-Luna token price ratio $r$, and the break-even ratio at which a router costs as much as Luna alone (main study, fresh questions).}
\label{tab:price}
\end{table}

\textbf{Price ratio.} Table~\ref{tab:price} gives the cost of each router as the price ratio changes. A sampled cheap answer costs a share $r$ of a Luna token per token, so extra samples pay off only while cheap tokens are much cheaper than frontier tokens: CasArt+1 cost less than Luna alone while $r$ stayed below 0.14--0.22, and confidence, which needs no sample, up to 0.18--0.27.

\textbf{Shared-mistake oracle by budget.} Ranking every shared mistake last with perfect knowledge changed CasArt's accuracy by 0.6, 1.1 and 2.0 points at budgets of 5, 10 and 20\% on MMLU-Pro and by nothing from 30\% on, because by then every shared mistake is escalated anyway; on MATH and MedQA the largest change was 0.3 and 0.6 points. Averaged over the budgets of the mean lift, the oracle adds 0.5, 0.1 and 0.1 points.

\textbf{Natural Questions with a stricter matcher.} Scoring answers by normalized exact match instead of token overlap lowered accuracies (cheap 24.4\%, Luna 31.7\%) but not the comparisons: CasArt $-$ confidence $+0.3$ [$-$0.1, 0.8] (overlap: $+0.1$ [$-$0.3, 0.6]), CasArt $-$ two-signal rule $+1.4$ [0.8, 2.2], CasArt+1 $-$ SC+1 $+1.7$ [0.8, 2.5] and CasArt+1 $-$ SC+1 with confidence ties $+0.4$ [$-$0.1, 0.9]. Under exact match, CasArt beat the answer-key router by $+1.1$ [0.7, 1.6], whose labels then come from the stricter matcher.

\begin{table}[!htbp]
\centering\footnotesize
\begin{adjustbox}{max width=\columnwidth}\begin{tabular}{lccccc}
\toprule
Quintile & $e_C$ & $P(D{=}1)$ & Luna error & Shared & Other \\
\midrule
1 & 5.1 & 3.5 & 3.0 & 82 (17) & 19 (21) \\
2 & 8.0 & 7.2 & 4.2 & 80 (20) & 18 (39) \\
3 & 14.2 & 12.6 & 9.2 & 56 (41) & 30 (64) \\
4 & 28.7 & 24.8 & 12.3 & 60 (58) & 25 (155) \\
5 & 55.9 & 53.0 & 18.2 & 58 (57) & 21 (358) \\
\bottomrule
\end{tabular}\end{adjustbox}
\caption{Error rates by quintile of CasArt's score (main study fresh questions pooled over the three tasks; 1 = lowest score, escalated last). $e_C$: cheap error rate; $D$: disagreement with the teacher; last two columns: share of cheap errors that Luna also gets wrong, for shared mistakes (cheap and teacher agree) and other errors (count in parentheses).}
\label{tab:mechbin}
\end{table}

\begin{table}[!htbp]
\centering\footnotesize
\setlength{\tabcolsep}{4pt}
\begin{adjustbox}{max width=\columnwidth}\begin{tabular}{lccc}
\toprule
Router & MMLU-Pro & MATH & MedQA \\
\midrule
Confidence (log-prob.) & 3.5 & 7.3 & 1.8 \\
Two-signal rule (untrained) & 4.3 & 8.5 & 2.7 \\
CasArt, self-dis.\ label & 4.7 & 8.6 & 2.8 \\
CasArt, teacher label & 4.7 & 8.5 & 2.8 \\
\bottomrule
\end{tabular}\end{adjustbox}
\caption{\textbf{Where the lift comes from} (main study, mean lift, points; exploratory). Self-dis.: label is the cheap model's disagreement with its own two samples. Other studies: Appendix Table~\ref{tab:allstudies}.}
\label{tab:signal}
\end{table}

\textbf{Mechanism by score.} Table~\ref{tab:mechbin} shows that the router's score orders the cheap model's errors and its disagreements alike, from 5\% and 4\% in the lowest quintile to 56\% and 53\% in the highest. In every quintile Luna failed on most shared mistakes and on a minority of other errors, as Proposition~\ref{prop:sufficient} assumes on average, although its parameters vary across quintiles (Appendix~\ref{app:cpu6}), but shared mistakes appear in every quintile instead of gathering at the bottom: the features do not isolate them, which bounds what any label can change.

\textbf{Further uncertainty baselines and probes.} On the main study's training and fresh questions and on Natural Questions, the cheap model also rated its own greedy answer, either as the probability of ``True'' after the question ``Is the proposed answer correct?'' \citep[P(True);][]{kadavath2022language} or as a stated confidence from 0 to 100 \citep{tian2023just,xiong2024llms}. Each costs one extra cheap call with a prefill and at most eight output tokens. On Natural Questions we also computed semantic entropy over ten extra samples \citep{kuhn2023semantic,farquhar2024semantic}. We trained logistic probes on the 32B model's hidden states (layer and pooling chosen by cross-validation on training queries) with three labels: the answer key, teacher disagreement (hidden-state CasArt), and disagreement with Luna on the training queries, the weak-to-strong label of \citet{noorani2026disagreement}. Table~\ref{tab:gpubase} gives the results (exploratory; the probe trained on Luna's answers was added after the protocol was written, and every probe selected the edge of the pre-specified grid, $C=0.01$, the strongest regularization). Used alone, P(True) and stated confidence were less accurate than CasArt and did not differ detectably from log-probability confidence. Added to CasArt as one more feature, P(True) raised its lift by $+0.5$ [0.2, 0.8] on the main tasks and $+0.4$ [0.0, 0.9] on Natural Questions. No probe beat CasArt with text features, including the one trained on Luna's answers. Semantic entropy, with ten samples, tied CasArt ($-0.2$ [$-$0.9, 0.5]) and did not beat CasArt+1 ($-0.4$ [$-$1.1, 0.3]).

\begin{table}[!htbp]
\centering\footnotesize
\begin{adjustbox}{max width=\columnwidth}\begin{tabular}{lccc}
\toprule
Score & Main lift & Main $-$ CasArt & NQ $-$ CasArt \\
\midrule
CasArt & 4.7 & -- & -- \\
P(True) & 3.8 & $-0.9$ [$-$1.4, $-$0.4] & $+0.1$ [$-$1.1, 1.2] \\
Stated confidence & 3.6 & $-1.1$ [$-$1.5, $-$0.6] & $-2.0$ [$-$3.2, $-$0.9] \\
CasArt with P(True) & 5.2 & $+0.5$ [0.2, 0.8] & $+0.4$ [0.0, 0.9] \\
CasArt with stated conf. & 5.0 & $+0.3$ [0.0, 0.5] & $+0.1$ [$-$0.3, 0.4] \\
Probe, answer key & 4.8 & $+0.2$ [$-$0.3, 0.5] & $-0.9$ [$-$2.1, 0.2] \\
Probe, teacher disagreement & 4.4 & $-0.2$ [$-$0.6, 0.1] & $-0.7$ [$-$1.8, 0.3] \\
Probe, Luna disagreement & 4.4 & $-0.2$ [$-$0.6, 0.1] & -- \\
\bottomrule
\end{tabular}\end{adjustbox}
\caption{Further baselines (mean lift, points; difference with CasArt, 95\% CI). Main: fresh questions pooled over the three tasks ($n=3{,}707$); NQ: Natural Questions holdout ($n=1{,}000$).}
\label{tab:gpubase}
\end{table}

\textbf{Latency.} At batch size one on four A100 GPUs, the 32B cheap model took 9.7--18.4\,s per question on average, longer than a Luna API call (2.3--5.6\,s), so on our hardware a cascade saves cost, not latency. Adding one sample made a single request 10--14\% slower and a batch of 64 requests 25--40\% slower; the P(True) call took 0.03\,s.

\section{Further Analyses and Baselines}
\label{app:cpu6}
All analyses in this section are exploratory and post hoc unless stated, and use 2{,}000 paired bootstrap resamples. They reuse existing outputs, except the last two paragraphs, whose generation ran on GPUs without frontier calls.

\textbf{How often the labels coincide.} On the main study's fresh questions, disagreement equals the cheap model's error on 86\% of MMLU-Pro, 97\% of MATH and 95\% of MedQA.

\textbf{How informative the noninferiority tests are.} Table~\ref{tab:nicheck} repeats the noninferiority test in the eleven settings of studies 4--7, with the main study split by task. In study 1 the labeled hidden-state router led confidence by $+1.2$ [$-0.4$, 2.9] on Luna and $+0.8$ [$-0.8$, 2.5] on Sol, so its test is also uninformative; in study 2 the labeled router led by $+1.1$ [0.0, 2.2]. Plain confidence would also pass the one-point test on 1.7B code and Natural Questions, where the answer-key router does not beat it. At a margin of half the answer-key router's advantage over confidence, CasArt passed in 8 of the 11 settings, and confidence in none; the 500-question sets of study 4 cannot establish a margin below about 0.7 points. Per task on the fresh questions, the $\pm0.3$ equivalence test held in 3 of 6 comparisons; on MATH CasArt trailed the target-aware router by 0.31 [0.04, 0.52] (the bootstrap here is drawn separately from that of Table~\ref{tab:maintests}).

\begin{table*}[!htbp]
\centering\footnotesize
\begin{adjustbox}{max width=\textwidth}\begin{tabular}{@{}lrrccc@{}}
\toprule
Setting & AK $-$ Conf. & CasArt $-$ AK & 1 pt & Conf.\ at 1 pt & $\tfrac12$(AK $-$ Conf.)\\
\midrule
Main MMLU-Pro & $+1.11$ [0.58, 1.62] & $+0.12$ [$-0.11$, 0.41] & Y & N & Y\\
Main MATH & $+1.42$ [0.61, 2.31] & $-0.18$ [$-0.38$, 0.02] & Y & N & Y\\
Main MedQA & $+0.87$ [0.46, 1.29] & $+0.13$ [$-0.02$, 0.32] & Y & N & Y\\
Study 5 MMLU-Pro & $+1.96$ [1.05, 2.88] & $+0.65$ [0.03, 1.05] & Y & N & Y\\
Study 5 MATH & $+1.53$ [0.57, 2.63] & $-0.05$ [$-0.33$, 0.18] & Y & N & Y\\
Study 5 MedQA & $+1.25$ [0.48, 2.13] & $+0.33$ [0.05, 0.68] & Y & N & Y\\
Study 5 code & $+0.79$ [$-0.20$, 1.83] & $+0.14$ [$-0.06$, 0.35] & Y & N & Y\\
1.7B MedQA & $+2.18$ [0.33, 3.73] & $+0.27$ [$-0.75$, 1.23] & Y & N & Y\\
1.7B FinQA & $+0.53$ [$-0.50$, 1.52] & $+0.27$ [$-0.68$, 1.28] & Y & N & N\\
1.7B code & $-0.10$ [$-0.97$, 0.64] & $+0.28$ [$-0.04$, 0.67] & Y & Y & N\\
Natural Questions & $+0.30$ [$-0.28$, 0.82] & $-0.23$ [$-0.58$, 0.29] & Y & Y & N\\
\bottomrule
\end{tabular}\end{adjustbox}
\caption{Noninferiority recheck (exploratory). AK: answer-key router; Conf.: confidence. Columns 2--3: mean lift differences with 95\% intervals; last three: whether the 95\% lower bound clears the margin.}
\label{tab:nicheck}
\end{table*}

\textbf{A label-free choice between the two baselines (exploratory).} On the training queries of each of the 14 frontier-target settings we computed the AUROC of confidence and of the two-signal rule for predicting teacher disagreement, and kept the higher one; no labels or target answers enter. This pick matched the held-out winner in 13 of 14 settings (it chose the rule on 1.7B code, where confidence was ahead by an insignificant 0.38 points), and always choosing the rule would have been right in 11. CasArt minus the pick was significantly positive in 3 settings (main MMLU-Pro $+0.35$ [0.04, 0.73], 1.7B code $+0.56$ [0.10, 1.01], study 3 MMLU-Pro with Luna $+0.75$ [0.18, 1.64]), not significantly different in 11 and never significantly negative; pooled over the main study it was $+0.21$ [0.02, 0.45]. Picking by self-disagreement instead matched the held-out winner in 12 settings, and CasArt beat it in 4 (adding FinQA, $+1.50$ [0.41, 2.58]). With one extra sample, SC+1 with ties ordered by the pick came within $+0.07$ [$-0.08$, 0.16] of CasArt+1 on the main study and no setting differed significantly. The main study and study 5 share training queries, and study 3's Luna and Sol settings share all questions, so the 14 picks are not independent. Teacher disagreement thus carries what a deployment needs to know without labels; training a router on it adds a small, mostly insignificant margin over using it only to choose a fixed rule.

\textbf{Weak signals.} On 1.7B FinQA, 1.7B code and Natural Questions, CasArt minus confidence was $+0.80$ [$-0.35$, 2.03], $+0.19$ [$-0.82$, 1.11] and $+0.07$ [$-0.36$, 0.62], and CasArt minus the two-signal rule $+1.50$ [0.41, 2.58], $+0.56$ [0.10, 1.01] and $+1.78$ [1.13, 2.54]; the rule fell below confidence by 0.70, 0.38 and 1.72 points, significantly only on Natural Questions. On 32B code the rule beat confidence by 0.76, so code with the large cheap model is not a weak-signal setting. CasArt minus confidence was at or above zero in all 14 frontier-target settings of studies 3--7, which use 11 distinct question sets; a one-sided test that it is no more than 0.3 points below confidence held in 13 of 14 (not on 1.7B code). Against study 1's Qwen targets CasArt fell 0.2 to 1.2 points below confidence, not significantly. The self-disagreement label fell below confidence on FinQA, 1.7B code and Natural Questions. Escalating truncated answers first, as well as missing ones, raised confidence by 0.16 points pooled; CasArt still led it by 0.97.

\textbf{Cost with budgets set on training queries.} Table~\ref{tab:h4} uses the cheapest budget that reaches Luna-only accuracy minus one point on the fresh questions themselves. Section~\ref{sec:cost} instead sets the budget at that crossing on the training queries, which needs Luna's answers there, and applies it unchanged: CasArt+1 cost 71.9, 58.6 and 85.9\% of Luna-only on MMLU-Pro, MATH and MedQA, missing the accuracy target by 1.1 points on MATH; SC+1 with confidence-broken ties cost 67.1, 57.6 and 87.8\% (and missed MATH by 1.4). At these budgets CasArt+1 cost 4.9 [2.7, 7.0] points more than SC+1 with confidence-broken ties on MMLU-Pro and 2.0 [0.1, 3.9] less on MedQA, at matched accuracy. Under the crossing on fresh questions, pooled over tasks, CasArt+1 was cheaper than confidence-broken ties by 3.2 points [$-0.7$, 8.5] and than rule-ordered ties by 0.2 [$-2.9$, 4.3]. (Differences are computed before rounding.)

\textbf{What the label contributes.} Refitting CasArt's features on corrupted labels shows that the label must carry error signal: with disagreement permuted at the same base rate, the pooled lift fell from 4.66 to 0.18, and flipping 10, 20 and 40\% of labels cost 0.14, 0.45 and 2.21 points. The answer key (4.60), self-disagreement (4.70) and Luna's repairs (4.74) all landed within 0.1 point of disagreement with the teacher. With 250 training queries, every label lost 0.18 to 0.28 points against 2{,}000, and the answer key (4.38) did no better than disagreement with Luna (4.46).

\textbf{Proposition~\ref{prop:sufficient} by score quintile.} The proposition's constant parameters do not hold across the quintiles of Table~\ref{tab:mechbin}: $\rho$ ranged from 0.36 to 0.78 (highest where scores are lowest), $m$ fell from 0.45 to 0.14 and $\delta$ rose from 0.006 to 0.08. The paper's $\rho$ per task is a plug-in estimate pooled over $\phi$, with a bootstrap over questions. Because these parameters vary, no pointwise condition guarantees that the labels agree; what matters is the order across quintiles. The cheap error rate, disagreement and the expected gain ($e_C$ minus Luna's error) all rose at every step from quintile 1 to 5, so the three rank the quintiles alike: $m$ fell where errors were common, so the shared mistakes that disagreement misses were concentrated where the router escalates least. The empirical bound on what the label costs is the oracle of Appendix~\ref{app:deploy}.

\textbf{Task screen without labels.} Among the label-free statistics available before deployment, only the two-signal rule's AUROC for predicting disagreement separated the seven admitted task--model pairs from the three rejected ones ($p=0.048$, with three rejected pairs); the agreement rate and the rule-below-confidence diagnostic did not.

\textbf{Weaker teachers (GPU, pre-registered).} A protocol fixed before generation, whose analysis code was hashed after generation and before any analysis, replaced gpt-oss-120b with Qwen3-14B or Qwen3-8B, both less accurate than the 32B cheap model, on the main study's training queries. CasArt trained on their disagreement differed from CasArt trained on gpt-oss-120b's by $+0.08$ [$-0.11$, 0.20] (14B) and $+0.02$ [$-0.17$, 0.17] (8B), passing the pre-registered one-point noninferiority test; it beat confidence by 1.21 and 1.16 points, and with one extra sample it beat SC+1 with confidence-broken ties by 0.35 [0.16, 0.58] and 0.34 [0.13, 0.55]. Disagreement needs a model that errs differently from the cheap one, not a stronger one.

\textbf{Further published baselines (GPU, exploratory).} On the main study's fresh questions, a semantic entropy probe \citep{kossen2024semantic} trained on the cheap model's hidden states matched CasArt ($+0.02$ [$-0.41$, 0.36]); the corrected weak-to-strong score \citep{noorani2026disagreement} with gpt-oss-120b as the strong model trailed it by 0.50 [0.11, 0.94] on hidden states and tied it on CasArt's own features ($+0.00$ [$-0.14$, 0.10]), and the uncorrected score on hidden states did not differ from it clearly ($-0.11$ [$-0.47$, 0.23]). With one extra sample, semantic entropy, confidence-weighted self-consistency \citep{taubenfeld-etal-2025-confidence} and DeepConf \citep{fu2026deepconf} trailed CasArt+1 by 1.24, 0.94 and 0.98 points, and SC+1 with ties ordered by the semantic entropy probe by 0.12 [$-0.07$, 0.36]. On three new sampling seeds (same greedy answers, new samples), CasArt+1 led SC+1 with confidence-broken ties by 0.36 [0.16, 0.53].
\textbf{What each label teaches (exploratory).} On the main study we refitted the router on four labels (teacher disagreement, self-disagreement, the answer key and Luna repairs) and compared standardized weights on the four scalar features with bootstrap intervals. Every label gave a negative weight to mean log-probability and a positive weight to answer length on every task, with intervals excluding zero. The weights are not identical: self-disagreement put significantly more weight on length on all three tasks (MATH $+0.33$ [0.17, 0.52] above the teacher label), and the answer key less on MMLU-Pro ($-0.18$ [$-$0.32, $-$0.05]). The routers nonetheless rank questions alike: Spearman correlations of held-out scores across labels were 0.91--1.00, and the escalated top 20\% overlapped by 75--96\%.

\textbf{Sequence-likelihood baselines.} Total (unnormalized) sequence log-probability, which grows with length, scored 4.44 pooled on the main study, level with the two-signal rule (4.45); CasArt led it by $+0.23$ [0.00, 0.46]. Answer length alone scored 3.63 and the rank average of total log-probability and length 4.17. Removing the log-probability feature from CasArt cost 0.39 [0.16, 0.69] points on the main study and 2.18 on Natural Questions. As a tie-breaker for SC+1, total log-probability did as well as the rule (CasArt+1 led it by $+0.05$ [$-$0.09, 0.17]). With Mistral on MATH, both total log-probability (6.34) and the rule (6.61) scored above CasArt (5.85), the rule significantly. Pooled over tasks with Mistral, CasArt led total log-probability by $+0.47$ [0.24, 0.80].

\textbf{Equivalence with rule-ordered ties.} With margins of $\pm0.2$ and $\pm0.1$ points fixed before computing, CasArt+1 minus SC+1 with rule-ordered ties was $+0.07$ (90\% interval [$-$0.06, 0.14]) pooled over the main study, equivalent at $\pm0.2$ but not at $\pm0.1$; over the four cheap-model runs it was $+0.05$ [$-$0.04, 0.13]. No single task was equivalent at either margin, and with Mistral CasArt+1 led by $+0.16$ (90\% interval [0.01, 0.29]).

\textbf{The label-free pick including Mistral.} With Mistral as the cheap model the pick chose the rule on all three tasks, and CasArt minus the pick was $+1.05$ [0.64, 1.62] on MMLU-Pro, $-0.77$ [$-$1.34, $-$0.12] on MATH and $+0.49$ [0.06, 1.00] on MedQA. Over all 17 settings CasArt was significantly above the pick in 5, not significantly different in 11, and significantly below in 1.

\textbf{Cost with training budgets for every comparator.} Setting each method's budget on the training queries to come within one point of Luna-only accuracy and applying it unchanged, pooled costs were 71.1\% of Luna-only for SC+1 with confidence-broken ties, 72.7\% for CasArt+1, 74.0\% for CasArt+2, 76.4\% for SC+1 with rule-ordered ties, 80.0\% for the two-signal rule, 80.3\% for confidence, 81.1\% for SC+2, 82.3\% for CasArt and 83.1\% for SC+1. Paired, CasArt+1 cost 1.6 [0.5, 2.8] points more than SC+1 with confidence ties and 3.7 [2.7, 4.6] less than with rule ties, at equal accuracy. Every method missed the MATH target.

\textbf{Shared mistakes per task.} The share $m$ of the cheap model's errors that the teacher shares, and the probability that an answer the teacher agrees with is wrong, were 0.33 and 0.12 on main-study MMLU-Pro, 0.04 and 0.01 on MATH, 0.20 and 0.04 on MedQA; 0.25/0.12, 0.03/0.005 and 0.17/0.04 with Mistral; and 0.21 and 0.36 on Natural Questions' held-out questions (0.24 and 0.41 on its training questions), which was not screened.

\textbf{Retained share, single-pass scores and quantile deferral (exploratory).} On the main study's fresh questions, CasArt's lead over confidence was 1.06 [0.96, 1.20] times the answer-key router's (1.07 points) and 0.94 [0.87, 1.06] times the target-aware router's; with Mistral-Small-24B as the cheap model, 0.99 [0.94, 1.08] and 0.96 [0.90, 1.06] (pooled, 1{,}000 paired bootstraps). Untrained scores from the greedy answer's token log-probabilities stayed near confidence (3.53 points): the 10th-percentile token log-probability scored 3.56, single-pass DeepConf token confidence \citep{fu2026deepconf} 3.47 to 3.57, the minimum token log-probability 3.84 and the mean over the last 32 tokens 3.07. CasArt led all of them by 0.8 to 1.6 points (1.4 to 2.1 with Mistral). A deferral rule in the style of \citet{gupta2024cascades}, a logistic regression on 13 quantiles of token log-probability, their mean, the answer length and the truncation and missing-answer flags, can only be fitted on the fresh questions, where token log-probabilities were stored; we cross-fitted it in five folds, which gives it in-distribution training. Trained on disagreement with gpt-oss-120b, it differed from the same rule trained on the answer key by $+0.06$ [$-0.09$, 0.16] ($+0.12$ [$-0.03$, 0.29] with Mistral), and both beat confidence by 0.8 to 1.5 points. CasArt led the answer-key version by 0.31 [0.11, 0.54] (0.63 with Mistral) and the disagreement version by 0.25 [0.06, 0.51] (0.51).

\textbf{A non-Qwen open target.} Adding gpt-oss-120b (80.6\% accurate) as a target on the study 1 holdout, CasArt minus confidence was $+0.71$ [$-$0.98, 2.44], between the Qwen targets (66--70\%, $-1.2$ to $-0.2$) and Luna and Sol (about 90\%, $+2.0$ and $+2.5$).

\textbf{A strong non-OpenAI teacher and target (exploratory).} The main study's teacher and targets come from one provider. A protocol fixed before generation added Qwen3-235B-A22B-Instruct-2507 (FP8), which answered the main study's training and fresh questions once with the cheap model's prompts and token limits (90\% accurate on fresh MedQA, against 93\% for gpt-oss-120b). As the teacher it gave the same discount $\rho$ as gpt-oss-120b: 0.54 and 0.40 on MMLU-Pro and MedQA with the 32B cheap model (gpt-oss-120b: 0.48 and 0.38) and 0.56 and 0.28 with Mistral (0.52 and 0.34); every paired difference was within 0.06 and its interval included zero. The weaker Qwen3-14B teacher gave 0.33 and 0.07, so $\rho$ follows the teacher's accuracy, not its provider. CasArt trained on Qwen3-235B's disagreement differed from CasArt trained on gpt-oss-120b's by $-0.04$ [$-0.25$, 0.13] and beat confidence by 1.10 [0.65, 1.58]. As the target, with the gpt-oss-120b teacher, $\rho$ did not differ from Luna's on either task or cheap model. Pooled over the three tasks, confidence beat CasArt by 0.64 [0.25, 1.00] points with this target. On MedQA CasArt beat confidence by $+0.82$ [0.38, 1.34] and CasArt+1 led SC+1 with confidence-broken ties by $+0.46$ [0.14, 0.73]. On MMLU-Pro and MATH confidence led CasArt by 1.89 and 1.07 points, and SC+1 with confidence-broken ties led CasArt+1 by 1.23 and 0.94, but there Qwen3-235B often reached the token limit (18\% and 25\% of answers truncated) and was barely more accurate than the cheap model (72\% against 71\%; 73\% against 76\%).

\textbf{Compute.} The project's logged GPU jobs used 172 GPU-hours (95 on A100-40GB, 68 on A100-80GB, 10 on L40S; rounded), not counting interactive sessions. The studies used about 26{,}000 Luna answers and 2{,}200 Sol answers.

\section{A Non-Qwen Cheap Model and Regenerated Cheap Answers}
\label{app:panel3}
Both runs were pre-registered and hashed before generation, and analyzed once (4$\times$A100-40GB; 1.4 and 5.3 hours).

\textbf{Mistral-Small-24B as the cheap model.} We repeated the main study with Mistral-Small-24B-Instruct in place of Qwen3-32B: the same gpt-oss-120b teacher, training queries, fresh questions, features and analysis code, with Luna's existing answers (Table~\ref{tab:mistral}). All four pre-registered hypotheses held. CasArt was noninferior to the answer-key router ($-0.01$ [$-0.11$, 0.16]) and to the target-aware router ($-0.09$ [$-0.22$, 0.11]), beat confidence by $+2.02$ [1.51, 2.61], and CasArt+1 led SC+1 with confidence-broken ties by $+0.58$ [0.32, 0.87]. Against SC+1 with random ties it led by $+1.15$ [0.89, 1.45] and with rule-ordered ties by $+0.16$ [$-0.01$, 0.32] (MATH: $-0.42$ [$-0.79$, $-0.10$]), and CasArt beat the two-signal rule by $+0.48$ [0.25, 0.84]. MATH was the exception: CasArt trailed the answer-key router by 0.42 [0.09, 0.72], the target-aware router by 0.45 [0.07, 0.87] and the rule by 0.77 [0.12, 1.34] points, and only 3 of Mistral's fresh MATH errors were shared with the teacher. Luna was wrong on 68\% of shared mistakes on MMLU-Pro ($n=126$) and 43\% on MedQA ($n=51$), against 29\% and 13\% of other errors, close to the Qwen3-32B values.

\begin{table}[!htbp]
\centering\small
\setlength{\tabcolsep}{3pt}
\begin{tabular}{@{}lcccc@{}}
\toprule
Router & MMLU-Pro & MATH & MedQA & Pooled\\
\midrule
Confidence & 0.89 & 4.34 & 1.83 & 1.93\\
Two-signal rule & 2.68 & 6.61 & 2.78 & 3.47\\
Answer-key & 3.60 & 6.27 & 3.24 & 3.96\\
Target-aware & 3.79 & 6.30 & 3.23 & 4.04\\
CasArt & 3.73 & 5.85 & 3.27 & 3.95\\
\midrule
SC+1 (conf.) & 4.62 & 6.91 & 3.90 & 4.76\\
SC+1 (rule) & 4.92 & 7.45 & 4.38 & 5.18\\
CasArt+1 & 5.26 & 7.03 & 4.63 & 5.34\\
\bottomrule
\end{tabular}
\caption{\textbf{With Mistral-Small-24B as the cheap model, CasArt matches the labeled routers pooled over tasks but trails them on MATH.} Mean lift (points) on the fresh questions; Luna target, gpt-oss-120b teacher.}
\label{tab:mistral}
\end{table}

\textbf{A check we could not run.} We had planned to query Luna a second time on all 3{,}707 fresh questions to measure how its own variation moves the margins. Our API access ended before the run, which returned no answers. The smaller repeated queries are in Appendix~\ref{app:robustmain}.

\textbf{Regenerated cheap answers.} We regenerated Qwen3-32B's greedy and sampled answers on the main study's fresh questions three more times (different hardware, order and seeds) and scored them with the routers already fitted. The same final answer recurred on 88\% of MMLU-Pro, 82\% of MATH and 91\% of MedQA questions, though the text was identical on at most 17\%. Over the four runs the pooled margins were: CasArt+1 minus SC+1 $+1.23$ (SD 0.07; interval above zero in every run); CasArt minus confidence $+1.04$ (SD 0.13; above zero in every run); CasArt minus the two-signal rule $+0.24$ (SD 0.04); CasArt+1 minus SC+1 with confidence-broken ties $+0.25$ (SD 0.10; $+0.36$, $+0.13$, $+0.31$, $+0.20$, the second interval covering zero); with rule-ordered ties $+0.05$; CasArt minus the answer-key router $+0.06$ and minus the target-aware router $-0.05$. We had fixed three criteria for these runs. The first, regeneration SD below the bootstrap standard error (0.06--0.19), held for every margin except CasArt+1 minus SC+1 with confidence-broken ties (SD 0.104 against 0.095). The second, an interval above zero for that same margin in all three new runs, failed in one. The third, noninferiority to both labeled routers in all three, held. The interval of a single run therefore understates the uncertainty of the confidence-tie margin, and the original run gave the largest of its four values; the $+0.25$ [0.06, 0.43] we report in the main text resamples runs as well as questions.

\end{document}